\documentclass{article} \usepackage{iclr2027_conference,times}

\usepackage{amsmath,amsfonts,bm}

\def\eqref#1{equation~\ref{#1}}

\def\1{\bm{1}}

\DeclareMathAlphabet{\mathsfit}{\encodingdefault}{\sfdefault}{m}{sl}
\SetMathAlphabet{\mathsfit}{bold}{\encodingdefault}{\sfdefault}{bx}{n}

\usepackage{textcomp}\usepackage{url}
\usepackage{graphicx}
\usepackage{float}
\usepackage{longtable}
\usepackage{algorithm}
\usepackage{algpseudocode}
\usepackage{booktabs}
\usepackage{array}
\usepackage{xcolor}
\usepackage{amssymb}
\usepackage{amsthm}
\usepackage{enumitem}
\usepackage{wrapfig}
\usepackage{capt-of}
\usepackage{needspace}
\usepackage{placeins}
\usepackage{hyperref}
\IfFileExists{latexml.sty}{\usepackage{latexml}}{\newif\iflatexml}

\graphicspath{{figures/}}

\newcommand{\Ntgt}{N_{\mathrm{tgt}}}
\newcommand{\Dtgt}{D_{\mathrm{tgt}}}
\newcommand{\Nproxy}{N_{\mathrm{proxy}}}
\newcommand{\Dproxy}{D_{\mathrm{proxy}}}
\newcommand{\Etgt}[1]{E_{#1}^{\mathrm{tgt}}}
\newcommand{\Cswarm}{C_{\mathrm{swarm}}}
\newcommand{\bucket}{\mathcal{B}}

\newcommand{\simplex}{\Delta^{M-1}}
\newcommand{\wopt}{w^{*}_{\mathrm{tgt}}}
\newcommand{\what}{\hat w^{*}_{\mathrm{tgt}}}

\newlength{\eqnotewidth}
\newcommand{\eqnote}[1]{\makebox[\eqnotewidth][r]{#1}}

\newtheorem{proposition}{Proposition}
\newtheorem{lemma}[proposition]{Lemma}

\title{MARINER: Measuring and Modeling\texorpdfstring{\iflatexml\ \else\\\fi}{ } Repetition Harm for Multi-Epoch Data Mixing}

\iflatexml
\author{Pinlin (Calvin) Xu\\Stanford University \and Suhas Kotha\\Stanford University \and Kaiyue Wen\\Stanford University
\and William Held\\Open Athena \and Percy Liang\\Stanford University}
\else
\author{Pinlin (Calvin) Xu\textsuperscript{1}, Suhas Kotha\textsuperscript{1}, Kaiyue Wen\textsuperscript{1}, William Held\textsuperscript{2}, Percy Liang\textsuperscript{1}\\
{\small \textsuperscript{1}Stanford University\quad \textsuperscript{2}Open Athena\iflatexml\else\quad{\hypersetup{pdfborder={0 0 0}}\href{https://github.com/Calvin-Xu/mariner}{\raisebox{-1.5pt}{\includegraphics[height=8.8pt]{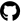}}\,\texttt{Calvin-Xu/mariner}}\quad\href{https://huggingface.co/datasets/Calvin-Xu/mariner-data}{\raisebox{-1.8pt}{\includegraphics[height=9.6pt]{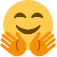}}\,\texttt{Calvin-Xu/mariner-data}}}\fi}}\fi

\iclrfinalcopy
\renewcommand{\topfraction}{0.9}
\renewcommand{\bottomfraction}{0.9}
\renewcommand{\textfraction}{0.1}
\renewcommand{\floatpagefraction}{0.8}

\begin{document}

\maketitle
\lhead{Preprint}

\begin{abstract}
Pretraining a language model requires choosing a data mixture: a set of weights that determine how much to train on each of many sources. Upweighting small, high-quality sources relative to their natural proportions is often beneficial, but excessive upweighting results in repetition that makes the model overfit. Regression-based data mixing trains small proxy runs on different mixtures, fits a data-mixing model that predicts loss from the mixture weights, and proposes the mixture with the lowest predicted loss to use for the full-scale run. Common parametric models, such as log-linear ones, predict a loss that changes monotonically as the weight on a source increases, so they cannot represent a task loss that first falls and then rises. We introduce MARINER to capture this effect, modeling each source's contribution to the loss as a benefit that levels off and a harm that grows with repetition. We fit MARINER to small proxy runs trained on downsampled data, so that each proxy repeats every source as often as the full-scale run does. On three sets of proxy runs over 39 data sources, MARINER predicts mixture performance more accurately than log-linear regression and boosted trees. MARINER needs no hyperparameter tuning to regularize its proposed mixtures, such as caps on repetition or penalties on divergence from the sources' natural proportions. Proportional mixing needs an estimated 3.2 and 5.9 times the training compute to match MARINER's loss on two objectives at \(10^{21}\) FLOPs, and the tuned log-linear baseline 1.6 and 1.3 times. At that compute, MARINER also raises mean downstream accuracy to 36.4\%, from 30.1\% (proportional) and 35.1\% (tuned log-linear).

\end{abstract}
\iflatexml
\noindent Code: \href{https://github.com/Calvin-Xu/mariner}{\texttt{Calvin-Xu/mariner}}. Data: \href{https://huggingface.co/datasets/Calvin-Xu/mariner-data}{\texttt{Calvin-Xu/mariner-data}}.
\fi

\raggedbottom
\begin{figure}[htbp]
\centering
\includegraphics[width=\linewidth]{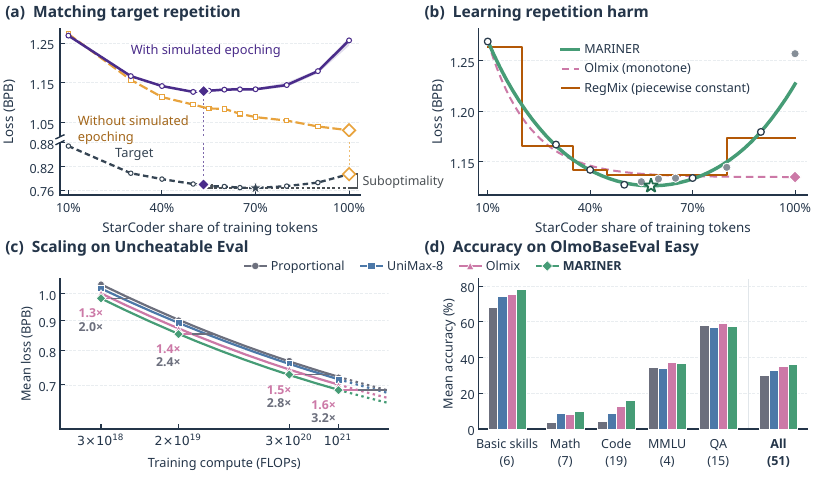}
\caption[MARINER and simulated epoching find mixtures with lower loss and higher accuracy.]{\textbf{MARINER and simulated epoching find mixtures with lower loss and higher accuracy.} All panels show measured runs. \textbf{(a)} Programming-languages loss of mixtures of StarCoder code and Nemotron-CC web text, for proxies with and without simulated epoching and for the target. Simulated epoching moves the proxy's choice from 100\% to 53\% code on average (diamonds), closing 75\% of the gap to the lowest tested target loss (star; Figure~\ref{fig:epoch-matching}). \textbf{(b)} Three models fit to six losses from the proxy with simulated epoching (open circles). Only MARINER predicts the held-out rise near 100\% code (gray); its minimum (star) is at 58\% and Olmix's (diamond) at 100\% (Appendix~\ref{app:regmix-argmin}). \textbf{(c)} Uncheatable Eval loss; lines are fitted laws, dotted beyond the measured scales. Labels give how many times MARINER's compute Olmix (pink) and proportional mixing (gray) need to match its loss (Figure~\ref{fig:r1}). \textbf{(d)} At $10^{21}$ FLOPs, MARINER raises mean accuracy over 51 components from 30.1\% (proportional mixing) to 36.4\% (Figure~\ref{fig:accuracy}).}
\label{fig:pipeline}
\end{figure}

\section{Introduction}
\label{sec:introduction}

Language model pretraining uses \emph{data mixing} to upweight small, high-quality sources that raise accuracy on benchmarks for desired capabilities, such as coding or mathematical reasoning, and to downweight large, less relevant sources such as broad web text \citep{grattafioriLlama3Herd2024,olmoOlmo32025,chenDataMixingLarge2026}.

Regression-based data mixing is a popular approach \citep{olmoOlmo32025, microsoftaiMAIThinking12026, abadjiLagunaM1XS22026}. It divides the corpus into a fixed set of \emph{buckets} (often called domains), such as code, math, and topics of web text, and a \emph{data mixture} sets the share of training tokens drawn from each. It trains a \emph{swarm} of small proxy runs on different mixtures \citep{liuRegMixDataMixture2025,chenOlmixFrameworkData2026}, fits a surrogate model that predicts loss from the mixture weights \citep{yeDataMixingLaws2025}, and proposes the mixture with the lowest predicted loss to use for the full-scale run.

A large run can repeat a small bucket many times even when the bucket supplies only a small share of its training tokens: a 10T-token run that draws 0.1\% of its tokens from a 1B-token bucket trains on that bucket for 10~epochs. \citet{muennighoffScalingDataConstrainedLanguage2023} found that a few epochs of repeated data lowered validation loss almost as much as fresh data, but that many more epochs could raise it. \citet{hernandezScalingLawsInterpretability2022} trained an 800M-parameter model on data in which 10\% of the tokens came from a subset repeated about 100~times, and its validation loss rose to that of a model half its size.

Though a task's loss can first fall and then rise as a bucket is upweighted (Figure~\ref{fig:b6}), common parametric mixing laws, such as Olmix's log-linear form \citep{chenOlmixFrameworkData2026}, predict a loss that is monotonic in the mixture weights, and cannot represent this reversal (Sections~\ref{sec:monotone} and~\ref{sec:related}). Production training recipes use epoch caps to limit repetition \citep{olmoOlmo32025,microsoftaiMAIThinking12026}, but the optimal epoch count differs between bucket-task pairs (Section~\ref{sec:epoch-caps}). Nonparametric regressions, such as RegMix's boosted trees \citep{liuRegMixDataMixture2025}, can follow such a reversal but suffer from the curse of dimensionality \citep{stoneOptimalGlobalRates1982}. RegMix needs many more runs as the number of buckets grows \citep[Section~3.2.4 and Appendix~C.4]{chenOlmixFrameworkData2026}, and its trees cannot predict additional harm from repeating a bucket beyond its sampled range.

To predict the harm of repetition in the large target run, a regression cannot be fitted to the losses of small proxies without also downsampling each bucket. In the example above, the 10T-token target run trains on the 1B-token bucket for 10 epochs, while a proxy that trains on 10B tokens using the same mixture weights draws only 10M tokens from that bucket, a hundredth of an epoch. A swarm of such proxies cannot measure the harm of training on repeated tokens, so the mixture proposed from it can overweight the repeated bucket (Figure~\ref{fig:epoch-matching}).

We revisit the two choices in this procedure that repetition affects, the regression that generalizes across mixtures and the data the proxies train on, and make both repetition-aware (Figure~\ref{fig:pipeline}):
\begin{enumerate}
    \item \textbf{An epoch-aware functional form.} We develop MARINER, an epoch-aware parametric surrogate that models both the saturating benefit and increasing harm of repeated exposure, with two parameters per bucket and five shared ones for each task (Section~\ref{sec:surrogate}). MARINER predicts mixture performance more accurately than Olmix and RegMix across three 39-bucket swarms (Section~\ref{sec:results-surrogates}), and the mixtures it proposes have lower measured loss than those of the more flexible baselines we tested (Section~\ref{sec:baseline-validation}).

    \item \textbf{Proxy experiments that reproduce the target's repetition.} We use \emph{simulated epoching} \citep{heldOptimizingPretrainingData2025,zhouRepetitionMismatchWhy2026}, which downsamples each bucket in proportion to the proxy's token budget so that, at every mixture, the proxy repeats each bucket as often as the target run does (Section~\ref{sec:simulated-epoching}). In our two-bucket experiments (Section~\ref{sec:proxy-config}), the optimal epoch count still increased with training tokens and decreased with model size. We therefore train the proxies near the target's tokens per parameter (TPP), where the two changes partly balance out. Mixtures proposed for Uncheatable Eval from the Qwen3 360M/1.6B swarm improve on proportional mixing by about the same amount when trained at two other proxy settings, which differ in architecture and token budget (Section~\ref{sec:analysis-transfer}).

\end{enumerate}

We then train each method's proposed mixture at larger compute scales with simulated epoching. MARINER's mixtures have lower loss on both Uncheatable Eval \citep{tanUncheatableEvalDynamic2026} and OlmoBaseEval Easy \citep{olmoOlmo32025} than proportional mixing, UniMax \citep{chungUniMaxFairerMore2023}, and Olmix at every measured compute scale through $10^{21}$ FLOPs (Table~\ref{tab:scaling-main}). We estimate from the baselines' fitted scaling laws that proportional mixing needs 3.2 and 5.9 times the training compute to match MARINER's loss at $10^{21}$ FLOPs on Uncheatable Eval and OlmoBaseEval Easy, and tuned Olmix 1.6 and 1.3 times (Figure~\ref{fig:r1}). Mean accuracy on OlmoBaseEval Easy follows the same ordering (Figure~\ref{fig:accuracy}). An earlier, two-phase version of MARINER chose the training mixture of a mixture-of-experts model with 67B (2B active) parameters trained on 10T tokens. We estimate that proportional mixing would need 2.5 times the 67B run's compute to reach its loss (Section~\ref{sec:large-scale}).

\section{Setup}
\label{sec:setup-experiments}
\label{sec:background}

\subsection{Problem statement}
\label{sec:setup}
\begingroup
\setlength{\abovedisplayskip}{2pt}
\setlength{\belowdisplayskip}{2pt}

Given data buckets $\bucket_1,\ldots,\bucket_M$ with $U_1,\ldots,U_M$ unique tokens, we choose one fixed mixture $w\in\simplex$ for a target model of size $\Ntgt$ trained on $\Dtgt$ tokens. Its weights are nonnegative and sum to one, where $w_i$ is the share of training tokens drawn from bucket $\bucket_i$. The proportional mixture, for example, sets $w_i$ in proportion to bucket size, $w_i^{\mathrm{prop}}=U_i/\sum_jU_j$ \citep{arivazhaganMassivelyMultilingualNeural2019,heldOptimizingPretrainingData2025}.  Let $f_t(w;N,D)$ be the expected loss on evaluation task $t$ of a model of size $N$ trained on $D$ tokens of mixture $w$, marginalized over randomness during training and evaluation. For fixed task weights $a_t\geq0$ summing to one, the target objective and optimal mixture are
\begin{align}
F(w;N,D)&=\sum_t a_t f_t(w;N,D),&
\wopt&=\arg\min_{w\in\simplex}F(w;\Ntgt,\Dtgt).
\label{eq:macro}
\end{align}
We fit each task separately because the optimal epoch count differs between bucket-task pairs (Section~\ref{sec:epoch-caps}) and because separate fits let the task weights change without refitting (Figure~\ref{fig:component-tradeoffs}).

Because each bucket $i$ has a finite $U_i$, each weight also determines the bucket's number of epochs: the target trains on bucket $i$ for
\begin{equation}
\Etgt{i}(w)=\frac{\Dtgt w_i}{U_i}
\label{eq:target-epochs}
\end{equation}
epochs, where a weight above $U_i/\Dtgt$ repeats the bucket. Repetition discounts the bucket's usefulness and may even eventually become harmful \citep{muennighoffScalingDataConstrainedLanguage2023,hernandezScalingLawsInterpretability2022}. For example, a code objective favors code data over broad web text, but when the code bucket is small enough to be repeated many times, the optimal mixture combines code with web text instead of using code alone (Figure~\ref{fig:epoch-matching}).

We spend the swarm compute budget $\Cswarm$ on $R$ proxy runs, each with model size $\Nproxy$ and token budget $\Dproxy$. The $r$th run trains on mixture $w_r$, and we measure its loss $y_{r,t}$ on each task $t$. For each task, a regression $\hat f_t$ fitted to the losses at the swarm's distinct mixtures predicts the proxy-scale loss at any mixture. We propose the mixture that minimizes the objective of Equation~\ref{eq:macro} with each $f_t$ replaced by $\hat f_t$, and train that mixture unchanged at larger scales.

Let $S_i$ be the number of unique tokens in the fixed subset of bucket $i$ that a proxy trains on. The proxy's materialized epochs are the number of passes it makes over that subset,
\begin{equation}
E_i(w)=\frac{\Dproxy w_i}{S_i}.
\label{eq:proxy-epochs}
\end{equation}
If $S_i=U_i$, then $E_i(w)=\Etgt{i}(w) \frac{\Dproxy}{\Dtgt}$, and the proxy repeats a bucket only when the target trains on it for more than $\Dtgt/\Dproxy$ epochs, which almost never happens when $\Dtgt$ is orders of magnitude larger than $\Dproxy$. Section~\ref{sec:simulated-epoching} introduces simulated epoching, which removes this repetition mismatch \citep{zhouRepetitionMismatchWhy2026} by downsampling each bucket so that $E_i(w)\approx\Etgt{i}(w)$.
\par\endgroup

\subsection{Experimental setup}

\paragraph{Data buckets.} We partition 6.99T tokens from Olmo~3's pretraining and midtraining pools, Dolma~3 and Dolma~3 Dolmino \citep{olmoOlmo32025}, into 39 buckets (Appendix~\ref{app:buckets}). We use thirteen of Dolma~3's Common Crawl topics \citep{wettigOrganizeWebConstructing2025}, each split into high- and low-quality buckets. Dolma~3's code, math, arXiv, and Wikipedia form four more buckets, and nine come from Dolmino: high-quality and STEM-heavy web crawl, PDFs, code, and five synthetic sets.

\paragraph{Main swarm.} The main swarm trains 360M-parameter models with the Qwen3 architecture \citep{yangQwen3TechnicalReport2025} from scratch for 1.6B tokens each (Appendix~\ref{app:hyperparameters}), with epochs matched to a target budget of $\Dtgt=6.33$T tokens. It contains 280 distinct mixtures: 238 designs derived from a constrained Sobol sequence, three baselines, and 39 mixtures that each remove one bucket from the proportional mixture. Ten more runs repeat the proportional mixture with different seeds to estimate the noise of single runs, which MARINER's fit (Appendix~\ref{app:fitting}) and Section~\ref{sec:analysis-floor} use. In total, these 290 runs used $9.9\times10^{20}$ FLOPs.
\label{sec:swarm-design}

\paragraph{Objectives.} We optimize two objectives separately, both measured in bits per byte \citep[BPB;][]{gaoPile800GBDataset2020}: the model's negative log-likelihood of a text in bits, divided by the text's length in UTF-8 bytes. Uncheatable Eval averages the BPB of seven of the benchmark's corpora \citep{tanUncheatableEvalDynamic2026}, weighting each by its byte count (Appendix~\ref{app:uncheatable}). We use its 1--14 September 2025 snapshot, which postdates every source we train on. OlmoBaseEval Easy (OBE Easy in tables), which Olmix optimizes \citep{chenOlmixFrameworkData2026}, averages the BPB of each question's correct answer over 51 equally weighted math, code, and question-answering tasks.

\paragraph{Scaling ladder.}\label{sec:scaling-ladder} We train each method's mixture unchanged at four compute scales from $3\times10^{18}$ to $10^{21}$ FLOPs. The isoFLOP fit of the Delphi scaling ladder \citep{heldScalingLawsThat2026} sets the model size and token budget at each scale and the proxy size (Appendix~\ref{app:hyperparameters}). Ladder runs downsample buckets to keep the target's epochs. Olmix is fitted to the same swarm with a four-epoch cap and KL weights that we chose in earlier runs. When we later evaluated 45 cap and KL settings for each objective, none measured more than 0.01 BPB below the chosen setting (Table~\ref{tab:a-olmix-cap-kl}). For UniMax, we trained caps of one, four, eight, and twelve epochs at $3\times10^{18}$ FLOPs and use eight, which gave the lowest Uncheatable Eval BPB and came within 0.001 of the best OlmoBaseEval Easy BPB (Table~\ref{tab:a-unimax-cap}).

\paragraph{Controlled experiments.} In these experiments, we mix two buckets and vary one bucket's weight to see how the loss changes (Appendix~\ref{app:ladders}). Most mix Nemotron-CC web text \citep{suNemotronCCTransformingCommon2025} with StarCoder code \citep{liStarCoderMaySource2023} and measure BPB on Paloma's Dolma 100 Programming Languages subset \citep{magnussonPalomaBenchmarkEvaluating2024}. Section~\ref{sec:epoch-caps} uses two other bucket-task pairs.

\section{Proxy experiment design}
\label{sec:repetition}

We show that proxies select mixtures closer to the target's optimum when each bucket is downsampled so that they train on it for as many epochs as the target. Their optimal epoch count still shifts with model size and token budget, which partly balance out when training near the target's TPP.

\subsection{Reproducing the target's repetition}
\label{sec:simulated-epoching}

Simulated epoching \citep{fengMaximizeYourDatas2024,minimaxMiniMax01ScalingFoundation2025,heldOptimizingPretrainingData2025,zhouRepetitionMismatchWhy2026} removes the repetition mismatch of Section~\ref{sec:setup}. Each proxy trains on a fixed random subset of each bucket, sized so that its materialized epochs match the target's:
\begin{equation}
S_i\approx U_i\frac{\Dproxy}{\Dtgt},\qquad
E_i(w)=\frac{\Dproxy w_i}{S_i}\approx\frac{\Dtgt w_i}{U_i}=\Etgt{i}(w),\qquad \Dproxy\le\Dtgt.
\label{eq:simulated-epoching}
\end{equation}

\begin{figure}[htbp]
\centering
\includegraphics[width=\linewidth]{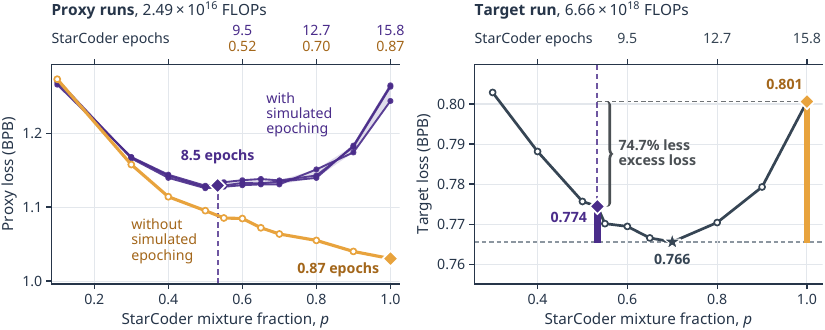}
\caption{Simulated epoching moves the proxy's choice of mixture closer to the target's optimum. Proxy (left) and target (right) loss over Nemotron-CC/StarCoder mixtures at 10 tokens per parameter. Diamonds mark the mixtures selected by proxies with and without simulated epoching.}
\label{fig:epoch-matching}
\end{figure}

We test simulated epoching in a two-bucket experiment at 10 tokens per parameter (Figure~\ref{fig:epoch-matching}; Appendix~\ref{app:ladders}): proxies and a larger target run mix Nemotron-CC web text with StarCoder code, and we measure their BPB on Paloma's programming-languages subset. The proxies with simulated epoching train on three independently sampled subsets, to show that the composition of each subset adds variance to a proxy's loss even at matched epochs. They select a mixture closer to the target's optimum than a proxy without simulated epoching, which selects 100\% StarCoder. At its token budget, that proxy trains only on fresh StarCoder tokens, which is impossible at the target's budget. In the target run, this mixture performs poorly at nearly 16 StarCoder epochs. \citet{zhouRepetitionMismatchWhy2026} also found that proxies without simulated epoching chose too much WikiText and PubMed in mixtures with web text.

\subsection{Choosing the proxy scale}
\label{sec:proxy-config}

\begingroup
\setlength{\intextsep}{5pt}
\setlength{\abovecaptionskip}{5pt}
\begin{figure}[htbp]
\centering
\includegraphics[width=\linewidth]{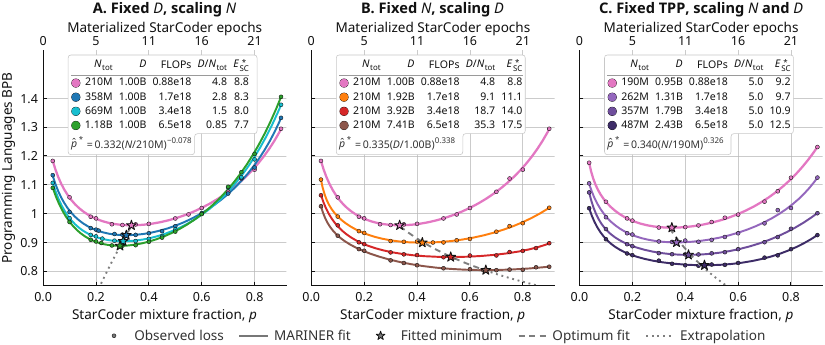}
\caption{The optimal epoch count is sensitive to the proxy's scale, even with simulated epoching. Increasing training tokens shifts the optimum toward more epochs; increasing model size shifts it toward fewer. Scaling both at fixed TPP produces a milder shift toward more epochs. Compute is matched within 3\% across columns.}
\label{fig:b5}
\end{figure}
\endgroup

A proxy must be smaller than the target in model size, token budget, or both, and it should otherwise resemble the target as closely as possible. Given a mixture $w$, the proxy and the target train on each bucket for the same number of epochs with simulated epoching (Equation~\ref{eq:simulated-epoching}). The proxy's optimal epoch count, the number of epochs on a bucket at which a task's loss is lowest, still depends on its model size and token budget (Figure~\ref{fig:b5}): at fixed model size, more training tokens favor more epochs \citep{zhouRepetitionMismatchWhy2026}, while at a fixed token budget, larger models can prefer fewer \citep{kimPretrainingInfiniteCompute2026,zhouRepetitionMismatchWhy2026,liScalingDomainData2026}. Scaling both at the target's TPP partly balances out the two shifts (Figure~\ref{fig:b5}C), so we train the proxies near the target's TPP. \citet{liScalingDomainData2026} likewise recommend sweeping repetition counts on smaller proxies at the target's TPP. We spend the whole swarm budget at one proxy scale to sample more mixtures there.

\FloatBarrier
\Needspace{26\baselineskip}
\section{A nonlinear parametric surrogate}
\label{sec:methods}

Simulated epoching lets the proxies train on each bucket for as many epochs as the target (Section~\ref{sec:repetition}), but the regression fitted to their losses must also be able to represent what repetition does to the loss. We show that monotone regressions such as Olmix's cannot, and introduce MARINER, which fits each bucket's saturating benefit and increasing harm in its epochs.

\subsection{\texorpdfstring{Monotone regressions cannot represent a loss that falls and then rises}{Monotone regressions cannot represent a loss that falls and then rises}}
\label{sec:monotone}

\begin{wrapfigure}{r}{0.48\linewidth}
\centering
\vspace{-3ex}
\setlength{\abovecaptionskip}{\dimexpr\abovecaptionskip-3.76pt\relax}\includegraphics[width=\linewidth]{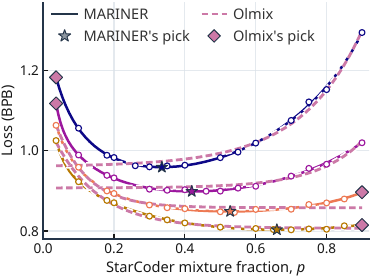}
\caption{With finite StarCoder data, MARINER's fits, like the measured losses, are lowest at an intermediate StarCoder share. In-sample fits to the four sweeps of Figure~\ref{fig:b5}B: circles are measured losses and solid curves MARINER's fits, one color per token budget from 1.0B (dark blue) to 7.4B tokens (gold). Olmix's fits (dashed pink) are monotone, so it picks an endpoint at every budget. Stars mark MARINER's fitted minima; diamonds mark Olmix's picks at measured loss.}
\label{fig:b6}
\vspace{-24pt}\end{wrapfigure}
Training on a source for more epochs first lowers loss and then raises it \citep{muennighoffScalingDataConstrainedLanguage2023,kimPretrainingInfiniteCompute2026,lovelacePrescriptiveScalingLaws2026a}. Our sweeps of Nemotron-CC/StarCoder mixtures at four token budgets show this reversal: loss is lowest at an intermediate StarCoder share at every compute scale (Figure~\ref{fig:b6}). A regression fitted to such losses can find the best mixture only if it can represent this reversal.

Recall that for each task we fit a regression $\hat f(w)$ that predicts the proxy's loss at any mixture $w$ (Section~\ref{sec:setup}). Many regressions used for data mixing are monotone along every straight path between two mixtures: as $w$ moves along $w(p)=(1-p)u+pv$ from a mixture $u$ to a mixture $v$, their predicted loss only rises or only falls (Proposition~\ref{prop:monotone-gap}). Linear regression and the per-domain log-linear law of \citet{yeDataMixingLaws2025} are monotone in this sense. They describe the regime without repetition, where loss falls monotonically as StarCoder is upweighted (Figure~\ref{fig:epoch-matching}), but not the interior minima that repetition creates.

\vspace{5pt}We use Olmix \citep{chenOlmixFrameworkData2026}, used in the pretraining of Olmo 3 \citep{olmoOlmo32025} and adapted for Bienenelfe \citep{alphaBienenelfeSovereignEuropean2026}, as the representative parametric baseline. For one task, its log-linear regression has a floor $\phi$ and a coefficient vector $\theta$:
\begin{align}
\hat f^{\mathrm{Olmix}}(w)&=\phi+\exp(\theta^\top w).
\label{eq:olmix-head}
\end{align}

Olmix does not minimize the predicted objective alone. It adds a KL penalty that keeps the mixture close to the proportional mixture, and an epoch cap: a constraint that no bucket's target epochs (Equation~\ref{eq:target-epochs}) exceed a constant $K$. Its authors add the penalty because it lowered downstream BPB in their experiments, which they attribute to noise from regression fitting and proxy-to-target transfer \citep[Section~3.2.5 and Appendix~B.3]{chenOlmixFrameworkData2026}. In our notation, Olmix's mixture is
\begin{align}
\hat w_{\mathrm{Olmix}}&\in\arg\min_{w\in\simplex}\left\{\sum_t a_t\hat f_t^{\mathrm{Olmix}}(w)+\lambda D_{\mathrm{KL}}\!\left(w\,\|\,w^{\mathrm{prop}}\right)\right\},\label{eq:olmix-selection}\\
&\hspace{1.5em}\text{subject to}\quad \Etgt{i}(w)\leq K
\quad\text{for every bucket }i.\nonumber
\end{align}
The cap $K$ bounds each bucket's target epochs (Equation~\ref{eq:target-epochs}) regardless of that bucket's optimal epoch count (Section~\ref{sec:epoch-caps}). The KL weight $\lambda$ sets one unlearned penalty on log epochs ($\sum_{i=1}^{M} w_i\log\Etgt{i}(w)$ plus a constant) across all buckets and tasks (Appendix~\ref{app:kl-identity}). Bienenelfe found that increasing $\lambda$ moved its Olmix-style mixture closer to a hand-set reference mixture \citep[Section~2.3.3.5]{alphaBienenelfeSovereignEuropean2026}. In our runs, $\lambda$ also affected the selected mixture's measured loss (Table~\ref{tab:a-olmix-cap-kl}). While regularizing the optimization or aggregating tasks can still yield an interior optimum, Olmix's unregularized optima concentrate on a few heavily repeated buckets (Figure~\ref{fig:mixture-epochs}).

\subsection{The MARINER procedure}
\label{sec:surrogate}
\label{sec:optimization}

We now present MARINER (\textbf{M}ixture \textbf{A}llocation by \textbf{R}epetition-aware, \textbf{I}nventory-\textbf{N}ormalized \textbf{E}poch \textbf{R}egression), which keeps the floor-plus-exponential form of Olmix's regression (Equation~\ref{eq:olmix-head}) but sums a parameterized benefit term and a parameterized harm term per bucket in the exponent, so that the predicted loss can fall and then rise as a bucket is upweighted (Figure~\ref{fig:pipeline}). Both terms depend on a bucket's materialized epochs $E_i(w)$, how many times the subset of bucket~$i$ is trained on (Equation~\ref{eq:proxy-epochs}), because the same weight repeats a small bucket more often than a large one.

The saturating benefit $b(E)$ of training on a bucket for $E$ epochs is the cumulative distribution function of a Weibull distribution, a two-parameter family that we keep concave with $0<\kappa\le1$. With $\kappa=1$, it has the exponential decay form \citet{muennighoffScalingDataConstrainedLanguage2023} derived by assuming that each additional epoch is less useful than the last by a constant factor.

MARINER applies a repetition harm~$h(E)$ to every bucket, so that high epoch counts can raise the predicted loss, as recent scaling laws do with a penalty on repeating a single source \citep{lovelacePrescriptiveScalingLaws2026a} or on the share of one scarce source mixed with generic data \citep{sedovaScalingLawsMixture2026}. The harm is a smooth squared hinge in log epochs, which is initially convex and then concave in epochs. We chose this curve for its simplicity and because MARINER selects mixtures at least as well with it as with the alternatives we tested, within seed noise (Section~\ref{sec:ablations}; Table~\ref{tab:a-harm-screen}).

MARINER scales bucket $i$'s benefit and harm by nonnegative amplitudes $\alpha_i$ and $\beta_i$. The benefit lowers and the harm raises the reducible loss, the part of a task's predicted loss above a fitted floor $\phi$. As in Olmix's regression and the exponential mixing laws of \citet{yeDataMixingLaws2025}, the buckets' terms add in the log of the reducible loss:
\begingroup
\setlength{\abovedisplayskip}{7pt plus 2pt}\settowidth{\eqnotewidth}{each bucket's benefit and harm}
\begin{subequations}
\label{eq:surrogate}
\begin{align}
b(E)&=1-\exp\!\left(-(\rho E)^{\kappa}\right),&&\eqnote{benefit: saturating (Weibull CDF)}\label{eq:benefit}\\
h(E)&=\left[\operatorname{softplus}\!\left(\log(1+E)-\tau\right)\right]^2,&&\eqnote{harm: squared smooth ReLU}\label{eq:harm}\\
\eta(w)&=c-\sum_{i=1}^{M}\alpha_{i}\,b\!\left(E_i(w)\right)+\sum_{i=1}^{M}\beta_{i}\,h\!\left(E_i(w)\right),&&\eqnote{\begin{tabular}[c]{@{}r@{}}log reducible loss: sum of\\each bucket's benefit and harm\end{tabular}}\label{eq:log-deficit}\\
\hat f(w)&=\phi+\exp\!\left(\eta(w)\right).&&\eqnote{prediction: floor plus reducible loss}\label{eq:prediction}
\end{align}
\end{subequations}
\endgroup
\begin{figure}[htbp]
\centering
\includegraphics[width=\linewidth]{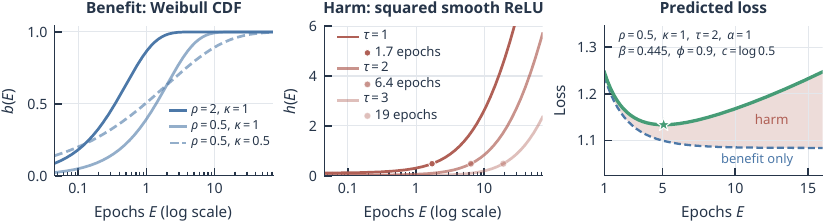}
\caption{MARINER's benefit saturates and its harm grows past a threshold, so the predicted loss can fall and then rise with a bucket's epochs. Left: the benefit at values of $\rho$ and $\kappa$ that the fits select. Middle: the harm for three thresholds $\tau$; dots mark each threshold, $E=e^{\tau}-1$ epochs. Right: the predicted loss as one bucket's epochs vary, on a linear epoch axis.}
\label{fig:mariner-terms}
\vspace{-6pt}\end{figure}

The benefit saturates at a rate set by $\rho$ and $\kappa$. Softplus, $\log(1+e^x)$, is a smooth approximation of the ReLU $\max\{0,x\}$, so the harm is small well below $E=e^{\tau}-1$ epochs and grows roughly quadratically in log epochs above it (Figure~\ref{fig:mariner-terms}). For $\alpha_i,\beta_i>0$, the epoch count that minimizes bucket~$i$'s own term depends only on its amplitude ratio $\beta_i/\alpha_i$ and the shapes $\rho$, $\kappa$, and $\tau$ (Proposition~\ref{prop:turnover}). We share these three shapes across a task's buckets, so with two amplitudes per bucket, the intercept $c$, and the floor $\phi$, each task has $2M+5$ parameters.

MARINER lets each bucket remove a fraction of the reducible loss, rather than an absolute amount. This is because we posit that models learn shared knowledge across different data buckets, such as basic code syntax from C code and from Python code, so a bucket reduces the loss less when other buckets also contribute. Because the buckets' terms add in the log of the reducible loss, each bucket multiplies the reducible loss by its own factor (Lemma~\ref{lem:deficit-bounds}), enabling this behavior, and ensuring all task loss predictions are above the floor $\phi$, the task's irreducible loss at the proxy scale.

Algorithm~\ref{alg:mariner} summarizes the procedure. A ridge penalty on the amplitudes regularizes the fit, but unlike Olmix, MARINER does not regularize its optimization. Adding the KL penalty to MARINER's optimization improved neither objective beyond seed noise at any tested weight (Table~\ref{tab:a-kl-ablation}).

\begingroup
\setlength{\intextsep}{8pt}
\begin{algorithm}[!h]
\caption{MARINER}
\label{alg:mariner}
\footnotesize
\begin{algorithmic}[1]
\Require buckets $\bucket_1,\ldots,\bucket_M$ with $U_i$ unique tokens; target budget $\Dtgt$; task weights $a_t$
\State Choose $\Nproxy$ and $\Dproxy$; set $S_i\gets U_i\Dproxy/\Dtgt$ so that $E_i(w)=\Etgt{i}(w)$ \Comment{simulated epoching}
\State Sample $w_1,\ldots,w_R\in\simplex$; train the proxies, plus extra proportional repeats; measure $y_{r,t}$, $\bar y_t^{\rm prop}$, $\hat\sigma_t$
\For{each task $t$}
\State Select $(\rho_t,\kappa_t,\tau_t)$, $\gamma_t$, and the floor $\phi_t$ by mixture-blocked cross-validation \Comment{Appendix~\ref{app:fitting}}
\State $c_t,\alpha_t,\beta_t\gets\arg\min_{c_t\in\mathbb{R},\,\alpha_t,\beta_t\ge0}\sum_r\left[\log(y_{r,t}-\phi_t)-\eta_t(w_r)\right]^2+\gamma_t\sum_i\left(\alpha_{t,i}^2+\beta_{t,i}^2\right)$ \Comment{Equation~\ref{eq:surrogate}}
\EndFor
\State $\what\gets\arg\min_{w\in\simplex}\sum_t a_t\hat f_t(w)$
\State \Return $\what$
\end{algorithmic}
\end{algorithm}
\endgroup

\subsection{\texorpdfstring{MARINER predicts held-out mixtures accurately}{MARINER predicts held-out mixtures accurately}}
\label{sec:results-surrogates}

\begin{figure}[htbp]
\centering
\includegraphics[width=\linewidth]{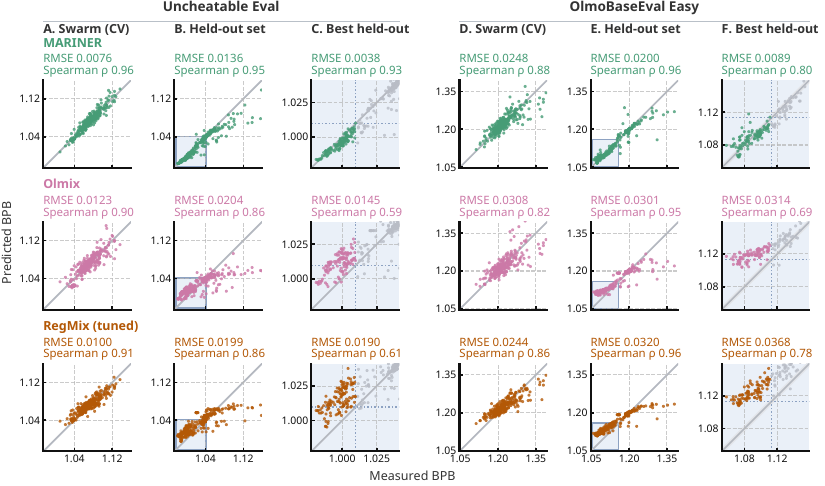}
\caption{MARINER predicts held-out mixtures with the lowest error. Only MARINER correctly predicts losses below the best swarm run's for nearly all held-out mixtures that beat it. Predicted against measured BPB at the proxy scale for Uncheatable Eval (A--C) and OlmoBaseEval Easy (D--F): the swarm runs, cross-validated (CV; A, D), and the held-out set (B, E). C and F enlarge the tinted windows and color the held-out mixtures that beat the best swarm run. Dotted lines mark the best swarm run's measured loss on both axes; bands show $\pm$1 std of the proportional repeats; above each panel are the RMSE and Spearman's $\rho$, which in C and F score only the colored mixtures.}
\label{fig:fit-quality}
\end{figure}

At the proxy scale (Qwen3 360M/1.6B), MARINER predicts the losses of held-out mixtures more accurately than Olmix and tuned RegMix (Figure~\ref{fig:fit-quality}), most clearly for the lowest-loss mixtures, which require extrapolating beyond the swarm's runs.

Figure~\ref{fig:fit-quality} shows out-of-sample predictions for two sets of mixtures. Each swarm run is predicted by a fit that leaves out the fold containing it; the folds cluster similar mixtures rather than split runs at random, so each fold is a region of mixtures absent from its training data (Appendix~\ref{app:fitting}). The frozen held-out set holds 505 further proxy runs on mixtures proposed or designed during development, and no model is fitted to them (Appendix~\ref{app:hyperparameters}). It covers 425 mixtures on Uncheatable Eval and 264 on OlmoBaseEval Easy, of which 126 and 95 have lower loss than the best swarm run (Figure~\ref{fig:fit-quality}C and F). To justify training a new mixture over simply choosing the best swarm run, a surrogate should predict an improvement over the best swarm run’s measured loss. MARINER correctly predicts such an improvement for nearly all held-out mixtures that beat the best swarm run, whereas Olmix and tuned RegMix miss most of them.

MARINER also ranks unseen mixtures more accurately in two further swarms, Llama 160M/1.2B and Llama 200M/6B, which share the main swarm's partition and target token budget but differ in architecture, optimizer, and proxy scale (Appendix~\ref{app:hyperparameters}). In all three swarms, MARINER's predictions rank mixtures better than those of Olmix and of two RegMix variants, the released implementation and our tuned version (Table~\ref{tab:a-ablations-full}). Removing the harm term or replacing epochs with weights lowers this ranking accuracy in every swarm. Of the additional nonlinear baselines in Table~\ref{tab:a-ablations-full}, a natural cubic spline, with 158 parameters per task compared with MARINER's 83, ranks the full Qwen3 360M/1.6B swarm slightly better than MARINER under cross-validation, so we also trained its proposals (Section~\ref{sec:baseline-validation}). It predicts the held-out set less accurately than MARINER, and its rank correlation on the OlmoBaseEval Easy mixtures that beat the best swarm run is negative (Table~\ref{tab:a-fit-quality}).

\subsection{\texorpdfstring{MARINER identifies the lowest-loss mixtures accurately}{MARINER identifies the lowest-loss mixtures accurately}}
\label{sec:identification}

\begin{figure}[htbp]
\centering
\includegraphics[width=0.92\linewidth]{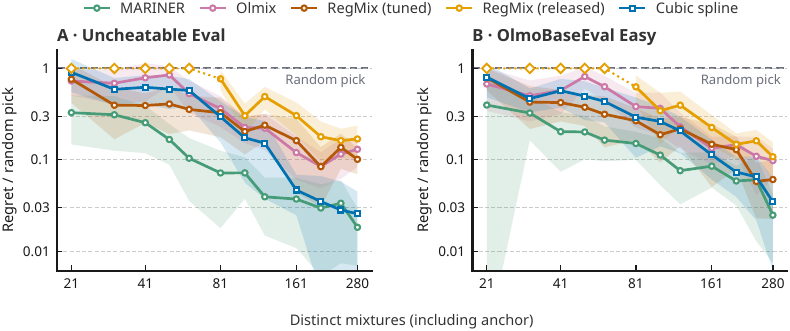}
\caption{MARINER selects runs with lower regret than Olmix and both RegMix variants at nearly every swarm size. Uncheatable Eval (A) and OlmoBaseEval Easy (B) on the Qwen3 360M/1.6B swarm. Each model selects the run it predicts lowest; regret is that run's excess loss over the fold's best, relative to a random pick (lower is better). Bands show 95\% $t$-intervals over ten subset/fold draws; hollow diamonds indicate constant fits for released RegMix. Y-axis is log scale.}
\label{fig:r6}
\end{figure}

Because regression-based data mixing proposes the mixture with the lowest predicted loss, the model must identify which mixtures have the lowest loss, not only predict typical mixtures accurately. MARINER does so better than the baselines in two tests: selecting among the swarm's runs (Figure~\ref{fig:r6}) and identifying the lowest-loss mixture among the models' proposals (Figure~\ref{fig:proposal-predictions}).

MARINER chooses mixtures closer to the best available one than the baselines do, at nearly every swarm size (Figure~\ref{fig:r6}). To test this, we split random subsets of the swarm into five folds, fit each model to four of them, and let it choose the run it predicts lowest in the fifth. Its regret is how much higher that run's loss is than the fold's best. Figure~\ref{fig:r6} reports regret relative to a random pick, so one is no better than random and zero is the best run. The natural cubic spline, the closest baseline with the full swarm, has roughly two to five times MARINER's regret with fewer than about 120 runs.

\subsection{\texorpdfstring{MARINER's mixtures have the lowest measured loss}{MARINER's mixtures have the lowest measured loss}}
\label{sec:baseline-validation}

\begin{figure}[htbp]
\centering
\includegraphics[width=\linewidth]{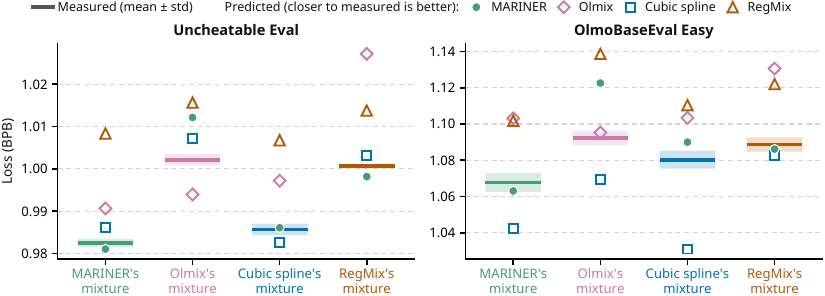}
\caption{MARINER's mixtures have the lowest measured loss on both objectives. Predicted and measured loss of each model's mixture at the proxy scale (Qwen3 360M/1.6B, $3\times10^{18}$ FLOPs). Each column is the mixture one model proposed: the bar is its measured loss (mean $\pm$ std over three trainer seeds) in that model's color, and the markers are all four models' predicted losses for it. Olmix and tuned RegMix regularize their optimization, so their mixtures need not minimize their own predicted losses.}
\label{fig:proposal-predictions}
\end{figure}

MARINER's mixtures have lower measured loss than those of every tested baseline, including tuned RegMix and the best of 45 Olmix cap and KL settings, and than the best swarm mixture retrained at the same seeds (Figure~\ref{fig:proposal-predictions}; Tables~\ref{tab:a-baseline-validation} and~\ref{tab:a-olmix-cap-kl}). MARINER's predicted loss is also the closest to the measured loss at every mixture in Figure~\ref{fig:proposal-predictions} except Olmix's, and only MARINER correctly predicts that its own mixture has the lowest loss on both objectives. Tuned RegMix orders the four mixtures correctly on OlmoBaseEval Easy, so its mixture's higher loss comes from its regularized optimization rather than from its predicted losses (Table~\ref{tab:a-regmix-argmin}).

While proportional mixing trains on every bucket for 0.9 epochs, MARINER instead trains on code, math, and most synthetic sources for several epochs for both objectives, and trains on most Common Crawl buckets for fewer epochs (Figure~\ref{fig:mixture-epochs}). Each mixture also repeats the sources that correspond to its objective:
\begingroup
\setlength{\intextsep}{8pt}
\setlength{\abovecaptionskip}{6pt}
\begin{figure}[htbp]
\centering
\includegraphics[width=\linewidth]{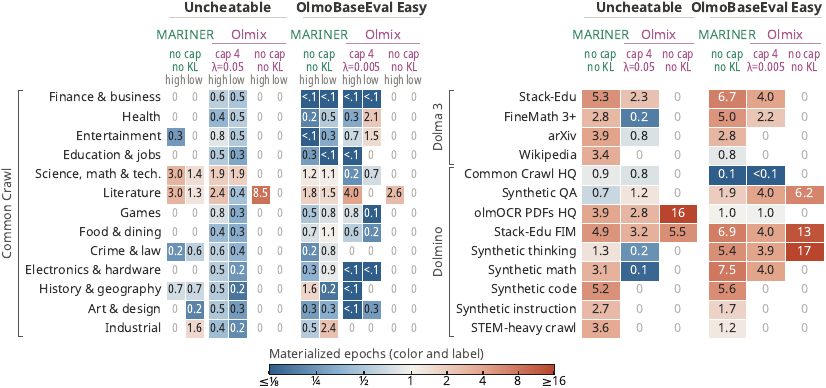}
\caption{MARINER sets each bucket's epoch count from its fitted benefit and harm. The epoch cap bounds Olmix's epochs from above, and its unregularized mixtures concentrate on a few buckets. The number of epochs of each data bucket in the mixtures proposed from the Qwen3 360M/1.6B swarm. Rows group data buckets by source; columns in each half show MARINER and Olmix mixtures optimized for Uncheatable Eval (left) or OlmoBaseEval Easy (right). Colors and numbers show epochs. Proportional mixing trains on every bucket for 0.9 epochs.}
\label{fig:mixture-epochs}
\end{figure}
\endgroup
\begin{itemize}[leftmargin=1.2em,topsep=2pt,itemsep=1pt]
\item \textbf{Uncheatable Eval} is a language-modeling evaluation: it measures BPB on recent documents from arXiv, Wikipedia, GitHub, BBC News, and AO3 fiction. Its mixture trains on the matching buckets for three to five epochs: arXiv, the high-quality olmOCR PDFs, Wikipedia, the code buckets, and the high-quality Common Crawl literature and science buckets. No swarm run trained on the high-quality olmOCR PDFs or the literature bucket for as many epochs (Appendix~\ref{app:support}). The mixture trains on synthetic QA for 0.7 epochs, fewer than proportional mixing.
\item \textbf{OlmoBaseEval Easy} is a task evaluation: it measures BPB on the correct answer to each question in 51 math, code, and question-answering tasks. Its mixture trains on the math and code buckets and on synthetic thinking for five to seven and a half epochs. It also trains on synthetic QA, question-answer pairs in the format of the tasks, for 1.9 epochs, about twice as many as proportional mixing. It trains on arXiv, Wikipedia, the high-quality olmOCR PDFs, and the high-quality Common Crawl literature and science buckets for about one to three epochs, fewer than the Uncheatable Eval mixture's three to four.
\end{itemize}
On OlmoBaseEval Easy, Olmix's mixture stops several buckets at its four-epoch cap. Olmix's unregularized proposals concentrate on a few buckets (Section~\ref{sec:monotone}). With no KL penalty and a cap of 4, 8, or 12 epochs, its proposals give zero weight to 27 to 35 of the 39 buckets. With the deployed KL weights, they give zero weight to 4 buckets on Uncheatable Eval and 12 on OlmoBaseEval Easy (Table~\ref{tab:a-olmix-cap-kl}). The KL penalty restores omitted buckets because its derivative tends to $-\infty$ as a bucket's weight approaches zero (Appendix~\ref{app:kl-identity}). Like the cap, it applies one weight to every bucket. MARINER instead sets each repeated bucket's epoch count from its own fitted benefit and harm.

\subsection{\texorpdfstring{MARINER's variants propose mixtures with nearly the same loss}{MARINER's variants propose mixtures with nearly the same loss}}
\label{sec:ablations}

\Needspace{15\baselineskip}
\begin{wraptable}{r}{0.48\linewidth}
\vspace{-2ex}
\setlength{\abovecaptionskip}{0pt}
\caption{MARINER's three variants propose mixtures within 0.002 BPB of MARINER's, closer than any baseline's mixture or the best swarm mixture. Measured Uncheatable Eval BPB at Qwen3 360M/1.6B, as mean $\pm$ std over three trainer seeds; the best swarm mixture is retrained at the same seeds. Lowest in bold.}
\label{tab:ablations}
\vspace{3pt}
\footnotesize
\begin{tabular*}{\linewidth}{@{}l@{\extracolsep{\fill}}r@{}}\toprule
Mixture & Uncheatable BPB \\
\midrule
MARINER & {\boldmath$0.9825 \pm 0.0010$} \\
\quad fully convex objective & $0.9831 \pm 0.0011$ \\
\quad additive form & $0.9842 \pm 0.0005$ \\
\quad per-bucket threshold & {\boldmath$0.9825 \pm 0.0011$} \\
\midrule
Natural cubic spline & $0.9857 \pm 0.0014$ \\
Quadratic & $0.9862 \pm 0.0003$ \\
RegMix (tuned) & $1.0006 \pm 0.0004$ \\
Olmix & $1.0022 \pm 0.0014$ \\
Kernel ridge & $1.0039 \pm 0.0012$ \\
\midrule
Best swarm mixture & $1.0080 \pm 0.0019$ \\
\bottomrule
\end{tabular*}
\vspace{-6pt}
\end{wraptable}
We trained the mixtures proposed by three variants of MARINER, each of which changes one design choice (Appendix~\ref{app:response-ablations}): a fully convex objective, whose harm grows linearly in epochs; an additive form, which adds the bucket terms to the loss instead of to the log of the reducible loss; and a separate harm threshold for each bucket. All three variants' mixtures measure within 0.002 BPB of MARINER's on Uncheatable Eval (Table~\ref{tab:ablations}) and within seed noise of it on OlmoBaseEval Easy (Table~\ref{tab:a-baseline-validation}). The fully convex and additive variants generally rank swarm mixtures less accurately than MARINER, and the per-bucket-threshold variant does not consistently rank them better despite its added parameters (Table~\ref{tab:a-ablations-full}). MARINER therefore keeps the harm in log epochs, the exponential link, and the shared threshold. Appendix~\ref{app:surrogate-comparisons} gives the rankings, trained mixtures, and learning curves of further MARINER variants and baselines.

\FloatBarrier
\section{Results}
\label{sec:results}
\label{sec:results-pretraining}

MARINER and Olmix each propose one mixture per objective, Uncheatable Eval and OlmoBaseEval Easy, by optimizing their regressions at the proxy scale (Qwen3 360M/1.6B, $3\times10^{18}$ FLOPs; Section~\ref{sec:methods} and Figure~\ref{fig:mixture-epochs}). We train these mixtures, proportional mixing, and UniMax-8 at three larger compute scales, up to $10^{21}$ FLOPs (Section~\ref{sec:scaling-ladder}). MARINER's mixtures have the lowest loss at every scale (Section~\ref{sec:results-scale}), and their gains extend to accuracy and the other objective (Section~\ref{sec:results-transfer}).

\subsection{\texorpdfstring{MARINER's mixtures have the lowest loss at every compute scale}{MARINER's mixtures have the lowest loss at every compute scale}}
\label{sec:results-scale}

\begin{figure}[htbp]
\centering
\includegraphics[width=\linewidth]{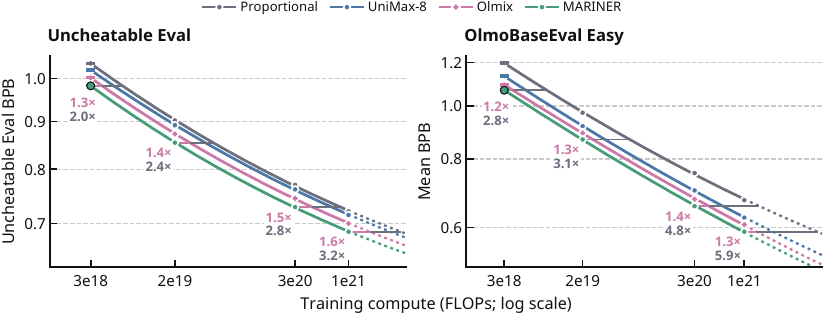}
\caption{MARINER lowers loss relative to every baseline at every compute scale. Uncheatable Eval (left) and OlmoBaseEval Easy (right). Horizontal segments show estimated training compute for Olmix or proportional mixing to match MARINER's loss; labels give compute multipliers. Olmix uses a four-epoch cap with KL weight 0.05 (left) or 0.005 (right).}
\label{fig:r1}
\end{figure}

On both objectives, MARINER's mixtures have lower loss than proportional mixing, UniMax-8, and Olmix at every compute scale (Figure~\ref{fig:r1} and Table~\ref{tab:scaling-main}). We extrapolated fitted scaling laws to estimate the training compute that each baseline needs to match MARINER's loss at $10^{21}$ FLOPs, excluding the compute used to train the proxy swarm, which both MARINER and Olmix use (Figure~\ref{fig:r1}, Appendix~\ref{app:compute-equivalence}). Proportional mixing needs 3.2 times MARINER's compute on Uncheatable Eval and 5.9 times on OlmoBaseEval Easy, and Olmix needs 1.6 and 1.3 times.

\begin{table}[!ht]
\caption{MARINER's objective-specific mixtures achieve the lowest loss at every measured scale. Columns give training FLOPs from the proxy scale ($3\times10^{18}$) to $10^{21}$. At the proxy scale, BPB entries are mean $\pm$ std over eleven proportional runs or three trainer seeds for other mixtures. Accuracy averages OlmoBaseEval Easy's 51 components at $10^{21}$ FLOPs, with that objective's mixtures.}
\label{tab:scaling-main}
\centering
\footnotesize
\setlength{\tabcolsep}{2.5pt}
\renewcommand{\arraystretch}{0.92}
\resizebox{\ifdim\width>\linewidth\linewidth\else\width\fi}{!}{\begin{tabular}{lrrrrrrrrr}
\toprule
Mixture & \multicolumn{4}{c}{Uncheatable Eval BPB} & \multicolumn{4}{c}{OlmoBaseEval Easy mean BPB} & Accuracy \\
\cmidrule(lr){2-5}\cmidrule(lr){6-9}\cmidrule(lr){10-10}
 & $3\!\times\!10^{18}$ & $2\!\times\!10^{19}$ & $3\!\times\!10^{20}$ & $10^{21}$ & $3\!\times\!10^{18}$ & $2\!\times\!10^{19}$ & $3\!\times\!10^{20}$ & $10^{21}$ & $10^{21}$ \\
\midrule
Proportional & $1.038\!\pm\!0.001$ & 0.902 & 0.770 & 0.721 & $1.198\!\pm\!0.004$ & 0.972 & 0.754 & 0.673 & 30.1\% \\
UniMax-8 & $1.021\!\pm\!0.002$ & 0.892 & 0.762 & 0.715 & $1.133\!\pm\!0.004$ & 0.918 & 0.701 & 0.625 & 32.7\% \\
Olmix & $1.002\!\pm\!0.001$ & 0.873 & 0.745 & 0.700 & $1.092\!\pm\!0.004$ & 0.892 & 0.676 & 0.607 & 35.1\% \\
MARINER & $\mathbf{0.982}\!\pm\!0.001$ & \textbf{0.854} & \textbf{0.729} & \textbf{0.686} & $\mathbf{1.068}\!\pm\!0.005$ & \textbf{0.868} & \textbf{0.656} & \textbf{0.589} & \textbf{36.4\%} \\
\bottomrule
\end{tabular}}
\end{table}

\Needspace{8\baselineskip}\subsection{\texorpdfstring{MARINER's gains extend to accuracy and to the objective it was not optimized for}{MARINER's gains extend to accuracy and to the objective it was not optimized for}}
\label{sec:results-transfer}

\begin{figure}[!ht]
\centering
\includegraphics[width=\linewidth]{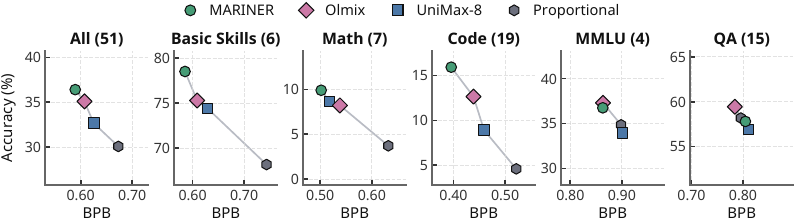}
\caption{Accuracy follows loss: at $10^{21}$ FLOPs, MARINER's mixture has the lowest BPB and the highest mean accuracy. Accuracy (Appendix~\ref{app:accuracy}) against BPB for four mixtures on OlmoBaseEval Easy. Panels show equal-weight means over component groups (counts in parentheses); lines connect mixtures in BPB order. Axes span 15 points and 0.2 BPB.}
\label{fig:accuracy}
\end{figure}

At $10^{21}$ FLOPs, mean accuracy on OlmoBaseEval Easy follows the four mixtures' BPB ordering: MARINER's mixture, optimized for this BPB, reaches 36.4\%, against 30.1\% for proportional mixing (Figure~\ref{fig:accuracy}). MARINER lowers BPB relative to proportional mixing on 38 of the 51 tasks in OlmoBaseEval Easy, and accuracy rises on 36 of these 38 (Table~\ref{tab:a-accuracy-components}). The largest accuracy gains are in basic skills, math, and code. Optimizing the mean worsens some components (Section~\ref{sec:analysis-tradeoffs}).

\begin{figure}[htbp]
\centering
\includegraphics[width=\linewidth]{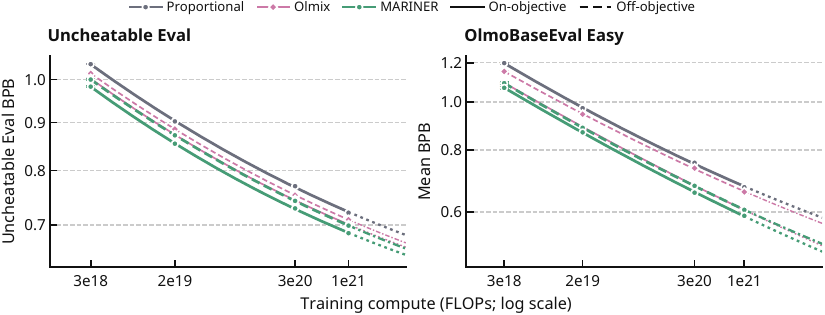}
\caption{MARINER outperforms Olmix both on- and off-objective. Loss on Uncheatable Eval (left) and OlmoBaseEval Easy (right). Solid curves show each method's on-objective mixture, optimized for the plotted objective; dashed curves its off-objective mixture.}
\label{fig:off-objective}
\end{figure}

MARINER's and Olmix's mixtures also have lower loss than proportional mixing on the objective they were not optimized for, and on that objective MARINER's mixture has lower loss than Olmix's at every compute scale (Figure~\ref{fig:off-objective}). About half of each objective's components are code or STEM-related, likely enabling this transfer.

\Needspace{19\baselineskip}\subsection{\texorpdfstring{An earlier version of MARINER chose the mixture of a 67B production run}{An earlier version of MARINER chose the mixture of a 67B production run}}
\label{sec:large-scale}
\begin{wrapfigure}[21]{r}{0.5\linewidth}\centering
\vspace{-12pt}
\includegraphics[width=\linewidth]{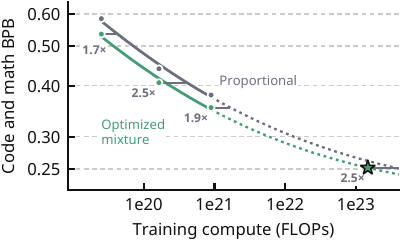}
\setlength{\abovecaptionskip}{3.7pt}\caption{In the 67B run's recipe, proportional mixing needs 1.7 to 2.5 times the compute to match the optimized mixture's loss. Each point is a smaller model trained under simulated epoching; the star marks the 67B run's final checkpoint. Segments show the compute proportional mixing needs to match each point; labels give multipliers. Appendix~\ref{app:large-scale} defines the metric and describes the fitted laws.}
\label{fig:large-scale-target}
\vspace{-10pt}
\end{wrapfigure}
A 67B-parameter mixture-of-experts model (2B active parameters), trained on 10T tokens, chose its data mixture by fitting an earlier, two-phase version of MARINER. The fit used 840 proxy runs, and the mixture was a two-phase schedule over 168 buckets, with the second phase covering the last 20\% of training. Its objective was the loss on the swarm's code and math tasks, with penalties that favor mixtures near proportional mixing. On three smaller models (0.7B to 4.8B parameters) trained in the 67B run's recipe and scored on HumanEval and GSM8K, the code and math tasks in its objective, the optimized mixture lowers loss at every size, and proportional mixing would need 1.7 to 2.5 times the compute to match it (Figure~\ref{fig:large-scale-target}). Extrapolating about 165 times further, proportional mixing would need an estimated 2.5 times the 67B run's compute to reach its loss (Appendix~\ref{app:large-scale}). A related semi-parametric Gaussian-process regression, with a harm term similar to MARINER's, also set the revised data mixture of a subsequent 535B-parameter mixture-of-experts model (23B active) trained on 18T tokens \citep{heldCurating25Trillion2026}.

\FloatBarrier
\section{Analysis}
\label{sec:analysis}

\subsection{Optimizing an objective's mean worsens some of its components}
\label{sec:analysis-tradeoffs}

MARINER's full-objective mixtures do not lower the loss below proportional mixing on Uncheatable Eval's AO3, BBC News, Wikipedia components, or on the question answering components in OlmoBaseEval Easy. MARINER's mixtures optimized for only these components lower their loss more than Olmix's do, but both raise the full-objective loss above proportional mixing (Figure~\ref{fig:component-tradeoffs}). The same fitted model can generate a proposal for any other weighting of an objective's components.

\begingroup
\setlength{\intextsep}{4pt}
\setlength{\abovecaptionskip}{4pt}
\begin{figure}[!htbp]
\centering
\includegraphics[width=\linewidth]{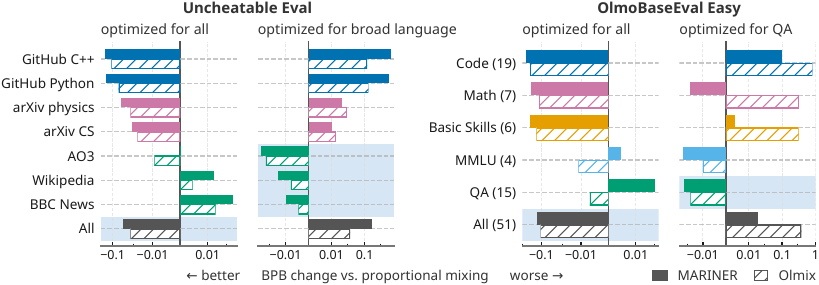}
\caption{Mixtures optimized for the full objective worsen a few components, and mixtures optimized for only those components worsen the full objective. Uncheatable Eval (left) and OlmoBaseEval Easy (right), optimizing all components or only the shaded ones. Bars show BPB changes from proportional mixing at $3\times10^{18}$ FLOPs (negative is better; symmetric log axes). Filled bars are MARINER, outlines Olmix; All is the aggregate. Values average three seed-matched runs.}
\label{fig:component-tradeoffs}
\end{figure}
\endgroup

\subsection{\texorpdfstring{Optimal epoch counts differ across bucket-task pairs}{Optimal epoch counts differ across bucket-task pairs}}
\label{sec:epoch-caps}

\begin{figure}[htbp]
\centering
\includegraphics[width=\linewidth]{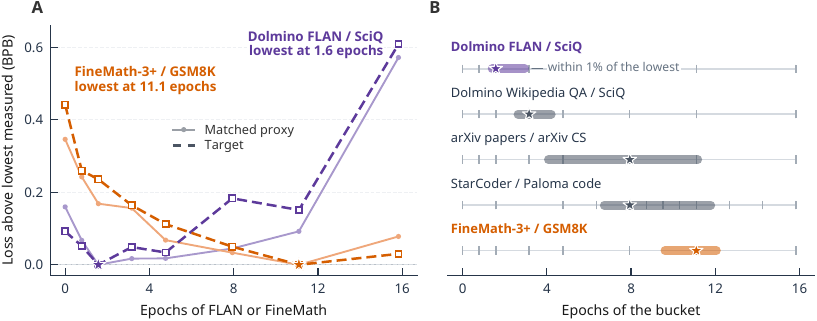}
\caption{Optimal epoch counts differ across bucket-task pairs. (A) Loss on SciQ (Dolmino FLAN) or GSM8K (FineMath-3+) above its lowest measured value. Both buckets are downsampled to 190M tokens, so they differ only in content, and mixed with unrepeated web text; proxies at the targets' TPP (17M/166M) draw subsets for simulated epoching of the targets (301M/3.0B). (B) Epochs at which matched proxies stay within 1\% of each pair's lowest loss, for five buckets prepared the same way. Stars mark the lowest measured loss.}
\label{fig:domain-repetition}
\end{figure}

Different bucket-task pairs have different optimal epoch counts \citep{liScalingDomainData2026}. Across five buckets prepared the same way, the epochs at which matched proxies stay within 1\% of each pair's lowest loss run from 1.4--2.9 for FLAN on SciQ to 9.6--12.1 for FineMath on GSM8K (Figure~\ref{fig:domain-repetition}B). We mixed Nemotron-CC web text, which is never repeated, with either Dolmino FLAN \citep{longpreFlanCollectionDesigning2023,olmoOlmo32025}, evaluated on SciQ \citep{welblCrowdsourcingMultipleChoice2017}, or FineMath-3+ \citep{allalSmolLM2WhenSmol2025}, evaluated on GSM8K \citep{cobbeTrainingVerifiersSolve2021}, with both buckets downsampled to the same size (Figure~\ref{fig:domain-repetition}A). Under simulated epoching, the proxies place both minima where the target runs do, and FineMath's optimal epoch count is about seven times FLAN's.

Olmo~3, MAI-Thinking-1, and Bienenelfe use epoch caps in their training recipes \citep{olmoOlmo32025,microsoftaiMAIThinking12026,alphaBienenelfeSovereignEuropean2026}. We study Olmix's formulation, which sets the same limit of $K$ epochs for every bucket in the target run (Equation~\ref{eq:olmix-selection}). Such a cap can mitigate a regression's bias toward repetition. \citet{jagannathanRiskReductionLarge2003} showed that in portfolio optimization, a binding limit on an asset's weight acts like lowering the asset's estimated return, which helps when that estimate is biased upward and hurts when the asset's optimal weight exceeds the limit. Olmix's monotone fits are misspecified when repetition eventually becomes harmful. Without a cap, Olmix's proposals concentrated on a few heavily repeated buckets (Figure~\ref{fig:mixture-epochs}). A cap helps mainly by moving weight from these buckets to others. In the FLAN and FineMath sweeps (Figure~\ref{fig:domain-repetition}A), Olmix's FineMath fit falls monotonically, so Olmix proposes as much FineMath as each cap allows. Its FLAN fit rises monotonically, so Olmix proposes no FLAN under any cap, even though about 1.6 epochs of FLAN lower the loss.

\subsection{\texorpdfstring{Improvements over proportional mixing transfer to proxies of other architectures and scales}{Improvements over proportional mixing transfer to proxies of other architectures and scales}}
\label{sec:analysis-transfer}

\begin{figure}[htbp]
\centering
\includegraphics[width=\linewidth]{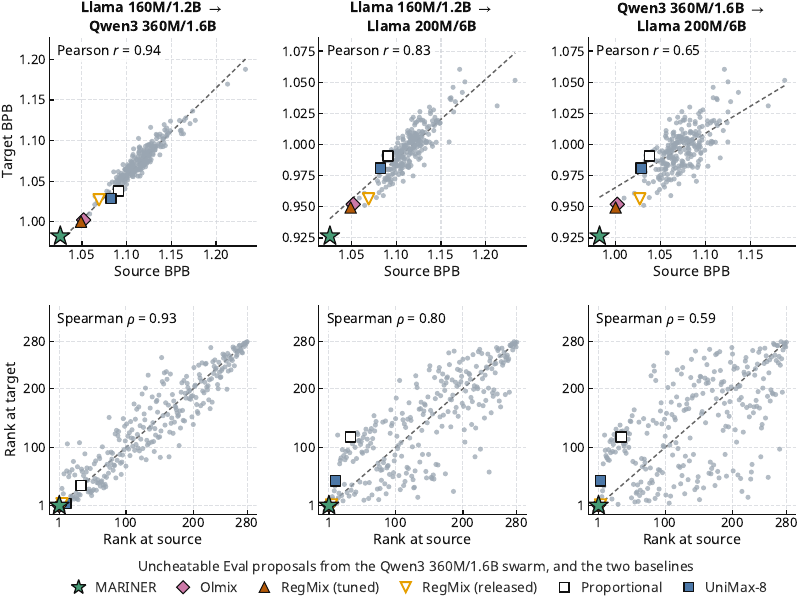}
\caption{MARINER's proposal beats every swarm mixture at all three proxy settings, even though the settings rank the swarm differently. Top: Uncheatable Eval BPB for 280 swarm mixtures; bottom: their ranks. Columns compare pairs of model sizes and token budgets. Markers show proposals learned from Qwen3 360M/1.6B and fixed baselines, evaluated at each setting. Dashed lines show least-squares fits (top) and equal ranks (bottom).}
\label{fig:r3}
\end{figure}

The three 39-bucket swarms train their proxies at different settings, Qwen3 360M/1.6B, Llama 160M/1.2B, and Llama 200M/6B, which differ in architecture, optimizer, model size, and token budget (Appendix~\ref{app:hyperparameters}). We trained each method's Uncheatable Eval proposal from the Qwen3 360M/1.6B swarm at all three proxy settings (Figure~\ref{fig:r3}). MARINER's proposal outperforms every swarm mixture and every baseline at each setting.

This transfer holds even though the three settings order the 280 swarm mixtures differently by Uncheatable Eval loss (Figure~\ref{fig:r3}, bottom). The orders at Qwen3 360M/1.6B and Llama 200M/6B agree least (Spearman 0.59), yet the best swarm mixture at Qwen3 360M/1.6B still ranks second of 280 at Llama 200M/6B. A mixture's lead over a strong baseline transfers more reliably than its rank in the swarm: MARINER's, Olmix's, and tuned RegMix's proposals each improve on proportional mixing by about the same amount at all three settings.

\FloatBarrier
\Needspace{26\baselineskip}
\subsection{\texorpdfstring{Prediction error grows with noise and with distance from the swarm, where MARINER mostly overestimates loss}{Prediction error grows with noise and with distance from the swarm, where MARINER mostly overestimates loss}}
\label{sec:analysis-floor}
\label{sec:results-downstream}

\begin{wrapfigure}{r}{0.5\linewidth}
\centering
\vspace{-12pt}
\includegraphics[width=\linewidth]{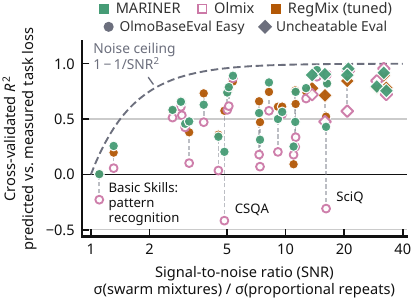}
\caption{Task predictability improves with signal-to-noise ratio. Points show each surrogate's cross-validated $R^2$; dashed segments join values for the same task. The curve shows the approximate noise ceiling (Appendix~\ref{app:snr}); labels identify tasks with negative Olmix $R^2$.}
\label{fig:r7}
\vspace{-10pt}
\end{wrapfigure}
How well an objective can be optimized depends on how much its loss varies across mixtures, relative to the noise of single proxy runs (Appendix~\ref{app:reliability}). We measure this with each task's signal-to-noise ratio (SNR): the standard deviation of its loss across the swarm's mixtures, divided by the standard deviation across the ten repeated runs of the proportional mixture. A high SNR means that the mixture, rather than the noise of single runs, accounts for most of the variation in a task's loss across the swarm. At a low SNR, single runs cannot reliably tell the mixtures apart: if noise is the same at every mixture, even exact predictions of each mixture's expected loss explain at most $1-1/\mathrm{SNR}^2$ of the variation in the measured loss, the approximate noise ceiling in Figure~\ref{fig:r7}. Uncheatable Eval components have higher SNRs than most OlmoBaseEval Easy components, and all three surrogates generally predict tasks with higher SNRs more accurately (Figure~\ref{fig:r7}).

\begin{figure}[htbp]
\centering
\includegraphics[width=\linewidth]{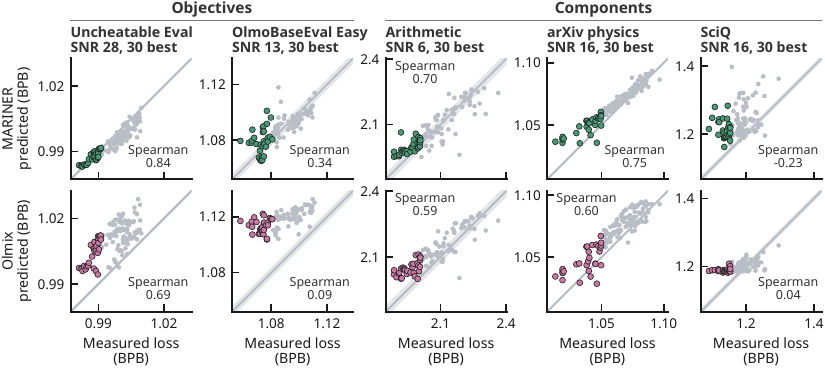}
\caption{MARINER's predictions of the best held-out mixtures are mostly pessimistic. On each panel's 30 lowest-loss held-out mixtures, they put arXiv physics largely in measured order but SciQ partly in reverse. Predicted versus measured BPB on each objective (left) and component (right, ordered by signal-to-noise ratio). Rows show MARINER (top) and Olmix (bottom), sharing axes within each column. Grey points are the other held-out mixtures below the best swarm run on the panel's objective (Figure~\ref{fig:fit-quality}C and F). Shading marks one proportional-repeat std around equality.}
\label{fig:analysis-floor}
\end{figure}

Although predictive accuracy generally rises with the SNR, MARINER predicts the losses of the best held-out mixtures far better for some tasks than for others with similar SNRs. For example, arXiv physics and SciQ have similar SNRs, yet on the held-out mixtures with the lowest measured loss, MARINER's predictions put the arXiv physics mixtures largely in their measured order and the SciQ mixtures partly in reverse (Figure~\ref{fig:analysis-floor}).

\Needspace{21\baselineskip}
\begin{wrapfigure}{r}{0.46\linewidth}
\centering
\setlength{\abovecaptionskip}{3pt}
\includegraphics[width=\linewidth]{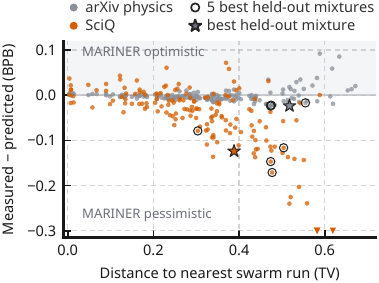}
\caption{MARINER overestimates SciQ loss more for held-out mixtures farther from the swarm, whereas arXiv physics shows no comparable overestimate. Distance is total variation to the nearest swarm run.}
\label{fig:analysis-extrapolation}
\end{wrapfigure}
The best held-out SciQ mixtures repeat code and synthetic QA more often than nearly every swarm run. MARINER overestimates their loss, and the overestimate grows with the distance from the swarm (Figure~\ref{fig:analysis-extrapolation}). These inflated loss predictions can keep the optimizer from proposing useful mixtures in this sparsely sampled region.

Overestimating a mixture's loss can only keep the optimizer from proposing it, whereas underestimating it can make the optimizer propose a mixture much worse than predicted. This is the optimizer's curse \citep{smithOptimizersCurseSkepticism2006}, which also leads portfolio optimization to overweight assets with overestimated expected returns \citep{michaudMarkowitzOptimizationEnigma1989}. Optimistic surrogates therefore need their proposals regularized, for example by an epoch cap or a KL penalty: Olmix underestimates the loss of its unregularized proposals by 0.13 to 0.23 BPB on the two objectives (Appendix~\ref{app:olmix-kl}), and the additional nonlinear baselines by up to 0.07 BPB (Table~\ref{tab:a-baseline-validation}). MARINER's predictions of the best held-out mixtures are instead mostly pessimistic (Figure~\ref{fig:analysis-floor}). Its unregularized proposals measure within 0.005 BPB of its predictions on both objectives (Table~\ref{tab:a-baseline-validation}), and a KL penalty does not improve them (Appendix~\ref{app:mariner-kl}).

\FloatBarrier
\subsection{Two-phase schedules lower loss only slightly below the best single-phase mixture}
\label{sec:analysis-curricula}

Pretraining often ends with a midtraining phase that raises the share of high-quality data such as math, code, and filtered web text \citep{fengMaximizeYourDatas2024,olmoOlmo32025}. We therefore also tested whether optimizing the mixture of such a second phase jointly with the first lowers loss below the best single-phase mixture. A two-phase schedule can keep one mixture throughout, so the best schedule is at least as good as the best single-phase mixture. StarCoder has served as code midtraining data \citep{liuMidtrainingBridgesPretraining2025} and as a fine-tuning target \citep{kothaReplayingPretrainingData2026}, so we compared schedules with single-phase mixtures in the two-bucket experiments, which mix StarCoder with Nemotron-CC web text (Section~\ref{sec:swarm-design}).

\begin{figure}[htbp]
\centering
\includegraphics[width=\linewidth]{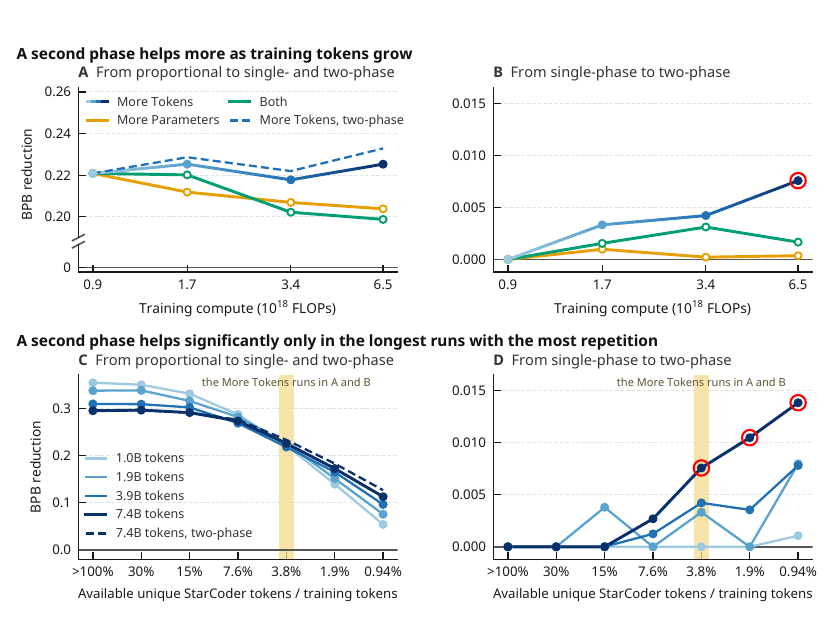}
\caption{Two-phase schedules lower programming-languages BPB only slightly below the best single-phase mixture. Proportional mixing has 3.6\% StarCoder and 96.4\% Nemotron-CC web text. In panels A and C, solid lines show the BPB reduction from proportional mixing to the best single-phase mixture. Dashed lines show the reduction to the best two-phase schedule, for More Tokens in panel A and for 7.4B tokens in panel C. Panels B and D show the two-phase gain, the best single-phase mixture's BPB minus the best schedule's. In panels A and B, all three paths start from a 210M-parameter model trained on 1.0B tokens. Panels C and D vary the token budget of the 210M-parameter model and the ratio of available unique StarCoder tokens to training tokens. Lower ratios mean more repetition. The three paths in panels A and B are at the 3.8\% setting, as highlighted in panels C and D. Filled points use mean losses over five fresh seeds, and hollow points use fitted quartic loss surfaces. Red rings mark gains that remain significant after Holm correction. Negative measured gains are drawn as zero. Appendix~\ref{app:curricula-sweeps} gives the tests and the measured gains, including negative ones (Figure~\ref{fig:a-curricula-sweeps}).}
\label{fig:curricula}
\end{figure}

With two buckets, a schedule has only two weights: the StarCoder weight for the first 80\% of training and for the last 20\%, during which the learning rate decays. We trained 70 to 125 schedules per setting, sampling both weights densely enough that the best single-phase mixture and the best schedule we found should be close to optimal for programming-languages BPB (Figure~\ref{fig:curricula}). We repeated this search at several token budgets, model sizes, and numbers of unique StarCoder tokens; fewer unique StarCoder tokens per training token mean more repetition at the same weight.

Choosing the mixture mattered far more than adding a second phase (Figure~\ref{fig:curricula}). A second phase helped significantly only when training was long and StarCoder was scarce: its gain grew with training tokens, not with model size, and was significant only at our largest token budget with the three smallest StarCoder subsets. Even in those runs, training the best single-phase mixture at most 20\% longer would reach the loss of the best schedule, by our fitted scaling laws (Appendix~\ref{app:curricula-sweeps}).

With 39 buckets, no schedule we sampled, designed by hand, or proposed with two-phase surrogates reliably beat our best single-phase mixtures (Appendix~\ref{app:curricula}). Our swarms may be too small for this search. A second phase doubles the dimension of the search space, and even our single-phase surrogates select better mixtures with larger swarms (Figure~\ref{fig:r6}).

It is also possible that even the best two-phase schedule over our buckets would lower loss only slightly below the best single-phase mixture. Larger gains from curriculum learning may require ordering examples within each source according to the concepts they introduce. \citet{jhaGenerativeCurriculumLearning2026}, for example, improved mathematical reasoning by presenting synthetic math problems in increasing grade order while holding the mixture of math and web text fixed. No choice of phase-specific mixture weights over these two sources could reproduce this ordering.

\FloatBarrier
\section{Related work}
\label{sec:related}
\label{sec:discussion}

Data-mixing methods have been classified into two groups by when the mixture is chosen: offline methods, which determine the mixture before the target run, and online methods, which update it using the target run itself \citep{liuRethinkingDataMixture2025}. Another survey, by \citet{chenDataMixingLarge2026}, uses a different axis, which separates static mixtures from dynamic ones, whose weights change during training. Online methods necessarily produce dynamic mixtures, and offline methods can produce them too, though much less commonly, as in the offline variant of RegMix-D \citep{zhaoRegMixDDynamicData2026} or the two-phase schedules of Section~\ref{sec:analysis-curricula}. We therefore review offline methods with static mixtures and online methods with dynamic ones, and group the methods in each by how they set the weights.
\par\noindent\emph{Offline methods with static mixtures.}
\begin{itemize}[leftmargin=1.2em,topsep=2pt,itemsep=1pt]
\item \textbf{Allocation rules} set the mixture without proxy runs on candidate mixtures: UniMax spread the training budget evenly across sources up to an epoch cap \citep{chungUniMaxFairerMore2023}, and UtiliMax balanced source sizes, diversity, and utilities estimated from reduced-scale ablations or by a language model \citep{heldOptimizingPretrainingData2025}. We compare MARINER with UniMax (Table~\ref{tab:scaling-main}), a strong baseline in Held et al.'s experiments.
\item \textbf{Proxy-reweighting methods} learn domain weights while training a small proxy: DoReMi upweighted domains with high excess loss over a reference model \citep{xieDoReMiOptimizingData2023}, and DoGE upweighted domains whose gradients aligned with the gradient of a target loss \citep{fanDoGEDomainReweighting2024}.
\item \textbf{Embedding methods} such as Chameleon average a proxy model's hidden states per domain and set the weights from the leverage scores of the domain affinity matrix \citep{xieChameleonFlexibleDatamixing2025a}.
\item \textbf{Offline swarm methods} such as RegMix and Olmix propose mixtures from regressions fitted to the losses or scores of proxy runs on sampled mixtures \citep{liuRegMixDataMixture2025,chenOlmixFrameworkData2026}. RegMix matched or beat DoReMi with a tenth of DoReMi's compute for choosing the mixture. Scale-aware mixing laws extended such regressions to other model sizes or token budgets, without pool-size or epoch inputs \citep{yeDataMixingLaws2025,geBiMixBivariateData2025,kangAutoScaleScaleAwareData2025,shukorScalingLawsOptimal2025,liCapacityAwareMixtureLaw2026}, and \citet{hamidiehDomainAwareScalingLaws2026} fitted a domain-aware scaling law to the reported pretraining mixtures of existing open-weight models. CLIMB fitted boosted trees over successive swarms \citep{diaoNemotronCLIMBCLusteringbasedIterative2025}. Offline swarm methods helped set the pretraining mixtures of the dense Olmo~3 models \citep[7B on 5.9T tokens and 32B on 5.5T;][]{olmoOlmo32025} and the mixture-of-experts models Laguna XS.2 \citep[33.4B total parameters, more than 30T tokens;][]{abadjiLagunaM1XS22026} and Bienenelfe \citep[78B total parameters, 20T tokens;][]{alphaBienenelfeSovereignEuropean2026}.
\end{itemize}
\noindent\emph{Online methods with dynamic mixtures.}
\begin{itemize}[leftmargin=1.2em,topsep=2pt,itemsep=1pt]
\item \textbf{Target-run reweighting methods} update domain weights from measurements of the target run itself: ODM used a multi-armed bandit over domains, ADO fitted per-domain scaling laws, and Aioli estimated a mixing law during training \citep{albalakEfficientOnlineData2023,jiangAdaptiveDataOptimization2024,chenAioliUnifiedOptimization2025}.
\item \textbf{Influence-based selection methods} score training examples or groups of them. During pretraining, MATES used a small model to predict which examples would most reduce loss on a reference set \citep{yuMATESModelAwareData2024}, and Group-MATES scored each candidate example given the examples already selected, capturing interactions within the group \citep{yuGroupLevelDataSelection2025}.
\end{itemize}
MARINER is an offline swarm method that fits each task's loss to the epochs of every bucket and proposes one fixed mixture for each objective. UniMax and Olmix instead bound each bucket's epochs from above with a cap (Section~\ref{sec:epoch-caps}). We trained the proposals of RegMix, a quadratic regression, a natural cubic spline, and kernel ridge regression (Section~\ref{sec:baseline-validation}; Table~\ref{tab:a-baseline-validation}), and of Olmix under epoch caps and KL penalties (Appendix~\ref{app:olmix-kl}).

At the same mixture, a proxy trained on fewer tokens from the full pools can see only fresh data from a source that the target repeats. \citet{liuRegMixDataMixture2025} noted that most data-mixing methods, theirs included, assume unlimited data per domain, and Olmix bounded each bucket's target epochs from above when proposing a mixture \citep{chenOlmixFrameworkData2026}. Simulated epoching downsamples each bucket by the ratio of proxy to target training tokens, so that at a given mixture the proxy trains on each bucket for as many epochs as the target does \citep{fengMaximizeYourDatas2024,heldOptimizingPretrainingData2025,zhouRepetitionMismatchWhy2026}. MiniMax and MAI also matched repetition in their data ablations \citep{minimaxMiniMax01ScalingFoundation2025,microsoftaiMAIThinking12026}. \citet{liScalingDomainData2026} recommended tuning epoch counts on smaller models at the target's tokens per parameter (TPP; Section~\ref{sec:proxy-config}). We used simulated epoching in our three single-phase 39-bucket swarms. In concurrent work, \citet{zhouRepetitionMismatchWhy2026} found that matching epochs improved the proxy's choice of mixture for a longer run of the same model, and in Section~\ref{sec:simulated-epoching}, matching epochs also improved the mixture that smaller proxies chose for a larger target at fixed TPP.

Most of the regressions above either include no repetition harm or have no parametric form. Olmix's per-task regression and the per-domain law of \citet{yeDataMixingLaws2025} add an exponential of a linear function of the weights to a floor. Like linear fits, they are monotone along every straight path between two mixtures and cannot fit a loss that falls and then rises along that path (Section~\ref{sec:monotone}). At a fixed model size and token budget, the additive law of \citet{shukorScalingLawsOptimal2025} and AutoScale \citep{kangAutoScaleScaleAwareData2025} give diminishing gains from additional tokens of a source, BiMix predicts each domain's loss from its own share \citep{geBiMixBivariateData2025}, and CAMEL uses latent-domain shares derived from the source weights \citep{liCapacityAwareMixtureLaw2026}. However, none predicts a loss change when a source has less unique data, so long as the mixture is fixed. In InfoLaw, the information learned from each quality bucket saturates with repetition, so the law predicts a higher loss for the same mixture when a bucket has less unique data, but it has no term that raises the loss under heavy repetition \citep{liuInfoLawInformationScaling2026}. RegMix and CLIMB fitted boosted trees, whose predictions change only at split thresholds \citep{liuRegMixDataMixture2025,diaoNemotronCLIMBCLusteringbasedIterative2025}. ADMIRE-BayesOpt used a Gaussian process to choose which mixture to evaluate next and at which proxy model size \citep{chenADMIREBayesOptAcceleratedData2025}. At Qwen3 360M/1.6B, tuned RegMix predicted held-out losses less accurately than MARINER (Section~\ref{sec:results-surrogates}). Its selections also had higher regret, and its proposed mixtures had higher measured loss (Sections~\ref{sec:identification}--\ref{sec:baseline-validation}).

A line of scaling laws for repeated data begins with \citet{muennighoffScalingDataConstrainedLanguage2023}, who discounted the value of successive epochs over a single finite corpus, making the benefit of repetition saturate asymptotically. \citet{lovelacePrescriptiveScalingLaws2026a} noted that this discount cannot represent a loss that rises from a minimum due to overfitting and introduced an additive overfitting penalty, which in their FineWeb experiments grew superlinearly with the number of epochs after the first and with model size relative to the unique data available. \citet{sedovaScalingLawsMixture2026} applied the discount to a scarce source mixed with generic data, added a linear penalty on that source's weight, and used the law to choose the epochs of up to two scarce domains. \citet{maoDataMixingMixture2026} fitted a quadratic response surface that also allows an interior optimum, but over the mixture weights rather than epochs, so it predicts the same loss for a mixture when a bucket has less unique data. MARINER fits, for each task, a saturating benefit and a harm that grows nonlinearly with each bucket's epochs (Section~\ref{sec:surrogate}). We fitted five published mixing laws, giving Sedova et al.'s law and InfoLaw separate parameters for each bucket (Appendix~\ref{app:response-ablations}). Of the five, only our per-bucket extension of Sedova et al.'s law ranked mixtures nearly as well as MARINER, but selected runs with higher regret at every swarm size (Figure~\ref{fig:a-learning-baselines}).

\section{\texorpdfstring{Limitations}{Limitations}}
\label{sec:limitations}
\label{sec:conclusion}

We fit MARINER at one proxy scale per swarm, and its fits do not predict how optimal epoch counts change with model size and token budget (Section~\ref{sec:proxy-config}). Our scaling ladder trained MARINER's proposals up to $10^{21}$ FLOPs, with epochs matched to a 6.33T-token target run that we did not train (Section~\ref{sec:results-scale}). MARINER needs new proxy runs for new or revised buckets or for a different target token budget. Our main swarm cost about $10^{21}$ FLOPs, but its proxies are small enough to run on preemptible accelerator instances. Olmix reused the relative weights of unchanged sources when fitting an updated mixture \citep{chenOlmixFrameworkData2026}. MARINER also proposes one fixed mixture: to revise the 535B run's mixture during training, we fitted a separate regression to a second swarm whose proxies resumed from one checkpoint (Section~\ref{sec:large-scale}), whereas online methods such as Aioli update the mixture from the target run's own losses \citep{chenAioliUnifiedOptimization2025}. MARINER optimizes only the evaluations in its objective: at the proxy scale, its mixtures lowered each objective's BPB relative to proportional mixing without lowering BPB on AO3, BBC News, and Wikipedia in Uncheatable Eval or on the question-answering group of OlmoBaseEval Easy (Section~\ref{sec:analysis-tradeoffs}). If decontamination missed benchmark examples, memorizing them could lower the proxies' loss and lead MARINER to favor the bucket that contains them. We measured both main proposals on both objectives and the OlmoBaseEval Easy proposal on the accuracy of its tasks, but tested neither on other benchmarks or after post-training. We fix the buckets before fitting and sample uniformly within each, so MARINER cannot change the share of Python among Stack-Edu's programming languages (Appendix~\ref{app:reliability}).

\ificlrfinal
\subsubsection*{Acknowledgements}

We thank Rohith Kuditipudi, Michael Ryan, Ahmed Ahmed, Yixin Wang, David Heineman, Francis Chua, and other members of Percy Liang's group and the Stanford NLP Group for discussions and feedback. This work was made possible by the Marin project's training framework and infrastructure. We thank David Hall, Russell Power, Rafal Wojdyla, Benjamin Feuer, and Larry Dial for their generous support, and Google's TPU Research Cloud (TRC) for the Cloud TPUs on which we trained all of our models.

This work was supported by DARPA's Super Intelligence Quantified (SIQ) program and by Schmidt Sciences. Any opinions, findings, conclusions, or recommendations expressed in this material are those of the authors and do not necessarily reflect the views of the Defense Advanced Research Projects Agency (DARPA) or the U.S. government.
\fi

\FloatBarrier
\bibliography{references}
\bibliographystyle{mariner}

\clearpage
\appendix
\renewcommand{\topfraction}{0.95}
\renewcommand{\bottomfraction}{0.95}
\renewcommand{\textfraction}{0.05}
\renewcommand{\floatpagefraction}{0.8}
\section{Experimental setup}
\label{app:details}

\subsection{Data buckets}
\label{app:buckets}

\begin{table}[htbp]
\caption{The 39 buckets of the partition with their pool sizes and shares of the corpus. To reduce the number of buckets, each Dolma~3 Common Crawl topic is split into only a high-quality (H) and a low-quality (L) bucket (quality tiers 10--19 and 0--9). Six of the 24 topics were absent from our download and from the \href{https://huggingface.co/datasets/allenai/dolma3_pool/tree/22cfa073795cb5c4216572edc72f4b66de033535/data}{January 2026 pool snapshot}: social life, software, software development, sports and fitness, transportation, and travel and tourism. We also omit five topics that the Dolma~3 Mix weights far below their natural share: adult content, fashion and beauty, home and hobbies, politics, and religion \citep[Section~3.4.4 and Figure~9a]{olmoOlmo32025}.}
\label{tab:a-buckets}
\centering
\footnotesize
\setlength{\tabcolsep}{3pt}
\begin{tabular}{lrr@{\hspace{1.2em}}lrr}
\toprule
Bucket & Tokens (B) & Share (\%) & Bucket & Tokens (B) & Share (\%) \\
\midrule
\multicolumn{3}{l}{\emph{Dolma 3 Common Crawl}} & \multicolumn{3}{l}{\emph{Dolma 3 Common Crawl, continued}} \\
Finance \& business (H) & 544.0 & 7.79 & History \& geography (H) & 135.1 & 1.93 \\
Finance \& business (L) & 259.2 & 3.71 & History \& geography (L) & 37.2 & 0.53 \\
Health (H) & 435.5 & 6.23 & Art \& design (H) & 114.2 & 1.63 \\
Health (L) & 185.6 & 2.66 & Art \& design (L) & 46.3 & 0.66 \\
Entertainment (H) & 423.4 & 6.06 & Industrial (H) & 81.7 & 1.17 \\
Entertainment (L) & 154.1 & 2.21 & Industrial (L) & 43.2 & 0.62 \\
Education \& jobs (H) & 251.3 & 3.60 & \multicolumn{3}{l}{\emph{Dolma 3 other}} \\
Education \& jobs (L) & 123.1 & 1.76 & Stack-Edu & 134.1 & 1.92 \\
Science, math \& tech. (H) & 243.0 & 3.48 & FineMath 3+ & 34.0 & 0.49 \\
Science, math \& tech. (L) & 110.9 & 1.59 & arXiv & 28.2 & 0.40 \\
Literature (H) & 258.3 & 3.70 & Wikipedia & 3.7 & 0.05 \\
Literature (L) & 68.9 & 0.99 & \multicolumn{3}{l}{\emph{Dolmino}} \\
Games (H) & 225.9 & 3.23 & Common Crawl HQ & 1,317.6 & 18.86 \\
Games (L) & 84.7 & 1.21 & Synthetic QA & 527.2 & 7.55 \\
Food \& dining (H) & 170.8 & 2.45 & olmOCR PDFs HQ & 205.9 & 2.95 \\
Food \& dining (L) & 84.1 & 1.20 & Stack-Edu FIM & 133.9 & 1.92 \\
Crime \& law (H) & 153.7 & 2.20 & Synthetic thinking & 39.9 & 0.57 \\
Crime \& law (L) & 69.0 & 0.99 & Synthetic math & 21.8 & 0.31 \\
Electronics \& hardware (H) & 132.6 & 1.90 & Synthetic code & 18.9 & 0.27 \\
Electronics \& hardware (L) & 62.3 & 0.89 & Synthetic instruction & 18.0 & 0.26 \\
 & &  & STEM-heavy crawl & 5.2 & 0.07 \\
\midrule
\multicolumn{3}{l}{Total, 39 buckets} & & 6,986.4 & 100.00 \\
\bottomrule
\end{tabular}
\end{table}

The partition also leaves out the Dolma~3 pool's olmOCR science PDFs due to data corruption in the published shards, and three corrupted shards of the synthetic instruction bucket. We later found that Dolmino also contained one source twice: the R1 reasoning traces, not listed on the dataset card's source table, are an exact copy of the general reasoning mix. The synthetic thinking bucket therefore holds only 37.4B unique tokens out of 39.9B total.

\subsection{Models and training configurations}
\label{app:hyperparameters}

The three swarms share the 39-bucket partition and the target token budget but differ in architecture, optimizer, and proxy scale (Table~\ref{tab:a-hyperparameters}). AdamH and MuonH are variants of Adam \citep{kingmaAdamMethodStochastic2017} and Muon \citep{jordan2024muon} that hold each linear weight matrix at its initial norm, and the warmup-stable-decay schedule follows \citet{huMiniCPMUnveilingPotential2024} \citep[see also][]{wenUnderstandingWarmupStableDecayLearning2024}. Table~\ref{tab:a-scaling-configurations} gives the model sizes and token budgets of the scaling ladder.

The 238 sampled mixtures of each swarm are the average mixtures $0.8\,w^{(0)}+0.2\,w^{(1)}$ of two-phase schedules, because each swarm was first trained with these schedules (Appendix~\ref{app:two-phase-swarms}). The schedules were selected from a constrained Sobol sequence by a model-informed D-optimal criterion. Surrogates are fitted only to the runs counted as the fit swarm. We use the additional proportional repeats to calibrate the floors and estimate noise (Appendix~\ref{app:fitting}). The held-out runs informed development but are never fitted. At Qwen3 360M/1.6B, the 505 held-out runs cover 425 distinct mixtures, some trained more than once, and 344 of them, on 264 mixtures, also have OlmoBaseEval Easy scores; each mixture's loss is the mean over its runs.

\begin{table}[htbp]
\caption{Model, optimizer, and swarm settings of the three 39-bucket swarms. Parameter counts give total and non-embedding values, and tokens per parameter use non-embedding parameters.}
\label{tab:a-hyperparameters}
\centering
\footnotesize
\setlength{\tabcolsep}{5pt}
\resizebox{\linewidth}{!}{\begin{tabular}{lrrr}
\toprule
 & Qwen3 360M/1.6B & Llama 160M/1.2B & Llama 200M/6B \\
\midrule
Architecture & Qwen3 & Llama & Llama \\
Layers & 10 & 10 & 12 \\
Hidden size & 896 & 768 & 768 \\
MLP intermediate size & 3,584 & 1,536 & 2,688 \\
Query / key-value heads & 7 / 7 & 8 / 8 & 12 / 12 \\
Head dimension & 128 & 96 & 64 \\
Total parameters & 358.3M & 157.5M & 201.1M \\
Non-embedding parameters & 128.5M & 59M & 102.6M \\
Embeddings & untied & tied & tied \\
Context length & 4,096 & 2,048 & 2,048 \\
Batch (sequences) & 128 & 128 & 128 \\
Training tokens & 1.58B & 1.2B & 6.0B \\
Tokens per parameter & 12 & 20 & 58 \\
Optimizer & AdamH & MuonH & MuonH \\
Peak learning rate & 0.01 & 0.02 & 0.01 \\
Schedule & 10\% warmup, 20\% linear decay & warmup-stable-decay & warmup-stable-decay \\
FLOPs per run & $3.4\times10^{18}$ & $1.1\times10^{18}$ & $7.2\times10^{18}$ \\
\midrule
Fit swarm (runs) & 280 & 242 & 280 \\
Proportional repeats & 10 & 10 & 10 \\
Held-out runs (frozen) & 505 & 174 & 134 \\
\bottomrule
\end{tabular}}
\end{table}

\begin{table}[htbp]
\caption{Model sizes and token budgets of the scaling ladder of Table~\ref{tab:scaling-main}, predicted by the isoFLOP fit of the Delphi scaling ladder \citep{heldScalingLawsThat2026}, which used a different data mixture. Tokens per parameter (TPP) use non-embedding parameters. Bucket subsets are resized at each scale to preserve target epochs.}
\label{tab:a-scaling-configurations}
\centering
\footnotesize
\begin{tabular}{rrrrr}
\toprule
Compute (FLOPs) & Total parameters & Non-embedding parameters & Tokens & TPP \\
\midrule
$3\times10^{18}$ & 358M & 128M & 1.58B & 12.3 \\
$2\times10^{19}$ & 669M & 341M & 5.19B & 15.2 \\
$3\times10^{20}$ & 1.93B & 1.41B & 24.7B & 17.5 \\
$10^{21}$ & 3.38B & 2.73B & 46.3B & 17.0 \\
\bottomrule
\end{tabular}
\end{table}

\subsection{Surrogate fitting}
\label{app:fitting}

\paragraph{Cross-validation.} MARINER's cross-validation uses mixture-blocked folds. We first group similar mixtures together using k-means with 50 restarts, so each held-out fold contains mixtures dissimilar from those in its training folds. Across repeated fold assignments, selecting on random inner folds instead decreased MARINER's fit quality on held-out OlmoBaseEval Easy mixtures that improve over the best swarm run, and made held-out error vary more between assignments. Random folds slightly lowered RMSE on the corresponding Uncheatable Eval mixtures, and the other differences were within bootstrap uncertainty. The final fit selects shapes, ridge weights, and floors on three such folds. The candidate shapes are all 168 combinations of $\rho_t\in\{0.05,0.1,0.25,0.5,1,2,4\}$, $\kappa_t\in\{0.3,0.5,0.7,1\}$, and $\tau_t\in\{1,2,\ldots,6\}$, and the candidate ridge weights are $\gamma_t\in\{0,10^{-3},10^{-2},0.1,1\}$. Cross-validated evaluations use five outer folds and make the same selections on three inner folds of each training set.

\paragraph{Floors.} We set each task's floor relative to its proportional loss, using the best observed improvement in the training fold and the variation across proportional repeats:
\begin{equation}
\phi_t=\bar y_t^{\rm prop}-\max\left\{\nu_t\left(\bar y_t^{\rm prop}-\min_r y_{r,t}\right),\,3\hat\sigma_t\right\}.
\label{eq:floor}
\end{equation}
Here $\bar y_t^{\rm prop}$ is the mean loss of the proportional runs, and the minimum is taken over the training fold. The standard deviation $\hat\sigma_t$ is estimated from the proportional repeats, per task where available and per objective otherwise. Cross-validation selects $\nu_t\in[1,6]$ for each task. When the upper end of the range is selected, we clip it at $\nu_t=1.5$ instead. We keep the proportional run in every training fold and never score it, because it is already used to set the floor.

\needspace{6\baselineskip}
\subsection{Uncheatable Eval snapshot}
\label{app:uncheatable}

We use the 1--14 September 2025 snapshot of Uncheatable Eval \citep{tanUncheatableEvalDynamic2026}, read from the fork \href{https://github.com/ziqing-huang/uncheatable_eval/tree/185c463882a8ae0f203e51ae5852d8cf4fe299cf/data}{\nolinkurl{github.com/ziqing-huang/uncheatable_eval}} at commit \texttt{185c463}, which keeps that snapshot's files for the seven subsets we use: English Wikipedia, GitHub Python and C++ code, BBC News, arXiv physics and computer science papers, and English AO3 fiction. The objective averages their BPB by byte count. The latest source collection date reported by Olmo~3 is 3 June 2025, the end of its STEM-heavy crawl, and its Common Crawl dumps end on 31 December 2024 \citep[Sections~3.4.1 and~3.5.2]{olmoOlmo32025}.

\subsection{Accuracy scoring}
\label{app:accuracy}

Components shared with lm-eval follow its five-shot scoring, with length-normalized accuracy for ARC, HellaSwag, and PIQA. For the five answer-selection components, we use the multiple-choice versions of their generative datasets released by Ai2.\footnote{The datasets are \nolinkurl{allenai/coqa-gen2mc}, \nolinkurl{allenai/drop_mc}, \nolinkurl{allenai/jeopardy_mc}, \nolinkurl{allenai/nq_open_mc}, and \nolinkurl{allenai/squad_mc} on Hugging Face, read through the task configurations of OLMo-Eval (\url{https://github.com/allenai/OLMo-Eval}) at commit \texttt{b9444c9}.} Each question's reference answer is paired with distractors (four candidates per CoQA question), and we select the candidate with the highest per-character normalized likelihood. Basic Skills uses per-token normalized likelihood, Minerva MATH uses math-verify equivalence, and code uses greedy pass@1.

The 17 machine-translated MBPP \citep{austinProgramSynthesisLarge2021} components of OlmoBaseEval Easy ship without tests.\footnote{The translated components are \nolinkurl{allenai/multilingual_mbpp} on Hugging Face at revision \texttt{c86b037}.} We used MBPP's original tests for Python and translated them into the other 16 languages with DeepSeek-V4.1-Flash \citep{deepseekaiDeepSeekV41FlashPushing2026}, and kept a problem only if its translated tests both accept the reference solution and reject an intentionally incorrect solution. Of the 8,500 problem--language pairs in total, 8,166 were kept (Table~\ref{tab:a-accuracy-components}). We ran each rollout in a sandbox with no Internet access and the language's toolchain provisioned, and report accuracy as greedy pass@1.

\section{Extended results}
\label{app:extended-results}

\FloatBarrier
\subsection{Baseline tuning and proposal optimization}
\label{app:baseline-tuning}

The best measured Olmix proposal in a sweep over 45 epoch-cap and KL settings still measures above MARINER's on both objectives (Table~\ref{tab:a-olmix-cap-kl}). Optimizing RegMix's tuned trees with a mixed-integer program brings its proposal within seed noise of MARINER's on OlmoBaseEval Easy, and MARINER's remains lower on Uncheatable Eval (Table~\ref{tab:a-regmix-argmin}).

\begin{table}[htbp]
\caption{MARINER's proposals have lower measured loss than Olmix's at every tested cap and KL weight. Measured BPB of Olmix proposals at Qwen3 360M/1.6B by epoch cap and KL weight $\lambda$, beside MARINER's runs at the same seeds. Each evaluated policy was trained once, at the data and trainer seeds of MARINER's seed-0 runs. For an optimized mixture within total variation 0.01 of a trained policy's mixture, we reused that policy's loss without another training run and set it in italics. Under a one-epoch cap, every mixture lies within total variation 0.1 of proportional mixing, so the cap-1 entries above $\lambda=0$ repeat the $\lambda=0$ run. Bold marks the lowest Olmix loss per objective, and $\dagger$ the deployed setting.}
\label{tab:a-olmix-cap-kl}
\centering
\footnotesize
\setlength{\tabcolsep}{3pt}
\begin{tabular}{lrrrrrrrrrr}
\toprule
& \multicolumn{5}{c}{Uncheatable, by epoch cap} & \multicolumn{5}{c}{OlmoBaseEval Easy, by epoch cap} \\
\cmidrule(lr){2-6}\cmidrule(lr){7-11}
$\lambda$ & 1 & 4 & 8 & 12 & none & 1 & 4 & 8 & 12 & none \\
\midrule
0 & 1.0401 & 1.0024 & 1.0520 & 1.0814 & 1.1929 & 1.2008 & 1.0977 & 1.1052 & 1.1655 & 1.2163 \\
0.005 & \textit{1.0401} & 1.0014 & 1.0228 & 1.0444 & \textit{1.0444} & \textit{1.2008} & 1.0963\rlap{$^\dagger$} & 1.0946 & 1.1088 & 1.1110 \\
0.01 & \textit{1.0401} & 0.9970 & 1.0088 & 1.0109 & \textit{1.0109} & \textit{1.2008} & 1.0935 & 1.0942 & 1.0960 & \textit{1.0960} \\
0.025 & \textit{1.0401} & 0.9959 & \textbf{0.9958} & \textbf{\textit{0.9958}} & \textbf{\textit{0.9958}} & \textit{1.2008} & 1.0981 & \textbf{1.0872} & \textbf{\textit{1.0872}} & \textbf{\textit{1.0872}} \\
0.05 & \textit{1.0401} & 1.0030\rlap{$^\dagger$} & \textit{1.0030} & \textit{1.0030} & \textit{1.0030} & \textit{1.2008} & 1.1076 & 1.1062 & \textit{1.1062} & \textit{1.1062} \\
0.075 & \textit{1.0401} & 1.0057 & \textit{1.0057} & \textit{1.0057} & \textit{1.0057} & \textit{1.2008} & 1.1117 & 1.1021 & \textit{1.1021} & \textit{1.1021} \\
0.1 & \textit{1.0401} & 1.0097 & \textit{1.0097} & \textit{1.0097} & \textit{1.0097} & \textit{1.2008} & 1.1129 & \textit{1.1129} & \textit{1.1129} & \textit{1.1129} \\
0.2 & \textit{1.0401} & 1.0158 & \textit{1.0158} & \textit{1.0158} & \textit{1.0158} & \textit{1.2008} & 1.1321 & \textit{1.1321} & \textit{1.1321} & \textit{1.1321} \\
0.5 & \textit{1.0401} & 1.0225 & \textit{1.0225} & \textit{1.0225} & \textit{1.0225} & \textit{1.2008} & 1.1415 & \textit{1.1415} & \textit{1.1415} & \textit{1.1415} \\
\midrule
MARINER & \multicolumn{5}{c}{0.9814} & \multicolumn{5}{c}{1.0682} \\
\bottomrule
\end{tabular}
\end{table}

\subsubsection{Olmix's epoch cap and KL weight}
\label{app:olmix-kl}

Olmix's proposals depend strongly on its epoch cap and KL weight (Table~\ref{tab:a-olmix-cap-kl}). With no KL penalty and a cap of 4, 8, or 12 epochs, its proposals give zero weight to 32 to 35 of the 39 buckets on Uncheatable Eval and to 27 to 34 on OlmoBaseEval Easy. With neither a cap nor a KL penalty, Olmix predicts 0.965 BPB for its Uncheatable Eval proposal and 1.085 for its OlmoBaseEval Easy proposal, which measure 1.193 and 1.216. The scaling ladder trains Olmix at its deployed settings, which we fixed before measuring any proposal: a four-epoch cap with $\lambda=0.05$ for Uncheatable Eval and $\lambda=0.005$ for OlmoBaseEval Easy. The lowest Olmix losses in Table~\ref{tab:a-olmix-cap-kl}, at $\lambda=0.025$ with a cap of eight or more, are 0.014 BPB above MARINER's on Uncheatable Eval and 0.019 BPB above on OlmoBaseEval Easy at the same seeds. Finding this setting took 39 training runs over the two objectives.

\subsubsection{UniMax's epoch cap}
\label{app:unimax-cap}

UniMax's one setting is its epoch cap. We trained caps of one, four, eight, and twelve epochs at the first compute scale and chose eight for the ladder after measuring them (Table~\ref{tab:a-unimax-cap}).

\begin{table}[htbp]
\caption{BPB of UniMax mixtures with epoch caps of one, four, eight, and twelve at $3\times10^{18}$ FLOPs, one run each at the ladder's configuration. The ladder uses the cap of eight, which gives the lowest Uncheatable Eval BPB; the cap of twelve is only 0.001 lower on OlmoBaseEval Easy, against a proportional repeat std of 0.004 (0.001 on Uncheatable Eval). The cap-8 row is the ladder's seed-0 run. Group columns are equal-weight means of OlmoBaseEval Easy components (counts in parentheses). Bold marks the lowest entry per column.}
\label{tab:a-unimax-cap}
\centering
\footnotesize
\setlength{\tabcolsep}{3pt}
\resizebox{\ifdim\width>\linewidth\linewidth\else\width\fi}{!}{\begin{tabular}{lrrrrrrrr}
\toprule
Cap & Uncheatable & OBE Easy & MT MBPP (17) & Math (7) & Basic Skills (6) & Code (2) & MMLU (4) & QA (15) \\
\midrule
Proportional & 1.038 & 1.199 & 0.997 & 1.098 & 1.573 & 1.088 & 1.380 & 1.291 \\
1 & 1.036 & 1.190 & 0.977 & 1.086 & 1.586 & 1.065 & \textbf{1.374} & \textbf{1.290} \\
4 & 1.024 & 1.140 & 0.909 & 0.970 & 1.469 & 0.957 & 1.375 & 1.311 \\
8 & \textbf{1.022} & 1.137 & 0.904 & \textbf{0.935} & 1.460 & \textbf{0.939} & 1.391 & 1.326 \\
12 & 1.025 & \textbf{1.136} & \textbf{0.900} & 0.935 & \textbf{1.443} & 0.954 & 1.389 & 1.330 \\
\bottomrule
\end{tabular}}
\end{table}

\subsubsection{Tuning and mixed-integer optimization of RegMix}
\label{app:regmix-argmin}

We compare two RegMix variants. Released RegMix runs the fitting and proposal cells of RegMix's \href{https://github.com/sail-sg/regmix/blob/b1bc0b41040667ab813d6d9b2dd0b37186b198cc/regression_fitting/regression.ipynb}{released notebook} \citep{liuRegMixDataMixture2025}. It uses 1,000 boosting rounds at learning rate 0.01 with early stopping after three rounds without improvement, assessed here on a random third of the training runs. Its proposal averages the 128 best of 100,000 candidates drawn from a Dirichlet distribution with the buckets' token shares as concentrations. Tuned RegMix chooses the number of trees and of leaves per tree by inner cross-validation and averages the 128 best of a million candidates drawn uniformly from the simplex.

The surrogate panel of Figure~\ref{fig:pipeline} fits RegMix's boosted trees to six means with a minimum of one sample per leaf and per histogram bin (64 two-leaf trees at learning rate 0.1), because released and tuned RegMix require 20 and 5 samples per leaf and return a constant on six points.

Optimizing tuned RegMix's trees with a mixed-integer linear program (MILP) improves its trained proposals. The MILP proposal measures 0.013 BPB lower than the sampled proposal on Uncheatable Eval and 0.016 BPB lower on OlmoBaseEval Easy (Table~\ref{tab:a-regmix-argmin}). It remains 0.005 BPB above MARINER's on Uncheatable Eval and is within seed noise of MARINER's on OlmoBaseEval Easy.

Each tree splits on single bucket weights, so the trees' predicted loss is constant on boxes bounded by split thresholds. Minimizing it over mixtures on the 1/2048 grid that training runs use is then a mixed-integer linear program \citep{misicOptimizationTreeEnsembles2019}. HiGHS proved the Uncheatable Eval solution optimal. For OlmoBaseEval Easy it stopped at a 40-minute limit, with the predicted loss within 0.0033 BPB of its lower bound. We trained the grid point farthest from the faces of each solution's box.

\begin{table}[htbp]
\caption{Tuned RegMix's sampled proposal and its MILP proposal at $3\times10^{18}$ FLOPs, beside MARINER. Measured losses are BPB means $\pm$ std over three trainer seeds, and $\Delta$ pairs each run with MARINER at the same seed, as mean $\pm$ standard error (SE). The prediction columns give each model's predicted loss for the trained mixture.}
\label{tab:a-regmix-argmin}
\centering
\footnotesize
\setlength{\tabcolsep}{4pt}
\begin{tabular}{lrrrr}
\toprule
& & & \multicolumn{2}{c}{Predicted by} \\
\cmidrule(lr){4-5}
Mixture & Measured & $\Delta$ vs.\ MARINER & trees & MARINER \\
\midrule
\multicolumn{5}{l}{\emph{Uncheatable Eval}} \\
MARINER & $0.9825 \pm 0.0010$ & -- & 1.0084 & 0.9810 \\
Tuned RegMix, sampled proposal & $1.0006 \pm 0.0004$ & $+0.018 \pm 0.001$ & 1.0138 & 0.9982 \\
Tuned RegMix, MILP proposal & $0.9875 \pm 0.0014$ & $+0.005 \pm 0.001$ & 0.9831 & 0.9933 \\
\midrule
\multicolumn{5}{l}{\emph{OlmoBaseEval Easy}} \\
MARINER & $1.0678 \pm 0.0052$ & -- & 1.1018 & 1.0631 \\
Tuned RegMix, sampled proposal & $1.0887 \pm 0.0040$ & $+0.021 \pm 0.005$ & 1.1220 & 1.0861 \\
Tuned RegMix, MILP proposal & $1.0726 \pm 0.0057$ & $+0.005 \pm 0.006$ & 1.0854 & 1.0860 \\
\bottomrule
\end{tabular}
\end{table}

\subsubsection{A KL penalty on MARINER's proposals}
\label{app:mariner-kl}

With MARINER's fit fixed, adding $\lambda\,\mathrm{KL}(w\,\|\,w^{\mathrm{prop}})$ to its optimization lowers neither objective beyond seed noise at any tested weight, and weights of 0.025 or more raise both losses (Table~\ref{tab:a-kl-ablation}).

\begin{table}[htbp]
\caption{A KL penalty lowers neither objective's loss beyond seed noise at any tested weight. Predicted and measured BPB of MARINER proposals with an added $\lambda\,\mathrm{KL}(w\,\|\,w^{\mathrm{prop}})$ penalty at Qwen3 360M/1.6B. The fit is fixed and only the optimization objective changes, so the predictions omit the penalty. We trained each penalized policy once at matched seeds. The zero-penalty controls are MARINER's proposals from Section~\ref{sec:baseline-validation}, with mean $\pm$ std over three trainer seeds.}
\label{tab:a-kl-ablation}
\centering
\footnotesize
\begin{tabular}{lrrrr}
\toprule
& \multicolumn{2}{c}{Uncheatable BPB} & \multicolumn{2}{c}{OlmoBaseEval Easy mean BPB} \\
\cmidrule(lr){2-3}\cmidrule(lr){4-5}
$\lambda$ & predicted & measured & predicted & measured \\
\midrule
0 (control) & 0.9810 & $0.9825 \pm 0.0010$ & 1.0631 & $1.0678 \pm 0.0052$ \\
0.005 & 0.9817 & 0.9829 & 1.0633 & 1.0734 \\
0.01 & 0.9830 & 0.9848 & 1.0640 & 1.0657 \\
0.025 & 0.9862 & 0.9899 & 1.0670 & 1.0727 \\
0.05 & 0.9898 & 0.9939 & 1.0721 & 1.0830 \\
0.075 & 0.9925 & 0.9973 & 1.0766 & 1.0777 \\
0.1 & 0.9946 & 0.9992 & 1.0806 & 1.0906 \\
0.2 & 1.0006 & 1.0058 & 1.0932 & 1.1052 \\
0.5 & 1.0103 & 1.0147 & 1.1163 & 1.1256 \\
\bottomrule
\end{tabular}
\end{table}

\FloatBarrier
\subsection{Surrogate and proposal comparisons}
\label{app:surrogate-comparisons}

A better fit to the swarm does not by itself give a better proposal. The natural cubic spline ranks the full Qwen3 360M/1.6B swarm slightly better than MARINER under cross-validation (Table~\ref{tab:a-ablations-full}), yet its trained proposals measure 0.003 BPB higher on Uncheatable Eval and 0.013 BPB higher on OlmoBaseEval Easy (Table~\ref{tab:a-baseline-validation}). It also needs more runs than MARINER to reach the same cross-validated rank correlation (Figure~\ref{fig:a-learning-baselines}).

\subsubsection{Fit quality on the swarm and the held-out set}
\label{app:fit-quality}

\begin{figure}[htbp]
\centering
\includegraphics[width=\linewidth]{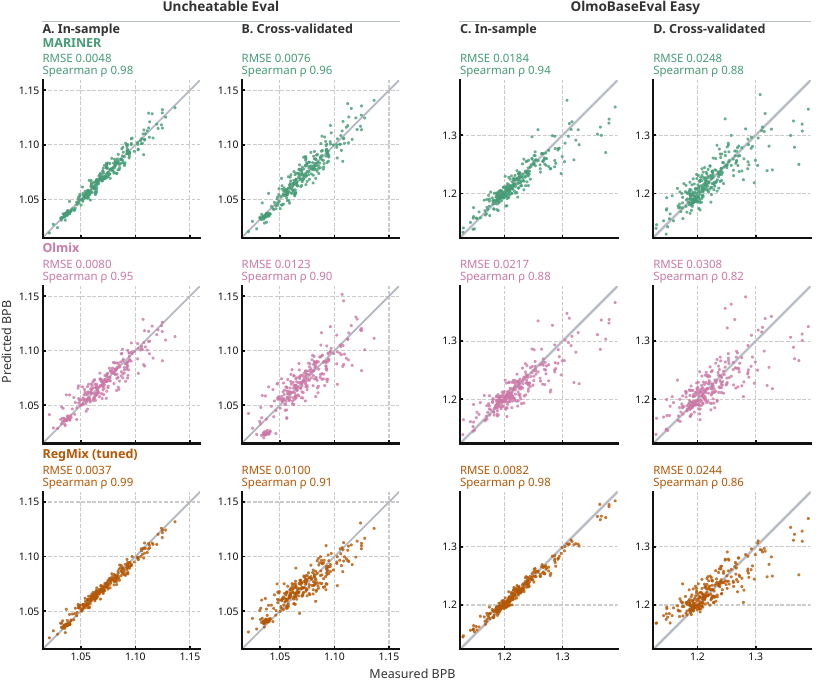}
\caption{Of the three models, tuned RegMix fits the swarm runs most closely, but its error grows the most under cross-validation. Predicted against measured BPB for the Qwen3 360M/1.6B swarm runs on Uncheatable Eval (A, B) and OlmoBaseEval Easy (C, D): in-sample predictions of each model's fit to the whole swarm (A, C) beside the cross-validated predictions of Figure~\ref{fig:fit-quality} (B, D). Bands show $\pm$1 std of the proportional repeats.}
\label{fig:a-fit-insample}
\end{figure}

Figure~\ref{fig:a-fit-insample} sets each model's in-sample predictions, from its fit to the whole swarm, beside the cross-validated predictions of Figure~\ref{fig:fit-quality}. Of the three models, tuned RegMix fits the swarm runs most closely, but its error grows the most under cross-validation, so its closer in-sample fit does not carry over to new mixtures. Table~\ref{tab:a-fit-quality} gives each model's error and correlations on every set of mixtures in the two figures, together with released RegMix and the natural cubic spline.

\begin{table}[htbp]
\caption{Error and correlations of each model's predictions on the sets of mixtures in Figures~\ref{fig:fit-quality} and~\ref{fig:a-fit-insample}, at Qwen3 360M/1.6B. RMSE is in BPB; $\rho$ and $r$ are the Spearman and Pearson correlations. The in-sample and cross-validated columns score the swarm runs other than the proportional anchor, with the cross-validated predictions of Table~\ref{tab:a-ablations-full}. For each objective, the held-out columns score all held-out mixtures measured on it and, separately, those that beat its best swarm run. Bold marks the best value in each column for each objective.}
\label{tab:a-fit-quality}
\centering
\footnotesize
\setlength{\tabcolsep}{3pt}
\resizebox{\linewidth}{!}{\begin{tabular}{lrrrrrrrrrrrr}
\toprule
& \multicolumn{3}{c}{In-sample} & \multicolumn{3}{c}{Cross-validated} & \multicolumn{3}{c}{Held-out set} & \multicolumn{3}{c}{Best held-out} \\
\cmidrule(lr){2-4}\cmidrule(lr){5-7}\cmidrule(lr){8-10}\cmidrule(lr){11-13}
Model & RMSE & $\rho$ & $r$ & RMSE & $\rho$ & $r$ & RMSE & $\rho$ & $r$ & RMSE & $\rho$ & $r$ \\
\midrule
\multicolumn{13}{l}{\emph{Uncheatable Eval}} \\
MARINER & 0.0048 & 0.984 & 0.982 & 0.0076 & 0.960 & 0.958 & \textbf{0.0136} & \textbf{0.953} & \textbf{0.909} & \textbf{0.0038} & \textbf{0.931} & \textbf{0.925} \\
Olmix & 0.0080 & 0.946 & 0.950 & 0.0123 & 0.899 & 0.891 & 0.0204 & 0.857 & 0.805 & 0.0145 & 0.589 & 0.657 \\
RegMix (tuned) & 0.0037 & 0.989 & 0.991 & 0.0100 & 0.911 & 0.927 & 0.0199 & 0.863 & 0.809 & 0.0190 & 0.613 & 0.624 \\
RegMix (released) & 0.0087 & 0.960 & 0.951 & 0.0167 & 0.817 & 0.823 & 0.0234 & 0.855 & 0.810 & 0.0284 & 0.303 & 0.370 \\
Natural cubic spline & \textbf{0.0032} & \textbf{0.992} & \textbf{0.992} & \textbf{0.0062} & \textbf{0.973} & \textbf{0.970} & 0.0204 & 0.886 & 0.774 & 0.0156 & 0.597 & 0.574 \\
\multicolumn{13}{l}{\emph{OlmoBaseEval Easy}} \\
MARINER & 0.0184 & 0.943 & 0.926 & 0.0248 & 0.878 & 0.852 & \textbf{0.0200} & \textbf{0.958} & \textbf{0.948} & \textbf{0.0089} & \textbf{0.802} & 0.743 \\
Olmix & 0.0217 & 0.883 & 0.893 & 0.0308 & 0.821 & 0.774 & 0.0301 & 0.947 & 0.915 & 0.0314 & 0.693 & 0.671 \\
RegMix (tuned) & \textbf{0.0082} & \textbf{0.982} & \textbf{0.989} & 0.0244 & 0.862 & \textbf{0.869} & 0.0320 & 0.956 & 0.935 & 0.0368 & 0.779 & \textbf{0.760} \\
RegMix (released) & 0.0232 & 0.917 & 0.910 & 0.0330 & 0.747 & 0.766 & 0.0471 & 0.939 & 0.923 & 0.0646 & 0.474 & 0.491 \\
Natural cubic spline & 0.0148 & 0.964 & 0.953 & \textbf{0.0237} & \textbf{0.886} & 0.866 & 0.0417 & 0.781 & 0.733 & 0.0480 & $-$0.208 & $-$0.151 \\
\bottomrule
\end{tabular}
}
\end{table}

\subsubsection{Variants of MARINER's form}
\label{app:response-ablations}

Section~\ref{sec:ablations} trains the mixtures of three variants, each of which changes one design choice.

\paragraph{Fully convex objective.} This variant replaces the harm with $\operatorname{softplus}\!\left((E-(e^{\tau}-1))/e^{\tau}\right)$, a smooth hinge in epochs with the same threshold that grows linearly beyond it, so the objective is convex. MARINER's harm is quadratic in log epochs, so its objective is guaranteed to be convex only where all buckets stay below the harm's inflection point, a region that in our fits excludes the best mixtures we found (Appendix~\ref{app:convexity}).

\paragraph{Additive form.} This variant adds each bucket's benefit and harm directly to the loss, $\hat f(w)=c-\sum_i\alpha_i b(E_i(w))+\sum_i\beta_i h(E_i(w))$, so a change in one bucket's benefit or harm shifts the loss by the same amount whatever the rest of the mixture. MARINER adds them to the log of the reducible loss (Equation~\ref{eq:log-deficit}), so the same change shifts the loss more when the rest of the mixture leaves a larger reducible loss. The additive variant has no floor, whereas MARINER's predictions stay above $\phi$ (Lemma~\ref{lem:deficit-bounds}).

\paragraph{Per-bucket threshold.} This variant fits a separate harm threshold for each bucket, which adds $M-1$ parameters per task. MARINER shares one threshold $\tau$ across a task's buckets.

Table~\ref{tab:a-ablations-full} compares variants of MARINER's functional form, controls, and alternative surrogates on all three swarms. The shape variants free all three shape parameters, or only the named one, per bucket, and the finer harm-threshold grid spans $\tau$ from zero to six in steps of 0.5. The shifted benefit counts a bucket's first epoch in full and saturates only in later epochs: it is ${[\min(E,1)+b_t(E-1)/\rho_t]/(1+1/\rho_t)}$, with $b_t(x)=0$ for $x\le0$. For $\kappa_t=1$, this is the effective data of \citet{muennighoffScalingDataConstrainedLanguage2023} scaled to saturate at one. It ranks mixtures about as well as MARINER. Kernel ridge regression fits each task's loss on the mixture weights with a Gaussian kernel on their Hellinger distance, $k(w,w')=\exp(-\gamma H^2(w,w'))$ with $H^2(w,w')=1-\sum_i\sqrt{w_iw'_i}$. Each control keeps MARINER's form and changes one of its inputs. In the first, the harm term reads the exposures of a randomly assigned other mixture. The other four replace epochs with mixture weights, permute the pool sizes among buckets, set every pool to one common size, or permute the measured losses across mixtures. The two linear rows agree exactly, because epochs rescale weights invertibly and add no information to a linear class (Proposition~\ref{prop:coordinate-invariance}).

Replacing MARINER's harm with a function convex in raw epochs (Appendix~\ref{app:convex-harm}) generally worsens mixture rankings (Table~\ref{tab:a-ablations-full}). Removing the square recovers some fit quality, but allowing separate shape parameters for each bucket does not consistently improve it. Despite its poorer rankings, the shared-shape unsquared model produces trained proposals close to MARINER's on both objectives (Table~\ref{tab:a-baseline-validation}).

The harm-curve rows replace only MARINER's harm. They use $s(E)=\operatorname{softplus}(\log(1+E)-\tau)$ and $H(E)=s(E)^2-s(0)^2$, which differs from MARINER's harm by a constant that the intercept absorbs. The alternatives grow more slowly, saturate, tie the harm's inflection to the benefit, drop the threshold, or use the repeat-count factor of the overfitting penalty of \citet{lovelacePrescriptiveScalingLaws2026a}. Several alternatives rank the swarms' mixtures better than MARINER, and the bounded exponential does so on both objectives in every swarm. Better rankings did not reliably give better selections. On the frozen held-out sets, two curves select a better mixture than MARINER, each on one objective at Qwen3 360M/1.6B: the bounded exponential, which ranks better, on Uncheatable Eval, and the squared repeat power, which ranks worse, on OlmoBaseEval Easy. Each does so by less than the seed standard deviation of MARINER's trained proposal on that objective (Tables~\ref{tab:a-harm-screen} and~\ref{tab:a-baseline-validation}). We therefore kept MARINER's harm.

The published-law rows fit the forms of five mixing laws at one model size and token budget: the additive law of \citet{shukorScalingLawsOptimal2025}, the law of \citet{sedovaScalingLawsMixture2026}, InfoLaw \citep{liuInfoLawInformationScaling2026}, CAMEL \citep{liCapacityAwareMixtureLaw2026}, and the per-domain law of AutoScale \citep{kangAutoScaleScaleAwareData2025}. We fit each law per task with Olmix's Huber loss. Sedova et al.'s law and InfoLaw get separate parameters for each bucket, because their papers fit a single scarce source or the quality slices of a single source. The four laws whose loss is monotone in each weight rank mixtures worse than MARINER on both objectives in every swarm. Sedova et al.'s law, the only one of the five with an explicit penalty on a source's weight alongside a discount for repetition, generally ranks mixtures best of the five, close to MARINER on the two Llama swarms and below it on the Qwen3 360M/1.6B swarm. On subsets of the Qwen3 360M/1.6B swarm, its selection regret was several times MARINER's at most swarm sizes (Figure~\ref{fig:a-learning-baselines}). We did not fit BiMix \citep{geBiMixBivariateData2025}, which predicts each domain's loss from that domain's own share, because our tasks have no such domain, and the per-domain law of \citet{yeDataMixingLaws2025} is Olmix's regression.

\begin{table}[htbp]
\caption{Cross-validated Spearman correlation on the three 39-bucket swarms, with five mixture-blocked folds and one fold assignment. The proportional anchor is fitted but never scored. Params is the nominal number of fitted parameters per task for 39 buckets. Bold marks the largest value in each column. Where the natural cubic spline has the largest value, bold italic marks the runner-up, including ties. The tied variant fixes the harm's inflection at four times the benefit's half-saturation epoch count.}
\label{tab:a-ablations-full}
\centering
\footnotesize
\setlength{\tabcolsep}{4pt}
\resizebox{\linewidth}{!}{\begin{tabular}{lrrrrrrr}
\toprule
& & \multicolumn{2}{c}{Qwen3 360M/1.6B} & \multicolumn{2}{c}{Llama 200M/6B} & \multicolumn{2}{c}{Llama 160M/1.2B} \\
\cmidrule(lr){3-4}\cmidrule(lr){5-6}\cmidrule(lr){7-8}
Model & Params & Uncheatable & OBE Easy & Uncheatable & OBE Easy & Uncheatable & OBE Easy \\
\midrule
\multicolumn{8}{l}{\emph{MARINER and its variants}} \\
MARINER & 83 & 0.960 & 0.878 & 0.964 & 0.934 & 0.952 & 0.910 \\
\quad exponential benefit & 82 & 0.961 & 0.874 & 0.962 & 0.936 & 0.956 & 0.914 \\
\quad benefit shifted by one epoch & 83 & 0.962 & 0.874 & 0.960 & 0.927 & 0.954 & 0.915 \\
\quad per-bucket shapes & 197 & 0.964 & 0.876 & 0.964 & 0.932 & 0.952 & 0.904 \\
\quad per-bucket threshold & 121 & 0.966 & 0.881 & 0.964 & 0.933 & 0.949 & 0.915 \\
\quad per-bucket rate & 121 & 0.961 & 0.868 & 0.959 & 0.933 & 0.954 & 0.903 \\
\quad per-bucket power & 121 & 0.960 & 0.874 & 0.960 & 0.937 & 0.947 & 0.910 \\
\quad finer harm-threshold grid & 83 & 0.965 & 0.879 & 0.965 & 0.935 & 0.965 & 0.911 \\
\quad signed amplitudes & 83 & 0.965 & 0.875 & 0.954 & 0.935 & 0.966 & \textbf{0.935} \\
\quad additive form & 82 & 0.956 & 0.841 & 0.964 & 0.925 & 0.936 & 0.875 \\
\quad fully convex objective & 83 & 0.907 & 0.827 & 0.965 & 0.926 & 0.926 & 0.891 \\
\quad fully convex objective, squared harm & 83 & 0.886 & 0.783 & 0.957 & 0.919 & 0.887 & 0.828 \\
\quad fully convex objective, per-bucket threshold & 121 & 0.915 & 0.845 & 0.965 & 0.929 & 0.928 & 0.892 \\
\quad fully convex objective, per-bucket shapes & 197 & 0.919 & 0.830 & 0.960 & 0.928 & 0.933 & 0.887 \\
\quad without the harm term & 43 & 0.920 & 0.754 & 0.881 & 0.904 & 0.899 & 0.850 \\
\multicolumn{8}{l}{\emph{MARINER with other harm curves}} \\
\quad logarithmic, $s(E)-s(0)$ & 83 & 0.959 & 0.891 & 0.963 & 0.939 & \textbf{0.971} & 0.920 \\
\quad bounded exponential, $1-e^{-H(E)}$ & 83 & 0.971 & \textbf{0.918} & 0.966 & 0.938 & \textbf{0.971} & 0.933 \\
\quad bounded rational, $H(E)/(1+H(E))$ & 83 & \textbf{\textit{0.972}} & 0.912 & 0.961 & 0.939 & 0.967 & 0.932 \\
\quad inflection tied to the benefit & 82 & 0.965 & 0.880 & 0.958 & 0.941 & 0.955 & 0.918 \\
\quad no threshold, $\log^2(1+E)$ & 82 & 0.953 & 0.883 & 0.948 & \textbf{0.946} & 0.960 & 0.913 \\
\quad repeats, $(E-1)_+$ & 82 & 0.924 & 0.841 & 0.961 & 0.936 & 0.931 & 0.893 \\
\quad repeats, $(E-1)_+^{1.5}$ & 82 & 0.892 & 0.779 & 0.952 & 0.919 & 0.887 & 0.862 \\
\quad repeats, $(E-1)_+^{2}$ & 82 & 0.876 & 0.739 & 0.936 & 0.906 & 0.850 & 0.840 \\
\quad repeats, $(E-1)_+^{2}$, unscaled & 82 & 0.815 & 0.647 & 0.851 & 0.827 & 0.825 & 0.732 \\
\multicolumn{8}{l}{\emph{Controls}} \\
\quad harm reads scrambled exposures & 83 & 0.919 & 0.748 & 0.833 & 0.894 & 0.891 & 0.843 \\
\quad weights in place of epochs & 83 & 0.919 & 0.828 & 0.951 & 0.920 & 0.933 & 0.886 \\
\quad permuted bucket sizes & 83 & 0.905 & 0.817 & 0.951 & 0.915 & 0.924 & 0.853 \\
\quad one pool size for every bucket & 83 & 0.888 & 0.830 & 0.953 & 0.923 & 0.936 & 0.880 \\
\quad outcome permutation & 83 & $-0.240$ & 0.009 & $-0.058$ & 0.227 & 0.059 & 0.086 \\
\multicolumn{8}{l}{\emph{Alternative surrogates}} \\
Olmix & 40 & 0.899 & 0.821 & 0.889 & 0.882 & 0.856 & 0.877 \\
\quad on materialized epochs & 40 & 0.682 & 0.371 & 0.817 & 0.652 & 0.786 & 0.601 \\
Linear in the weights & 40 & 0.861 & 0.716 & 0.769 & 0.693 & 0.813 & 0.756 \\
\quad on materialized epochs & 40 & 0.861 & 0.716 & 0.769 & 0.693 & 0.813 & 0.756 \\
Quadratic & 80 & 0.945 & 0.850 & 0.915 & 0.921 & 0.952 & 0.913 \\
Natural cubic spline & 158 & \textbf{0.973} & 0.886 & 0.970 & 0.904 & 0.954 & 0.904 \\
Kernel ridge & -- & 0.918 & 0.805 & 0.847 & 0.902 & 0.879 & 0.843 \\
RegMix (tuned) & -- & 0.911 & 0.862 & 0.896 & 0.908 & 0.884 & 0.893 \\
RegMix (released) & -- & 0.817 & 0.747 & 0.753 & 0.838 & 0.782 & 0.770 \\
\multicolumn{8}{l}{\emph{Published mixing laws at one model size and token budget}} \\
\quad Shukor et al.\ (additive) & 79 & 0.900 & 0.764 & 0.924 & 0.892 & 0.887 & 0.792 \\
\quad Sedova et al.\ (per bucket) & 80 & 0.936 & 0.827 & \textbf{0.980} & 0.929 & 0.951 & 0.892 \\
\quad InfoLaw (density per bucket) & 41 & 0.940 & 0.790 & 0.915 & 0.850 & 0.916 & 0.897 \\
\quad CAMEL (three latent domains) & 85 & 0.831 & 0.690 & 0.918 & 0.779 & 0.859 & 0.734 \\
\quad AutoScale (per-domain law) & 118 & 0.919 & 0.762 & 0.881 & 0.904 & 0.895 & 0.858 \\
\bottomrule
\end{tabular}}
\end{table}

\begin{table}[htbp]
\caption{Of these harm curves, only the bounded exponential and the squared repeat power select a better held-out mixture than MARINER's, each on one set and by less than seed noise. Only frozen held-out mixtures with every component score qualify. Each full-swarm fit selects the one with the lowest predicted BPB, and its selection regret is that mixture's measured BPB minus the lowest measured BPB in the set. Repeat powers are divided by the root mean square of their nonzero values over the fitted runs, except in the unscaled row.}
\label{tab:a-harm-screen}
\centering
\footnotesize
\setlength{\tabcolsep}{5pt}
\begin{tabular}{lrrrrrr}
\toprule
& \multicolumn{2}{c}{Qwen3 360M/1.6B} & \multicolumn{2}{c}{Llama 200M/6B} & \multicolumn{2}{c}{Llama 160M/1.2B} \\
\cmidrule(lr){2-3}\cmidrule(lr){4-5}\cmidrule(lr){6-7}
Harm & Uncheatable & OBE Easy & Uncheatable & OBE Easy & Uncheatable & OBE Easy \\
\midrule
MARINER & 0.0016 & 0.0151 & 0 & 0 & 0 & 0 \\
Logarithmic & 0.0016 & 0.0157 & 0 & 0.0124 & 0 & 0 \\
Bounded exponential & 0.0012 & 0.0157 & 0 & 0.0124 & 0 & 0 \\
No threshold & 0.0016 & 0.0157 & 0 & 0.0124 & 0 & 0 \\
Repeats, $(E-1)_+$ & 0.0081 & 0.0157 & 0 & 0.0124 & 0 & 0 \\
Repeats, $(E-1)_+^{1.5}$ & 0.0060 & 0.0151 & 0 & 0 & 0 & 0 \\
Repeats, $(E-1)_+^{2}$ & 0.0060 & 0.0143 & 0 & 0 & 0 & 0 \\
\quad unscaled & 0.0089 & 0.0168 & 0 & 0.0124 & 0 & 0 \\
\bottomrule
\end{tabular}
\end{table}

\subsubsection{Trained proposals}
\label{app:baseline-validation}

We trained each model's proposal at three trainer seeds (Table~\ref{tab:a-baseline-validation}), with MARINER's ablations in the first block and the baselines in the second.

\begingroup
\setlength{\intextsep}{6pt}
\begin{table}[htbp]
\caption{MARINER's proposals have lower measured losses than every baseline's. Its three ablations tie it within uncertainty on OlmoBaseEval Easy and within 0.002 BPB on Uncheatable Eval. Measured losses are BPB means $\pm$ std over three trainer seeds, Predicted is each model's own prediction for its trained proposal, and $\Delta$ pairs each run with MARINER at the same seed (mean $\pm$ SE). Appendix~\ref{app:regmix-argmin} describes the two RegMix variants, and the last row reports the swarm's best mixture for each objective, retrained at the same seeds.}
\label{tab:a-baseline-validation}
\centering
\footnotesize
\setlength{\tabcolsep}{2.5pt}
\renewcommand{\arraystretch}{0.9}
\resizebox{\linewidth}{!}{\begin{tabular}{lrrrrrr}
\toprule
& \multicolumn{3}{c}{Uncheatable} & \multicolumn{3}{c}{OlmoBaseEval Easy}\\
\cmidrule(lr){2-4}\cmidrule(lr){5-7}
Model & Measured & Predicted & $\Delta$ vs.\ MARINER & Measured & Predicted & $\Delta$ vs.\ MARINER \\
\midrule
MARINER & {\boldmath$0.9825 \pm 0.0010$} & 0.9810 & -- & $1.0678 \pm 0.0052$ & 1.0631 & -- \\
\quad fully convex objective & $0.9831 \pm 0.0011$ & 0.9885 & $+0.0007 \pm 0.0003$ & $1.0659 \pm 0.0009$ & 1.0640 & $-0.0019 \pm 0.0027$ \\
\quad additive form & $0.9842 \pm 0.0005$ & 0.9445 & $+0.0018 \pm 0.0006$ & $1.0706 \pm 0.0002$ & 1.0051 & $+0.0028 \pm 0.0030$ \\
\quad per-bucket threshold & $0.9825 \pm 0.0011$ & 0.9839 & $+0.0001 \pm 0.0003$ & {\boldmath$1.0658 \pm 0.0052$} & 1.0613 & $-0.0020 \pm 0.0039$ \\
\midrule
Olmix & $1.0022 \pm 0.0014$ & 0.9939 & $+0.0197 \pm 0.0013$ & $1.0922 \pm 0.0040$ & 1.0953 & $+0.0244 \pm 0.0019$ \\
Quadratic & $0.9862 \pm 0.0003$ & 0.9796 & $+0.0038 \pm 0.0008$ & $1.0905 \pm 0.0026$ & 1.0205 & $+0.0227 \pm 0.0033$ \\
Natural cubic spline & $0.9857 \pm 0.0014$ & 0.9825 & $+0.0032 \pm 0.0011$ & $1.0803 \pm 0.0050$ & 1.0310 & $+0.0125 \pm 0.0014$ \\
RegMix (tuned, sampled proposal) & $1.0006 \pm 0.0004$ & 1.0138 & $+0.0182 \pm 0.0006$ & $1.0887 \pm 0.0040$ & 1.1220 & $+0.0209 \pm 0.0052$ \\
RegMix (released) & $1.0269 \pm 0.0013$ & 1.0355 & $+0.0444 \pm 0.0012$ & $1.1332 \pm 0.0016$ & 1.1888 & $+0.0654 \pm 0.0029$ \\
Kernel ridge & $1.0039 \pm 0.0012$ & 0.9509 & $+0.0214 \pm 0.0013$ & $1.0835 \pm 0.0029$ & 1.0250 & $+0.0158 \pm 0.0043$ \\
\midrule
Best swarm mixture, retrained & $1.0080 \pm 0.0019$ & -- & $+0.0255 \pm 0.0017$ & $1.1087 \pm 0.0040$ & -- & $+0.0409 \pm 0.0032$ \\
\bottomrule
\end{tabular}}
\end{table}
\endgroup

\subsubsection{Learning curves}
\label{app:learning}

Figures~\ref{fig:a-learning-ablations} and~\ref{fig:a-learning-baselines} give the learning curves of the two blocks of Table~\ref{tab:a-baseline-validation} at the swarm sizes of Figure~\ref{fig:r6}, with every model fitted on the same subsets and folds of the Qwen3 360M/1.6B swarm. Their top rows give per-fold selection regret relative to a random pick, and their bottom rows the cross-validated Spearman correlation over the pooled predictions of the five folds.

\begingroup
\setlength{\intextsep}{10pt}
\begin{figure}[htbp]
\centering
\includegraphics[width=\linewidth]{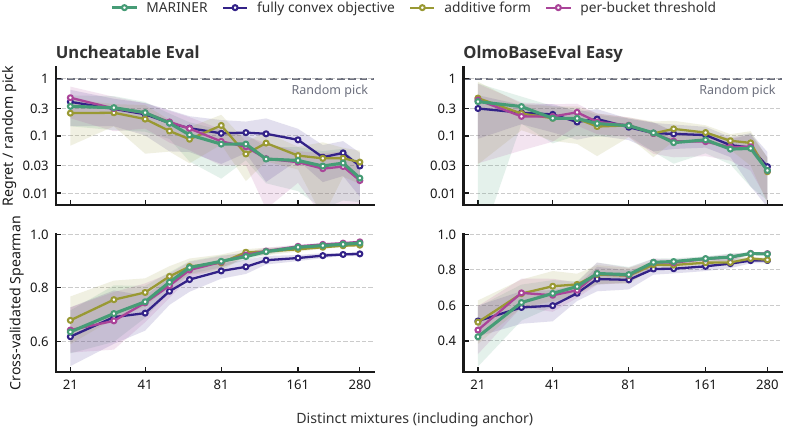}
\caption{MARINER's ablations select mixtures with similar regret, although they rank mixtures with different accuracy. Per-fold selection regret relative to a random pick (top) and cross-validated Spearman correlation (bottom) for MARINER and its three ablations, on Uncheatable Eval (left) and OlmoBaseEval Easy (right). Bands are 95\% $t$-intervals over ten subset/fold draws.}
\label{fig:a-learning-ablations}
\end{figure}
\endgroup

\begingroup
\setlength{\intextsep}{10pt}
\begin{figure}[htbp]
\centering
\includegraphics[width=\linewidth]{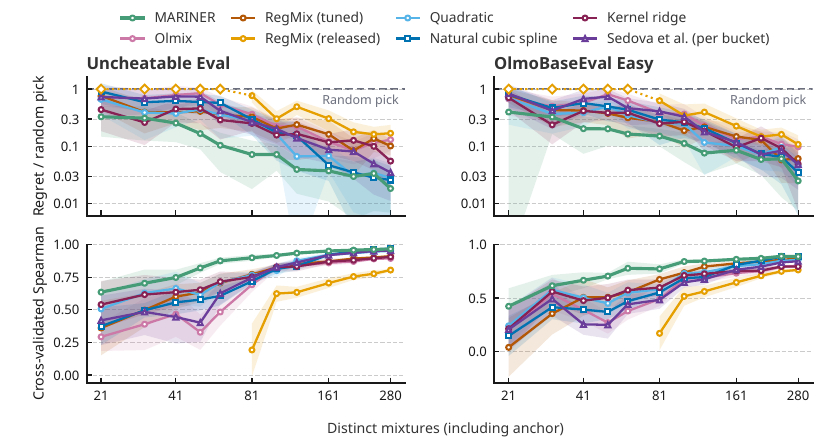}
\caption{MARINER reaches low selection regret and high rank correlation with smaller swarms than the baselines, several of which improve substantially only with more runs. Per-fold selection regret relative to a random pick (top) and cross-validated Spearman correlation (bottom) for MARINER and the six baselines of Table~\ref{tab:a-baseline-validation}, and for Sedova et al.'s law extended to every bucket (Appendix~\ref{app:response-ablations}), in the layout of Figure~\ref{fig:a-learning-ablations}. Hollow diamonds mark swarm sizes at which released RegMix's fits are constant; their picks count as random, and their correlation is undefined.}
\label{fig:a-learning-baselines}
\end{figure}
\endgroup

\subsubsection{Calibration along mixture blends}
\label{app:blend-paths}

\begin{figure}[htbp]
\centering
\includegraphics[width=\linewidth]{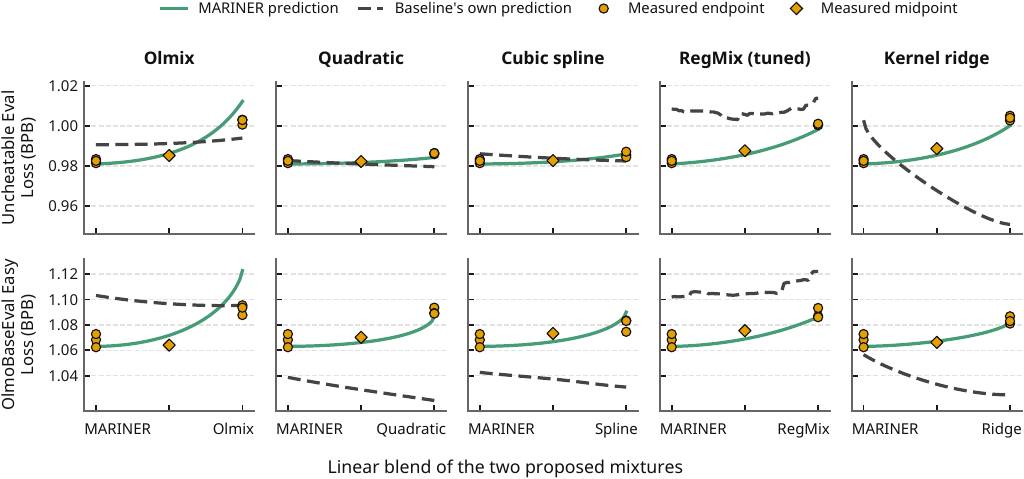}
\caption{Along blends of MARINER's mixture with each baseline's, MARINER predicts the measured loss more closely than the baseline does, except at Olmix's endpoint. Predictions and measurements along $w(s)=(1-s)\hat w_{\mathrm{MARINER}}+s\hat w_{\mathrm{baseline}}$ at $3\times10^{18}$ FLOPs for all five baselines. Solid curves are MARINER's predictions and dashed curves each baseline's own, both unpenalized. Circles are the three trainer seeds at each endpoint and diamonds the seed-0 midpoints. Olmix uses KL and an epoch cap, and RegMix averages its 128 best sampled candidates, so their endpoints need not minimize these curves. Rows share BPB limits.}
\label{fig:a-comparator-paths}
\end{figure}

MARINER's prediction is closer to the measured loss than the baseline's own at every baseline's endpoint except Olmix's and at all ten midpoints (Figure~\ref{fig:a-comparator-paths}). The figure shows predictions along blends of MARINER's proposal with each of the five baselines' proposals, including the quadratic and kernel ridge regression.

\FloatBarrier
\subsection{Controlled repetition experiments}
\label{app:ladders}

The controlled experiments mix Nemotron-CC with StarCoder and train a 210M-parameter Qwen3 proxy with MuonH and a warmup-stable-decay schedule (Appendix~\ref{app:hyperparameters}). Their objective is BPB on Paloma's Dolma 100 Programming Languages subset \citep{magnussonPalomaBenchmarkEvaluating2024}, which we call programming-languages BPB. In Figure~\ref{fig:epoch-matching}, the curve with simulated epoching averages two trainer seeds across three sampled subsets, and target points are single runs.

\begin{figure}[htbp]
\centering
\includegraphics[width=\linewidth]{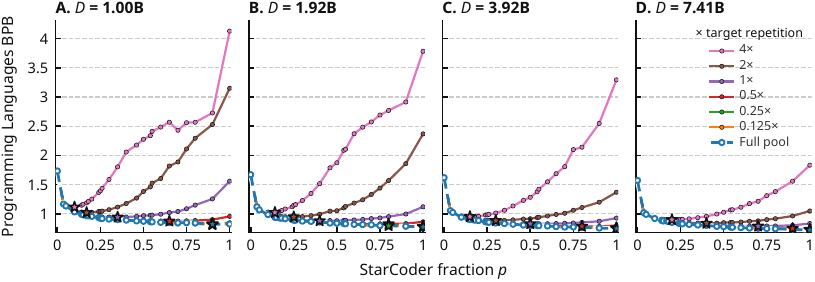}
\caption{At every token budget $D$, the minimum moves to a smaller StarCoder fraction at each step of downsampling from half the target's repetition to four times it. The panels regroup the curves of Figure~\ref{fig:a-downsampling} by $D$ and add the full StarCoder pool (dashed). Stars mark grid minima, and the legends of Figure~\ref{fig:a-downsampling} give the minimizing epochs.}
\label{fig:b5a}
\end{figure}

With the token budget fixed, the full pool and the subsets at up to a quarter of the target's repetition put the minimum at StarCoder fractions of 0.8 to 1. Among the subsets at half the target's repetition or more, each smaller subset puts the minimum at a smaller StarCoder fraction (Figure~\ref{fig:b5a}). With nominal repetition fixed instead, more training tokens generally move the minimum toward more repetition (Figure~\ref{fig:a-downsampling}). Heavily downsampled curves are jagged at small budgets and smoother at larger ones.

\begingroup
\setlength{\intextsep}{20pt}
\begin{figure}[htbp]
\centering
\includegraphics[width=1\linewidth]{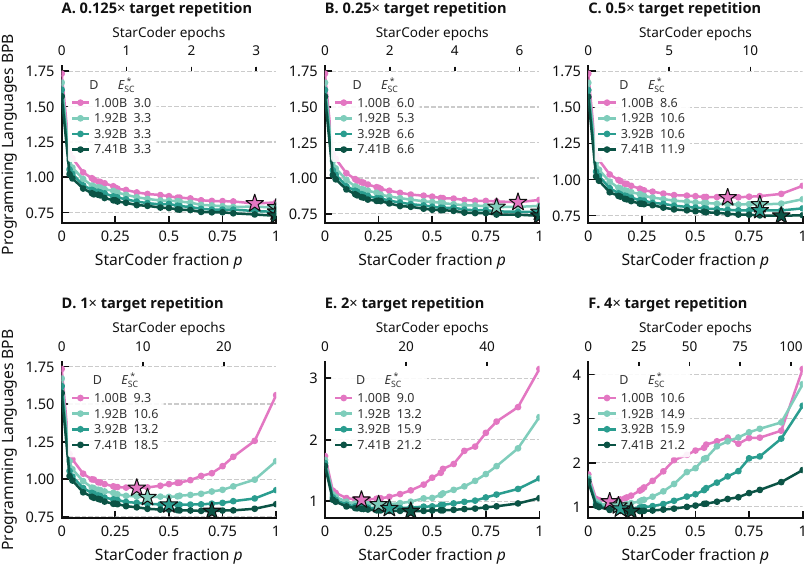}
\caption{Larger token budgets generally favor more repetition, although the shift is not monotone at every degree of downsampling. Each panel holds nominal repetition fixed while scaling the token budget and the StarCoder subset together for the 210M proxy. Legends give each budget's minimizing StarCoder epochs, and top axes show nominal epochs. Stars mark observed grid minima.}
\label{fig:a-downsampling}
\end{figure}
\endgroup

\subsection{Scaling and downstream results}
\label{app:scaling-downstream}
\label{app:compute-equivalence}
\label{app:accuracy-components}

Table~\ref{tab:a-compute-equivalence} gives the fitted scaling laws used to estimate the compute multiples of Section~\ref{sec:results-pretraining}. Table~\ref{tab:a-accuracy-components} gives every component's BPB and accuracy at $10^{21}$ FLOPs, from which Figure~\ref{fig:accuracy} is computed, with accuracy scored as in Appendix~\ref{app:accuracy}.

\begingroup
\setlength{\intextsep}{20pt}
\begin{table}[htbp]
\caption{Estimated training compute that each baseline needs to reach MARINER's measured loss at each compute scale, as a multiple of MARINER's compute, with the compute saved in parentheses. Fits use the measured compute scales of Table~\ref{tab:scaling-main} with $c = C/10^{18}$. RMSE is the root-mean-square residual over those compute scales, in BPB. Daggers mark multiples extrapolated beyond the baseline's largest measured compute scale.}
\label{tab:a-compute-equivalence}
\centering
\footnotesize
\setlength{\tabcolsep}{2.8pt}
\begin{tabular}{@{}llrrrrr@{}}
\toprule
Baseline & Fitted loss & RMSE & \multicolumn{4}{c}{Multiple of MARINER's compute (compute saved)} \\
\cmidrule(lr){4-7}
 & & & $3\times10^{18}$ & $2\times10^{19}$ & $3\times10^{20}$ & $10^{21}$ \\
\midrule
\multicolumn{7}{l}{\emph{Uncheatable Eval}} \\
\quad Proportional & $0.497 + 0.638\,c^{-0.150}$ & 0.0015 & $2.05\times$ (51\%) & $2.36\times$ (58\%) & $2.78\times$ (64\%) & $3.25\times^\dagger$ (69\%) \\
\quad UniMax-8 & $0.480 + 0.633\,c^{-0.143}$ & 0.0009 & $1.68\times$ (40\%) & $1.98\times$ (49\%) & $2.28\times$ (56\%) & $2.57\times^\dagger$ (61\%) \\
\quad Olmix & $0.489 + 0.607\,c^{-0.152}$ & 0.0008 & $1.29\times$ (22\%) & $1.40\times$ (28\%) & $1.47\times$ (32\%) & $1.61\times^\dagger$ (38\%) \\
\multicolumn{7}{l}{\emph{OlmoBaseEval Easy}} \\
\quad Proportional & $0.310 + 1.048\,c^{-0.153}$ & 0.0030 & $2.81\times$ (64\%) & $3.12\times$ (68\%) & $4.78\times^\dagger$ (79\%) & $5.88\times^\dagger$ (83\%) \\
\quad UniMax-8 & $0.239 + 1.047\,c^{-0.144}$ & 0.0010 & $1.69\times$ (41\%) & $1.71\times$ (42\%) & $1.98\times$ (50\%) & $2.00\times^\dagger$ (50\%) \\
\quad Olmix & $0.187 + 1.048\,c^{-0.133}$ & 0.0018 & $1.23\times$ (19\%) & $1.28\times$ (22\%) & $1.41\times$ (29\%) & $1.35\times^\dagger$ (26\%) \\
\bottomrule
\end{tabular}
\end{table}
\endgroup

\Needspace{10\baselineskip}
\captionof{table}{Per-component OlmoBaseEval Easy BPB and accuracy at $10^{21}$ FLOPs for the four mixtures. The $n$ column counts accuracy examples; for machine-translated MBPP it counts the problems retained in each language. Python MBPP appears twice, as in the BPB suite. Bold marks the lowest BPB and the highest accuracy in each row, including ties.}
\label{tab:a-accuracy-components}
\nopagebreak[4]
\begingroup
\scriptsize
\setlength{\tabcolsep}{2.5pt}
\renewcommand{\arraystretch}{0.9}
\renewcommand*{\theHtable}{components.\arabic{table}}
\begin{longtable}{lrrrrrrrrr}
\toprule
& & \multicolumn{4}{c}{BPB} & \multicolumn{4}{c}{Accuracy} \\
\cmidrule(lr){3-6}\cmidrule(lr){7-10}
Component & $n$ & Proportional & UniMax-8 & Olmix & MARINER & Proportional & UniMax-8 & Olmix & MARINER \\
\midrule
\endfirsthead
\multicolumn{10}{l}{\emph{Table~\ref{tab:a-accuracy-components}, continued}} \\
\toprule
& & \multicolumn{4}{c}{BPB} & \multicolumn{4}{c}{Accuracy} \\
\cmidrule(lr){3-6}\cmidrule(lr){7-10}
Component & $n$ & Proportional & UniMax-8 & Olmix & MARINER & Proportional & UniMax-8 & Olmix & MARINER \\
\midrule
\endhead
\bottomrule
\endlastfoot
\multicolumn{10}{l}{\emph{Question answering (lm-eval overlap)}} \\
\quad ARC Easy & 2376 & 0.594 & 0.603 & \textbf{0.562} & 0.569 & 69.1\% & 68.6\% & \textbf{72.5\%} & 71.1\% \\
\quad ARC Challenge & 1172 & 0.835 & 0.809 & \textbf{0.778} & \textbf{0.778} & 38.1\% & 37.8\% & \textbf{40.3\%} & 39.5\% \\
\quad CommonsenseQA & 1221 & \textbf{0.880} & 0.886 & 0.902 & 0.933 & 27.4\% & 25.7\% & \textbf{34.1\%} & 28.7\% \\
\quad HellaSwag & 10042 & \textbf{0.749} & 0.766 & 0.751 & 0.767 & \textbf{63.1\%} & 58.5\% & 62.4\% & 58.8\% \\
\quad WinoGrande & 1267 & 1.271 & 1.254 & \textbf{1.248} & 1.265 & \textbf{62.3\%} & 58.3\% & 62.0\% & 58.9\% \\
\quad SocialIQA & 1954 & 0.993 & \textbf{0.969} & 0.984 & 0.993 & 45.8\% & \textbf{45.9\%} & 45.3\% & 45.3\% \\
\quad PIQA & 1838 & 0.983 & \textbf{0.969} & 0.978 & 0.973 & \textbf{74.6\%} & \textbf{74.6\%} & \textbf{74.6\%} & \textbf{74.6\%} \\
\quad SciQ & 1000 & 0.502 & 0.515 & \textbf{0.487} & 0.488 & 95.0\% & 95.1\% & 95.4\% & \textbf{95.7\%} \\
\quad LAMBADA & 5153 & 0.433 & 0.481 & \textbf{0.409} & 0.455 & 60.3\% & 56.3\% & \textbf{61.9\%} & 58.7\% \\
\quad MedMCQA & 4183 & \textbf{1.238} & 1.298 & 1.248 & 1.284 & 29.5\% & 31.2\% & \textbf{33.6\%} & 30.8\% \\
\midrule
\multicolumn{10}{l}{\emph{QA answer selection}} \\*
\quad CoQA & 7728 & \textbf{0.501} & 0.503 & 0.550 & 0.517 & \textbf{80.8\%} & 79.2\% & 80.0\% & 79.0\% \\*
\quad DROP & 1588 & 1.278 & 1.329 & \textbf{1.217} & 1.270 & 40.7\% & 41.2\% & 40.8\% & \textbf{43.0\%} \\*
\quad Jeopardy & 2097 & 0.536 & 0.575 & \textbf{0.503} & 0.548 & 62.9\% & 62.6\% & \textbf{65.5\%} & 63.0\% \\*
\quad Natural Questions & 1999 & \textbf{0.935} & 0.978 & 0.939 & 1.015 & \textbf{35.7\%} & 32.7\% & 35.0\% & 32.5\% \\*
\quad SQuAD & 2110 & 0.208 & 0.226 & \textbf{0.205} & 0.214 & 87.4\% & 86.1\% & \textbf{88.2\%} & 87.4\% \\
\midrule
\multicolumn{10}{l}{\emph{MMLU}} \\*
\quad MMLU STEM & 3018 & 1.262 & 1.176 & 1.167 & \textbf{1.110} & 31.3\% & 31.3\% & 32.9\% & \textbf{33.3\%} \\*
\quad MMLU humanities & 4705 & 0.656 & 0.668 & \textbf{0.648} & 0.649 & 31.3\% & 31.7\% & 32.6\% & \textbf{33.2\%} \\*
\quad MMLU social sciences & 3077 & 0.779 & 0.820 & \textbf{0.760} & 0.785 & 37.2\% & 34.2\% & \textbf{40.1\%} & 39.7\% \\*
\quad MMLU other & 3242 & 0.897 & 0.942 & \textbf{0.878} & 0.908 & 39.6\% & 38.5\% & \textbf{43.6\%} & 40.8\% \\
\midrule
\multicolumn{10}{l}{\emph{Basic Skills}} \\*
\quad Arithmetic & 1047 & 1.104 & \textbf{0.635} & 0.748 & 0.669 & 50.8\% & 70.5\% & 68.2\% & \textbf{73.2\%} \\*
\quad String operations & 1219 & 1.477 & 1.277 & 1.140 & \textbf{1.081} & 34.8\% & 39.0\% & 48.8\% & \textbf{52.3\%} \\*
\quad Coding & 1012 & 0.458 & 0.408 & \textbf{0.376} & 0.382 & 68.9\% & 79.6\% & 76.7\% & \textbf{83.2\%} \\*
\quad Logical reasoning & 1118 & 0.278 & 0.279 & \textbf{0.266} & 0.285 & \textbf{94.4\%} & 91.9\% & 90.8\% & 93.5\% \\*
\quad Common knowledge & 1037 & \textbf{0.306} & \textbf{0.306} & 0.359 & 0.342 & 88.8\% & 89.1\% & \textbf{92.6\%} & 89.8\% \\*
\quad Pattern & 534 & 0.838 & 0.870 & 0.764 & \textbf{0.753} & 71.3\% & 76.4\% & 74.7\% & \textbf{79.2\%} \\
\midrule
\multicolumn{10}{l}{\emph{Minerva MATH}} \\*
\quad Algebra & 1187 & 0.647 & 0.525 & 0.548 & \textbf{0.511} & 4.9\% & 14.9\% & 10.4\% & \textbf{15.7\%} \\*
\quad Counting and probability & 474 & 0.615 & 0.525 & 0.539 & \textbf{0.509} & 3.2\% & 6.5\% & 7.8\% & \textbf{9.3\%} \\*
\quad Geometry & 479 & 0.665 & 0.542 & 0.562 & \textbf{0.524} & 3.5\% & 6.1\% & \textbf{7.5\%} & 7.1\% \\*
\quad Intermediate algebra & 903 & 0.652 & 0.520 & 0.542 & \textbf{0.502} & 3.1\% & 3.9\% & 4.3\% & \textbf{4.9\%} \\*
\quad Number theory & 540 & 0.697 & 0.583 & 0.609 & \textbf{0.569} & 3.1\% & 6.7\% & \textbf{6.9\%} & 6.7\% \\*
\quad Prealgebra & 871 & 0.610 & 0.511 & 0.526 & \textbf{0.497} & 6.0\% & 17.1\% & 15.7\% & \textbf{20.3\%} \\*
\quad Precalculus & 546 & 0.538 & 0.418 & 0.440 & \textbf{0.400} & 2.2\% & \textbf{5.3\%} & 4.9\% & \textbf{5.3\%} \\
\midrule
\multicolumn{10}{l}{\emph{Code}} \\*
\quad HumanEval & 164 & 0.485 & 0.417 & 0.455 & \textbf{0.416} & 6.1\% & 3.0\% & 12.8\% & \textbf{17.1\%} \\*
\quad MBPP & 500 & 0.661 & 0.603 & 0.596 & \textbf{0.540} & 6.4\% & 14.2\% & 15.2\% & \textbf{18.2\%} \\
\midrule
\multicolumn{10}{l}{\emph{Code: machine-translated MBPP}} \\
\quad Bash & 465 & 0.605 & 0.538 & 0.477 & \textbf{0.432} & 0.6\% & 1.1\% & 1.9\% & \textbf{4.1\%} \\
\quad C & 481 & 0.370 & 0.338 & 0.308 & \textbf{0.282} & 6.0\% & 12.3\% & 17.3\% & \textbf{17.7\%} \\
\quad C++ & 484 & 0.357 & 0.326 & 0.302 & \textbf{0.274} & 7.2\% & 13.8\% & 15.9\% & \textbf{22.3\%} \\
\quad C\# & 490 & 0.303 & 0.282 & 0.259 & \textbf{0.241} & 6.7\% & 10.4\% & 20.8\% & \textbf{25.1\%} \\
\quad Go & 481 & 0.395 & 0.354 & 0.323 & \textbf{0.293} & 0.2\% & 1.9\% & \textbf{4.8\%} & 4.6\% \\
\quad Haskell & 453 & 0.950 & 0.720 & 0.721 & \textbf{0.621} & 0.7\% & 4.0\% & 4.6\% & \textbf{6.6\%} \\
\quad Java & 483 & 0.266 & 0.242 & 0.229 & \textbf{0.208} & 6.8\% & 13.3\% & 17.6\% & \textbf{25.7\%} \\
\quad JavaScript & 485 & 0.449 & 0.419 & 0.397 & \textbf{0.376} & 6.4\% & 9.1\% & 16.5\% & \textbf{17.9\%} \\
\quad MATLAB & 460 & 0.695 & 0.552 & 0.558 & \textbf{0.477} & 2.4\% & 7.6\% & 8.9\% & \textbf{14.1\%} \\
\quad PHP & 485 & 0.396 & 0.370 & 0.350 & \textbf{0.322} & 7.0\% & 11.8\% & 14.4\% & \textbf{22.1\%} \\
\quad Python & 500 & 0.662 & 0.604 & 0.597 & \textbf{0.539} & 7.8\% & 16.2\% & 18.8\% & \textbf{20.6\%} \\
\quad R & 474 & 0.658 & 0.575 & 0.550 & \textbf{0.499} & 1.9\% & 7.4\% & 8.0\% & \textbf{9.7\%} \\
\quad Ruby & 493 & 0.641 & 0.587 & 0.553 & \textbf{0.501} & 5.3\% & 11.4\% & 16.0\% & \textbf{20.5\%} \\
\quad Rust & 481 & 0.474 & 0.422 & 0.395 & \textbf{0.343} & 2.9\% & 5.4\% & 10.2\% & \textbf{12.3\%} \\
\quad Scala & 479 & 0.701 & 0.611 & 0.557 & \textbf{0.493} & 0.6\% & 2.9\% & 3.3\% & \textbf{5.2\%} \\
\quad Swift & 483 & 0.440 & 0.392 & 0.363 & \textbf{0.330} & 5.8\% & 11.2\% & 16.6\% & \textbf{20.1\%} \\
\quad TypeScript & 489 & 0.404 & 0.371 & 0.346 & \textbf{0.328} & 6.5\% & 12.5\% & 16.6\% & \textbf{18.6\%} \\
\end{longtable}
\addtocounter{table}{-1}\endgroup

\subsection{Large-scale validation}
\label{app:large-scale}

The 67B run is a mixture-of-experts model with 67B parameters, 2B of them active per token, trained on 10T tokens with a two-phase mixture that changes at 80\% of training. Three smaller models in the same recipe (0.7B, 2.0B, and 4.8B parameters, about 5,000 tokens per active parameter) were trained on this mixture and on proportional mixing, with only the mixture weights changed. Their final checkpoints and the 67B run's were scored on HumanEval (10-shot) and GSM8K (5-shot) reference solutions; the plotted loss is the mean of the two tasks' bits per byte.

Since it is impossible to determine the floor $E$ of $L = E + A\,C^{-\alpha}$ with three points per mixture, we share one floor between the two mixtures' scaling fits, which are scored on the same reference solutions, and set it so that the optimized mixture's law passes through the 67B run's measured loss of 0.252 BPB ($E = 0.207$); $A$ and $\alpha$ are fitted separately for each mixture by least squares on $\log(L - E)$. With this floor, proportional mixing reaches 0.262 BPB at the 67B run's compute, so the optimized mixture's loss is 3.8\% lower, and proportional mixing would need 2.5 times that compute to match it.

\FloatBarrier
\section{Mixture sensitivity, noise, and predictability}
\label{app:reliability}

At a fixed model size and token budget, each run passes from the corpus $\Omega$ to a measured task loss in four stages,
\begin{equation}
\Omega \xrightarrow{\;\pi_w\;} \mathcal{C} \xrightarrow{\;\kappa\;} \mathbf{x} \xrightarrow{\;A(\cdot,\,Z_A)\;} \theta \xrightarrow{\;\mathcal{M}_t(\cdot,\,Z_E)\;} y_t.
\label{eq:pipeline}
\end{equation}
\begin{itemize}
  \item The mixture $w$ sets how many tokens come from each bucket, and consequently how often each bucket repeats.
  \item The sampling policy $\pi_w$ chooses which fixed-length token chunks of each bucket enter the multiset $\mathcal{C}$, and the ordering $\kappa$ shuffles them into the training stream $\mathbf{x}$.
  \item Training $A$ with randomness source $Z_A$ produces the model $\theta$.
  \item Evaluation $\mathcal{M}_t$ measures model $\theta$  loss $y_t$ on task $t$.

\end{itemize}
In our setup, every swarm run uses trainer seed 0 and its own data seed, which sets $\mathcal{C}$ and $\mathbf{x}$, and evaluation on fixed sets adds no randomness. The expected loss $f_t(w)$ and the repeat variance $\sigma_t^2(w)$ are conditional on that trainer seed. The repeated proportional runs vary only the data seed, in order to estimate the variation from chunk sampling and shuffle order at the proportional mixture. The trained proposals repeats each mixture over three trainer seeds at a fixed data seed.

We define a task's mixture sensitivity as the change in its expected loss across the mixtures that the partition allows. A high cross-validated $R^2$ need not mean accurate predictions near the best mixtures (Appendix~\ref{app:snr}). Without a fitted surrogate, signal-to-noise ratios and single-bucket removals show whether the partition allows changes that help a task (Appendices~\ref{app:snr} and~\ref{app:removals}). Repeated runs at several mixtures show how repeat noise varies with the mixture (Appendix~\ref{app:heteroskedastic}).

\subsection{Signal-to-noise ratios}
\label{app:snr}
\begin{table}[p]
\caption{Signal-to-noise and surrogate fit quality of every OlmoBaseEval Easy component on the Qwen3 360M/1.6B swarm, in the order of the Olmix paper. Swarm mean and std are computed across the 279 non-anchor mixtures, and proportional mean and std across the ten proportional repeats. SNR is swarm std divided by proportional std. The $\rho$ columns give cross-validated Spearman correlations from the frozen fitting procedure, averaged over ten assignments of the swarm to five mixture-blocked folds. Subtasks are indented under their task, and each has weight 1/51 in the OlmoBaseEval Easy mean.}
\label{tab:a-snr}
\centering
\footnotesize
\setlength{\tabcolsep}{2pt}
\renewcommand{\arraystretch}{0.85}
\resizebox{\linewidth}{!}{\begin{tabular}{lrrrrrrr}
\toprule
Component & Swarm mean & Swarm std & Prop. mean & Prop. std & \textbf{SNR} & MARINER $\rho$ & Olmix $\rho$ \\
\midrule
\textbf{OlmoBaseEval Easy mean} & 1.223 & 0.047 & 1.198 & 0.0038 & \textbf{12.6} & 0.89 & 0.80 \\
\midrule
\multicolumn{8}{l}{\emph{Math}} \\
Minerva MATH (7) & & & & & & & \\
\quad Algebra & 1.068 & 0.058 & 1.157 & 0.0080 & \textbf{7.2} & 0.91 & 0.69 \\
\quad Counting and probability & 0.987 & 0.044 & 1.036 & 0.0062 & \textbf{7.0} & 0.85 & 0.47 \\
\quad Geometry & 1.103 & 0.057 & 1.180 & 0.0046 & \textbf{12.4} & 0.88 & 0.62 \\
\quad Intermediate algebra & 1.037 & 0.058 & 1.134 & 0.0097 & \textbf{5.9} & 0.91 & 0.66 \\
\quad Number theory & 1.070 & 0.048 & 1.130 & 0.0055 & \textbf{8.8} & 0.89 & 0.56 \\
\quad Prealgebra & 0.999 & 0.050 & 1.062 & 0.0062 & \textbf{8.1} & 0.88 & 0.62 \\
\quad Precalculus & 0.897 & 0.053 & 0.986 & 0.0074 & \textbf{7.2} & 0.91 & 0.70 \\
\midrule
\multicolumn{8}{l}{\emph{Code}} \\
HumanEval & 0.956 & 0.054 & 1.014 & 0.0185 & \textbf{2.9} & 0.82 & 0.78 \\
MBPP & 1.127 & 0.073 & 1.144 & 0.0089 & \textbf{8.2} & 0.89 & 0.74 \\
MT MBPP (17) & & & & & & & \\
\quad Bash & 1.251 & 0.130 & 1.245 & 0.0283 & \textbf{4.6} & 0.92 & 0.94 \\
\quad C & 0.701 & 0.057 & 0.712 & 0.0088 & \textbf{6.5} & 0.96 & 0.94 \\
\quad C++ & 0.678 & 0.062 & 0.689 & 0.0069 & \textbf{9.0} & 0.96 & 0.96 \\
\quad C\# & 0.569 & 0.052 & 0.571 & 0.0048 & \textbf{10.9} & 0.95 & 0.96 \\
\quad Go & 0.824 & 0.080 & 0.846 & 0.0098 & \textbf{8.1} & 0.92 & 0.92 \\
\quad Haskell & 1.682 & 0.068 & 1.720 & 0.0233 & \textbf{2.9} & 0.80 & 0.65 \\
\quad Java & 0.506 & 0.047 & 0.510 & 0.0061 & \textbf{7.8} & 0.94 & 0.96 \\
\quad JavaScript & 0.821 & 0.067 & 0.834 & 0.0071 & \textbf{9.4} & 0.93 & 0.92 \\
\quad MATLAB & 1.207 & 0.052 & 1.229 & 0.0150 & \textbf{3.5} & 0.81 & 0.54 \\
\quad PHP & 0.733 & 0.059 & 0.745 & 0.0123 & \textbf{4.8} & 0.96 & 0.94 \\
\quad Python & 1.126 & 0.074 & 1.144 & 0.0088 & \textbf{8.4} & 0.90 & 0.75 \\
\quad R & 1.239 & 0.072 & 1.260 & 0.0099 & \textbf{7.3} & 0.91 & 0.82 \\
\quad Ruby & 1.283 & 0.123 & 1.308 & 0.0181 & \textbf{6.8} & 0.92 & 0.89 \\
\quad Rust & 1.065 & 0.120 & 1.086 & 0.0328 & \textbf{3.7} & 0.92 & 0.91 \\
\quad Scala & 1.314 & 0.083 & 1.321 & 0.0206 & \textbf{4.0} & 0.91 & 0.87 \\
\quad Swift & 0.915 & 0.084 & 0.929 & 0.0216 & \textbf{3.9} & 0.93 & 0.89 \\
\quad TypeScript & 0.785 & 0.071 & 0.795 & 0.0063 & \textbf{11.2} & 0.94 & 0.94 \\
\midrule
\multicolumn{8}{l}{\emph{Question answering}} \\
ARC (2) & & & & & & & \\
\quad ARC Easy & 1.245 & 0.136 & 1.103 & 0.0132 & \textbf{10.3} & 0.78 & 0.67 \\
\quad ARC Challenge & 1.359 & 0.123 & 1.245 & 0.0155 & \textbf{7.9} & 0.80 & 0.62 \\
MMLU STEM & 1.906 & 0.079 & 1.851 & 0.0106 & \textbf{7.4} & 0.66 & 0.58 \\
MMLU humanities & 1.092 & 0.047 & 1.024 & 0.0163 & \textbf{2.9} & 0.82 & 0.77 \\
MMLU social sciences & 1.286 & 0.062 & 1.184 & 0.0123 & \textbf{5.0} & 0.85 & 0.81 \\
MMLU other & 1.547 & 0.082 & 1.405 & 0.0064 & \textbf{12.7} & 0.88 & 0.84 \\
CommonsenseQA & 1.537 & 0.139 & 1.423 & 0.0286 & \textbf{4.9} & 0.70 & 0.54 \\
HellaSwag & 1.042 & 0.026 & 0.986 & 0.0016 & \textbf{16.3} & 0.89 & 0.88 \\
WinoGrande & 1.459 & 0.023 & 1.421 & 0.0088 & \textbf{2.6} & 0.69 & 0.67 \\
SocialIQA & 1.434 & 0.166 & 1.305 & 0.0148 & \textbf{11.2} & 0.80 & 0.65 \\
PIQA & 1.336 & 0.084 & 1.267 & 0.0076 & \textbf{11.0} & 0.79 & 0.80 \\
CoQA & 1.021 & 0.129 & 0.829 & 0.0253 & \textbf{5.1} & 0.87 & 0.82 \\
DROP & 1.961 & 0.162 & 1.847 & 0.0359 & \textbf{4.5} & 0.64 & 0.41 \\
Jeopardy & 1.660 & 0.076 & 1.569 & 0.0249 & \textbf{3.0} & 0.76 & 0.73 \\
Natural Questions & 1.775 & 0.163 & 1.593 & 0.0222 & \textbf{7.3} & 0.80 & 0.64 \\
SQuAD & 0.783 & 0.097 & 0.644 & 0.0254 & \textbf{3.8} & 0.81 & 0.72 \\
SciQ & 1.351 & 0.150 & 1.192 & 0.0093 & \textbf{16.1} & 0.74 & 0.63 \\
Basic Skills (6) & & & & & & & \\
\quad Arithmetic & 2.179 & 0.170 & 2.323 & 0.0274 & \textbf{6.2} & 0.77 & 0.60 \\
\quad String operations & 2.970 & 0.093 & 2.954 & 0.0714 & \textbf{1.3} & 0.50 & 0.45 \\
\quad Coding & 0.926 & 0.118 & 1.082 & 0.0270 & \textbf{4.4} & 0.89 & 0.72 \\
\quad Logical reasoning & 0.484 & 0.039 & 0.440 & 0.0187 & \textbf{2.1} & 0.54 & 0.44 \\
\quad Common knowledge & 1.289 & 0.084 & 1.162 & 0.0364 & \textbf{2.3} & 0.67 & 0.59 \\
\quad Pattern & 1.612 & 0.059 & 1.592 & 0.0531 & \textbf{1.1} & 0.21 & 0.19 \\
LAMBADA & 1.102 & 0.066 & 0.979 & 0.0123 & \textbf{5.4} & 0.92 & 0.90 \\
MedMCQA & 2.088 & 0.155 & 1.865 & 0.0161 & \textbf{9.6} & 0.84 & 0.85 \\
\bottomrule
\end{tabular}}
\end{table}

A task's SNR is a property of the experiment and not of the task alone. We compute it as the standard deviation of the task's loss across the swarm's mixtures over the standard deviation of its proportional repeats (Table~\ref{tab:a-snr}), so it depends on the partition, the proxy scale, the mixtures sampled, and the noise at the proportional mixture. \citet{heinemanSignalNoiseFramework2025} instead define a benchmark's signal as its spread across models and its noise as its variation between training checkpoints, and they filter noisy subtasks to make multi-task evaluations more reliable. Appendix~\ref{app:analysis-snr} applies the same filtering to the optimization objective. If every mixture were as noisy as the proportional repeats, $\mathrm{SNR}^2-1$ would be the variance of the expected loss across the swarm relative to the repeat variance, and $1-1/\mathrm{SNR}^2$ would be the highest expected $R^2$ that any surrogate can reach against single runs (Figure~\ref{fig:r7}). The Pattern component of Basic Skills has an SNR of 1.1, so exact predictions of its expected loss would explain about a sixth of the variation in its measured loss. Averaging repeated runs of each mixture would raise this share.

A low SNR can come from low mixture sensitivity or from large repeat noise. HellaSwag and WinoGrande vary about equally across the swarm, but WinoGrande's repeat standard deviation is more than five times HellaSwag's, and its SNR is 2.6 against 16. The String operations component varies more across the swarm than either task, but most of that variation is repeat noise, and its SNR is 1.3.

A high SNR across the swarm does not show that single runs can tell the best mixtures apart, because the swarm's spread includes its worst mixtures. SciQ's loss varies across the swarm by many times its repeat standard deviation, while the measured losses of its 30 best held-out mixtures have a standard deviation less than twice as large. Selecting these mixtures by their measured loss narrows this spread, so the comparison is descriptive rather than an SNR of the best mixtures. MARINER orders these 30 SciQ mixtures partly in reverse (Figure~\ref{fig:analysis-floor}).

\subsection{Single-bucket removals}
\label{app:removals}

\begin{figure}[tbp]
\centering
\includegraphics[width=\linewidth]{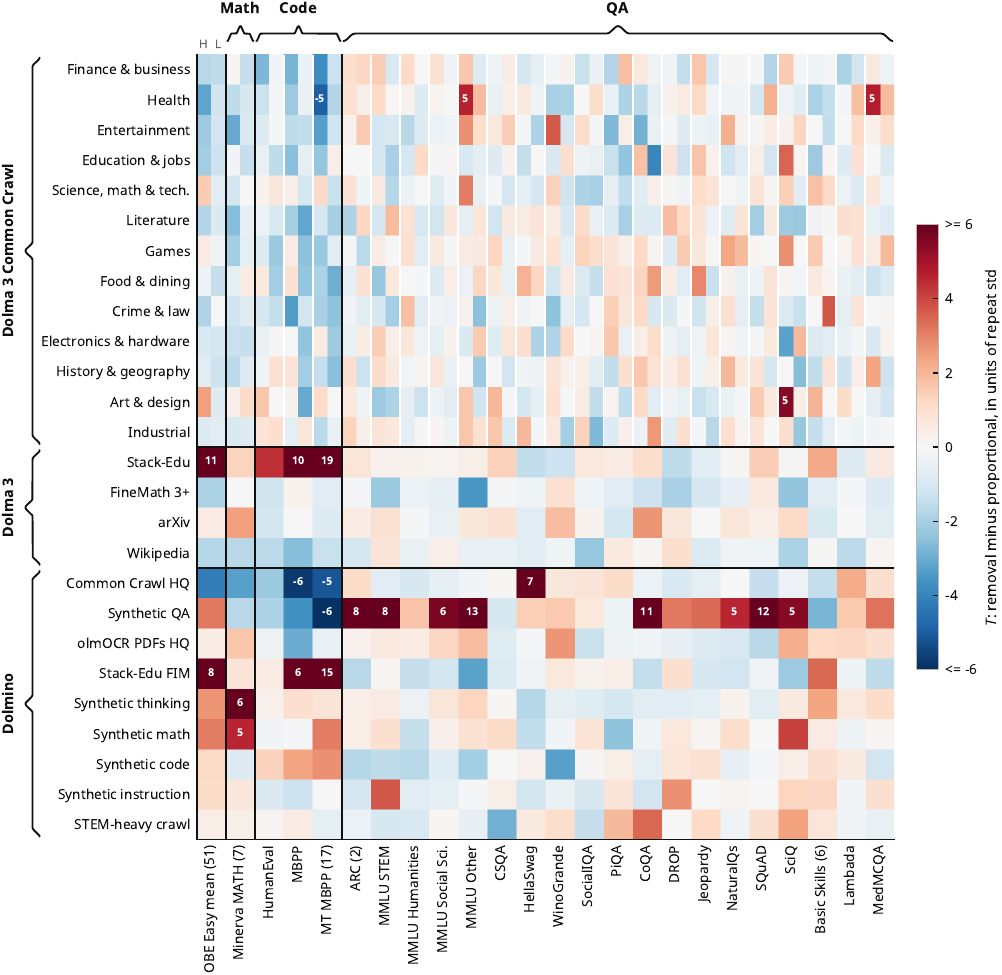}
\caption{Most single-bucket removals change no task's loss detectably. Rows are the buckets removed from the proportional mixture at Qwen3 360M/1.6B, and each Common Crawl topic's row holds its high-quality (H, left) and low-quality (L, right) buckets. Columns are the OlmoBaseEval Easy mean and its 23 tasks, with the components of a task averaged within each run (counts in parentheses). Colors give $T_{t,i}$ (Equation~\ref{eq:removal-t}), and red means that the removal raises BPB. Annotated cells pass Holm's correction across each task's 39 removals and show $T_{t,i}$ rounded to an integer.}
\label{fig:a-deletion}
\end{figure}

In the swarm's 39 removal runs, we removed one bucket at a time from the proportional mixture and redistributed its tokens among the other buckets in proportion to their weights. Comparing each removal run with the proportional repeats identifies the reallocations whose effects exceed repeat noise. Only two of the 39 removals change the OlmoBaseEval Easy mean detectably, even though that mean varies across the swarm by 12.6 times its repeat standard deviation (Figure~\ref{fig:a-deletion}).

\needspace{16\baselineskip}
Removing bucket $i$ multiplies the weight of every other bucket by $1/(1-p_i)$, where $p_i$ is bucket $i$'s share of the corpus (Table~\ref{tab:a-buckets}). For task $t$, let $y_t^{(-i)}$ be the loss of the run without bucket $i$, and let $\bar y_t^{\rm prop}$ and $s_t$ be the mean and standard deviation of the loss over the $n=11$ proportional runs (the ten repeats and the swarm's own proportional run). The removal statistic is
\begin{equation}
T_{t,i}=\frac{y_t^{(-i)}-\bar y_t^{\rm prop}}{s_t\sqrt{1+1/n}}.
\label{eq:removal-t}
\end{equation}
If the losses are independent and Gaussian with a common variance, and removing bucket $i$ leaves the expected loss of task $t$ unchanged, $T_{t,i}$ follows a $t$ distribution with $n-1=10$ degrees of freedom. We correct the two-sided $p$-values of each task's 39 removals with Holm's method at level 0.05 \citep{holmSimpleSequentiallyRejective1979}, whose first step requires $|T_{t,i}|>4.4$ with one run per removal. Figure~\ref{fig:a-deletion} shows $T_{t,i}$ for every pair and marks the pairs that pass.

Each removal measures the net effect of one reallocation from proportional sampling, where the 0.9 epochs worth of tokens from the removed bucket is distributed proportionally to all remaining buckets. A removal leaves a task's loss nearly unchanged if the bucket matters little to the task or if the remaining buckets substitute for it. After the removal of one of the 26 Common Crawl topic buckets, 25 related buckets remain in the mixture, and only two of these 26 removals move any task detectably. A task with small removal effects can therefore still have high mixture sensitivity.

A removal also does not measure the effect of repeating a bucket. No bucket in a removal mixture exceeds 1.12 epochs, whereas each of the swarm's 238 sampled mixtures repeats at least one bucket for more than seven epochs, and MARINER's optima repeat the code, math, synthetic, and PDF sources for several epochs (Figure~\ref{fig:mixture-epochs}). Our controlled sweeps measure the effect of repetition directly for a few buckets (Figure~\ref{fig:domain-repetition} and Appendix~\ref{app:ladders}). MARINER estimates it for every bucket from the swarm's sampled mixtures and predicts the loss of mixtures that were not trained.

\subsection{Repeat noise varies with the mixture}
\label{app:heteroskedastic}

The precision of a task measurement depends on the training mixture. We trained ten two-phase mixtures of Nemotron-CC and StarCoder five times each with different data seeds, on a 60M-parameter proxy with 1.0B tokens and StarCoder repeated as often as in a 5.73T-token target run. Each mixture sets one StarCoder fraction $p^{(0)}$ for the first half of training and another, $p^{(1)}$, for the second. The repeat standard deviation of programming-languages BPB differs by a factor of 50 across these mixtures (Table~\ref{tab:a-heteroskedastic}). The two single-source mixtures are the noisiest, and the repeat standard deviation generally rises with mean loss. In the 39-bucket setting, we repeated the low-loss center mixture of the factorial in Appendix~\ref{app:analysis-factorial} in 20 one-phase runs, varying only the data seed and holding trainer seed 0 fixed. Their OlmoBaseEval Easy BPB standard deviation is 0.0034, against 0.0038 for the proportional repeats. The repeated low-loss mixtures of both experiments vary within a factor of two of the proportional mixture, and the single-source mixtures of the Nemotron-CC/StarCoder experiment vary up to 25 times more.

\begin{table}[htbp]
\caption{Repeat noise of programming-languages BPB across the ten two-phase Nemotron-CC/StarCoder mixtures, five data-seed repeats each, sorted by repeat std. $p^{(0)}$ and $p^{(1)}$ are the StarCoder fractions in the first and second halves of training.}
\label{tab:a-heteroskedastic}
\centering
\footnotesize
\begin{tabular}{rrrr}
\toprule
$p^{(0)}$ & $p^{(1)}$ & Mean BPB & Repeat std \\
\midrule
0.00 & 0.25 & 0.915 & 0.0008 \\
0.80 & 0.10 & 0.938 & 0.0009 \\
0.04 & 0.04 & 1.046 & 0.0016 \\
0.23 & 0.25 & 0.913 & 0.0020 \\
0.00 & 0.28 & 0.913 & 0.0030 \\
0.50 & 0.80 & 1.517 & 0.0045 \\
0.50 & 0.50 & 1.062 & 0.0048 \\
0.01 & 0.80 & 1.281 & 0.0049 \\
0.00 & 0.00 & 1.523 & 0.0099 \\
1.00 & 1.00 & 2.530 & 0.0409 \\
\bottomrule
\end{tabular}
\end{table}

\subsection{Prediction error beyond repeat noise}
\label{app:prediction-error}

Under the proportional-noise approximation, repeat noise accounts for a small part of the surrogates' prediction errors. Write a run's loss at mixture $w$ as $y_t=f_t(w)+\epsilon_t$, where the repeat noise $\epsilon_t$ has mean zero and variance $\sigma_t^2(w)$. For a surrogate $\hat f_t$ fitted without that run, the expected squared error over the swarm's mixtures is the mean repeat variance plus the error in the predicted expected loss,
\begin{equation}
\mathbb{E}\big[(y_t-\hat f_t(w))^2\big]=\mathbb{E}_w\big[\sigma_t^2(w)\big]+\mathbb{E}_w\big[(f_t(w)-\hat f_t(w))^2\big].
\label{eq:error-split}
\end{equation}
With the proportional repeat variance in place of $\sigma_t^2(w)$, repeat noise accounts for a median 12\% of MARINER's cross-validated squared error on the OlmoBaseEval Easy components and 2\% on the Uncheatable Eval components (Table~\ref{tab:fit}). Under this approximation, most of MARINER's error lies in the predicted expected loss, including on the Uncheatable Eval components, whose SNRs exceed those of most OlmoBaseEval Easy components.

\begin{table}[htbp]
\caption{Component medians for Figure~\ref{fig:r7}, using 279 non-anchor mixtures and ten fold assignments. $R^2=1-\mathrm{MSE}/\sigma_{\mathrm{swarm}}^2$; noise share is $\sigma_{\mathrm{prop}}^2/\mathrm{MSE}$, which is 100\% at the noise ceiling. Squared errors are averaged over fold assignments first. RegMix is the tuned regressor of Table~\ref{tab:a-baseline-validation}, its trees and leaves chosen by the inner folds. The last column counts components with MARINER RMSE within twice the proportional std.}
\label{tab:fit}
\centering
\footnotesize
\setlength{\tabcolsep}{4pt}
\resizebox{\linewidth}{!}{\begin{tabular}{lrrrrrrrrr}
\toprule
& & & \multicolumn{3}{c}{$R^2$} & \multicolumn{3}{c}{Noise share} & \\
\cmidrule(lr){4-6}\cmidrule(lr){7-9}
Components & $n$ & SNR & MARINER & Olmix & RegMix & MARINER & Olmix & RegMix & Count \\
\midrule
OlmoBaseEval Easy, all & 51 & 6.8 & 0.70 & 0.51 & 0.68 & 12\% & 8\% & 10\% & 17 \\
\quad math & 7 & 7.2 & 0.70 & 0.23 & 0.59 & 5\% & 2\% & 4\% & 0 \\
\quad code & 19 & 6.8 & 0.87 & 0.84 & 0.84 & 18\% & 13\% & 16\% & 9 \\
\quad question answering & 25 & 5.1 & 0.47 & 0.25 & 0.58 & 7\% & 5\% & 10\% & 8 \\
Uncheatable & 7 & 21.0 & 0.90 & 0.72 & 0.78 & 2\% & 1\% & 1\% & 0 \\
\bottomrule
\end{tabular}}
\end{table}

\subsection{Proposals for higher-SNR subsets of OlmoBaseEval Easy}
\label{app:analysis-snr}

Restricting the objective to its higher-SNR components lowers their mean loss without a detected change in the full objective. We optimized MARINER for the OlmoBaseEval Easy components with SNR at least five (32 of 51) and at least eight (17 of 51) and trained both proposals with three trainer seeds (Table~\ref{tab:a-snr-subset}). Each subset proposal lowers its own subset's mean by 0.006--0.007 BPB relative to the full-objective proposal.

\begin{table}[htbp]
\caption{MARINER's proposals optimized for the OlmoBaseEval Easy components with SNR at least five (32 of 51) and at least eight (17 of 51). Each was trained at $3\times10^{18}$ FLOPs at the objective's data seed and trainer seeds 0 to 2, then scored on the full mean and on both subset means. The full-objective proposal is MARINER's Table~\ref{tab:a-baseline-validation} row at the same seeds. Measured values are means $\pm$ std over seeds, and $\Delta$ pairs each run with the full-objective proposal at the same trainer seed ($\pm$ SE). Predicted $\Delta$ is the difference between the same two proposals under the MARINER fit that produced them. A negative $\Delta$ is an improvement.}
\label{tab:a-snr-subset}
\centering
\footnotesize
\setlength{\tabcolsep}{3.5pt}
\resizebox{\linewidth}{!}{\begin{tabular}{lrrrrrr}
\toprule
& \multicolumn{2}{c}{Full mean (51)} & \multicolumn{2}{c}{SNR $\geq 5$ (32)} & \multicolumn{2}{c}{SNR $\geq 8$ (17)} \\
\cmidrule(lr){2-3}\cmidrule(lr){4-5}\cmidrule(lr){6-7}
Objective optimized & Measured & $\Delta$ & Measured & $\Delta$ & Measured & $\Delta$ \\
\midrule
Full mean (MARINER) & $1.0678 \pm 0.0052$ & -- & $1.0262 \pm 0.0040$ & -- & $0.9857 \pm 0.0035$ & -- \\
SNR $\geq 5$ subset & $1.0652 \pm 0.0030$ & $-0.003 \pm 0.004$ & $1.0198 \pm 0.0016$ & $-0.006 \pm 0.001$ & $0.9773 \pm 0.0023$ & $-0.008 \pm 0.002$ \\
\quad predicted $\Delta$ & & $+0.001$ & & $-0.001$ & & $-0.001$ \\
SNR $\geq 8$ subset & $1.0690 \pm 0.0017$ & $+0.001 \pm 0.003$ & $1.0287 \pm 0.0019$ & $+0.002 \pm 0.001$ & $0.9785 \pm 0.0022$ & $-0.007 \pm 0.001$ \\
\quad predicted $\Delta$ & & $+0.003$ & & $+0.001$ & & $-0.004$ \\
\bottomrule
\end{tabular}}
\end{table}

\FloatBarrier
\section{Extrapolation and swarm coverage}
\label{app:extrapolation}

\subsection{Swarm support}
\label{app:support}

\begin{figure}[htbp]
\centering
\includegraphics[width=0.9\linewidth]{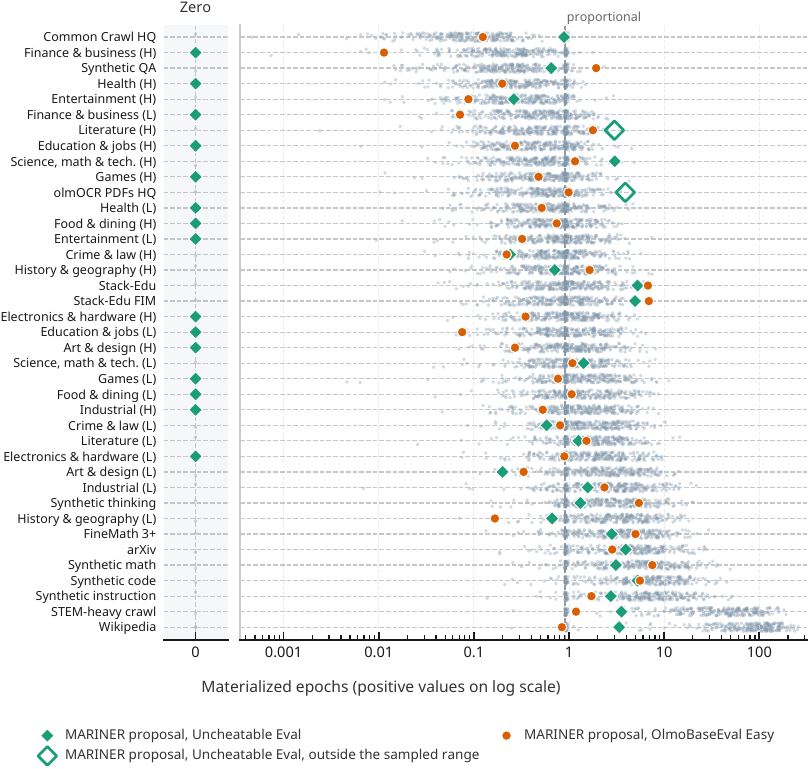}
\caption{MARINER's Uncheatable Eval proposal exceeds the swarm's sampled exposure in two buckets, and its OlmoBaseEval Easy proposal stays within every bucket's sampled range. Markers give the materialized epochs of MARINER's proposal for each objective, and faint dots those of the 280 mixtures of the Qwen3 360M/1.6B swarm. A hollow marker lies outside the range of positive epochs that the swarm sampled for that bucket. Buckets at zero weight sit in the shaded column at the left, positive epochs are on a logarithmic axis, and the dashed line marks proportional sampling. Buckets are ordered by pool size, and Common Crawl topic buckets carry their quality stratum (H or L).}
\label{fig:a-support}
\end{figure}

MARINER's OlmoBaseEval Easy proposal stays within the range of exposures that the swarm sampled for every bucket, and its Uncheatable Eval proposal exceeds that range for two buckets, Common Crawl literature~(H) and olmOCR PDFs HQ (Figure~\ref{fig:a-support}). For these two buckets, the predicted loss of the Uncheatable Eval proposal relies on each bucket's fitted benefit and harm beyond the swarm's exposures. Checking one bucket at a time misses mixtures that lie within every bucket's sampled range but far from every swarm mixture. We therefore also report the total-variation distance to the nearest swarm run (Figure~\ref{fig:analysis-extrapolation}).

\subsection{Local prediction accuracy near a low-loss mixture}
\label{app:analysis-factorial}

Accurate rankings across the swarm do not ensure accurate predictions of local improvements. In a two-level factorial at $3\times10^{18}$ FLOPs, we trained 16 mixtures around a low-loss center mixture for OlmoBaseEval Easy, each moving five groups of buckets up or down by a fixed weight. MARINER ranks the swarm's OlmoBaseEval Easy losses with a cross-validated Spearman correlation of 0.88 (Table~\ref{tab:a-ablations-full}), but it ranks these 16 mixtures with a Spearman correlation of 0.21. The mixture that adds weight to all five groups has the lowest measured loss of the 16, and MARINER predicts it to be worse than the center. MARINER predicts almost none of the measured benefit from adding synthetic QA (Table~\ref{tab:a-factorial-predictions}). A surrogate can thus miss beneficial reweightings near a mixture that is already good, and training only its proposal does not reveal them (Section~\ref{sec:analysis-floor}).

The center is the OlmoBaseEval Easy reference mixture of Appendix~\ref{app:analysis-timing}, not a MARINER proposal. The five groups and their steps are code (Stack-Edu and Stack-Edu FIM, 0.02 each), synthetic QA (0.04), Common Crawl HQ (0.04), synthetic reasoning (synthetic thinking, instruction, and math, 0.006 each), and PDF and arXiv (olmOCR PDFs HQ 0.015 and arXiv 0.005). The 26 Dolma~3 Common Crawl buckets are scaled by a common factor so that each mixture sums to one. We trained 16 of the 32 combinations of up and down steps, a $2^{5-1}$ fractional factorial of resolution V in which no main effect or two-factor interaction is confounded with another. All 18 runs, including two runs of the center with different trainer seeds, used one data seed.

No estimated two-factor interaction exceeds 0.0017 BPB in magnitude on OlmoBaseEval Easy or 0.0005 on Uncheatable Eval, and the largest main effects are several times larger. On Uncheatable Eval, MARINER ranks the 16 mixtures with a Spearman correlation of 0.87, and its predicted main effects have the measured sign for all five groups.

\begin{table}[htbp]
\caption{Main effects of the factorial at $3\times10^{18}$ FLOPs, measured over its 16 mixtures and computed in the same way from MARINER's predictions. An effect is the mean loss at a factor's upper setting minus that at its lower setting, in BPB, so a negative effect means that adding weight lowers the loss. Approximate SEs assume independent run errors with a common std. Because the shared-seed factorial does not estimate this std, we use the 20 data-seed repeats of the center mixture: 0.0034 on OlmoBaseEval Easy and 0.0011 on Uncheatable Eval. An effect's SE is half that std. The center row averages two runs at different trainer seeds and has SE equal to the std over $\sqrt{2}$.}
\label{tab:a-factorial-predictions}
\centering
\footnotesize
\begin{tabular}{lrrrr}
\toprule
& \multicolumn{2}{c}{OlmoBaseEval Easy} & \multicolumn{2}{c}{Uncheatable} \\
\cmidrule(lr){2-3}\cmidrule(lr){4-5}
Factor & Measured $\pm$ SE & Predicted & Measured $\pm$ SE & Predicted \\
\midrule
Center (mean loss) & $1.0628 \pm 0.0024$ & 1.0782 & $0.9942 \pm 0.0008$ & 0.9941 \\
A: code & $-0.0065 \pm 0.0017$ & $-0.0057$ & $+0.0019 \pm 0.0005$ & $+0.0010$ \\
B: synthetic QA & $-0.0080 \pm 0.0017$ & $-0.0004$ & $+0.0006 \pm 0.0005$ & $+0.0004$ \\
C: Common Crawl HQ & $-0.0008 \pm 0.0017$ & $+0.0027$ & $-0.0003 \pm 0.0005$ & $-0.0013$ \\
D: synthetic reasoning & $-0.0040 \pm 0.0017$ & $+0.0060$ & $+0.0024 \pm 0.0005$ & $+0.0034$ \\
E: PDF and arXiv & $-0.0014 \pm 0.0017$ & $+0.0005$ & $-0.0038 \pm 0.0005$ & $-0.0025$ \\
\bottomrule
\end{tabular}
\end{table}

\FloatBarrier
\section{Two-phase curricula}
\label{app:curricula}
\label{sec:analysis-timing}

A curriculum changes the mixture during training. A two-phase schedule trains on mixture $w^{(0)}$ for the first fraction $\alpha$ of the run and on $w^{(1)}$ for the rest, so it includes every single-phase mixture as the case $w^{(0)}=w^{(1)}$. Two-phase pretraining has improved accuracy at scale \citep{fengMaximizeYourDatas2024}. We trained a two-phase swarm for each configuration, and at the same swarm budget its schedules had higher loss on average than single-phase runs of the same average mixtures (Appendix~\ref{app:two-phase-swarms}). In our experiments, two-phase schedules improved loss in controlled two-bucket sweeps, but only at the longest training budget and with StarCoder repeated at least as often as in the target run (Appendix~\ref{app:curricula-sweeps}). In the 39-bucket setting, at a fixed average mixture, neither the schedules proposed by our two-phase surrogates nor designed changes of schedule improved reproducibly on the strong single-phase reference mixtures (Appendix~\ref{app:analysis-timing}). In the Qwen3 360M/1.6B configuration, two-phase schedules showed no general advantage after supervised fine-tuning either (Appendix~\ref{app:curricula-sft}). Smoothing the switch of a selected two-bucket schedule gave no detectable further improvement (Appendix~\ref{app:curricula-smoothing}).

\subsection{Two-phase and single-phase swarms}
\label{app:two-phase-swarms}

Each configuration's two-phase swarm has 238 sampled schedules that switch mixtures at 80\% of training, and its remaining runs use one mixture throughout: the baselines and, at Qwen3 360M/1.6B and Llama 200M/6B, the single-bucket removals. The Llama 160M/1.2B removals were trained separately and are among its held-out runs. The single-phase swarms we report replace each schedule by its average mixture $0.8\,w^{(0)}+0.2\,w^{(1)}$ and reuse the runs that already used one mixture, except four Llama 160M/1.2B baselines and two Llama 200M/6B baselines, which were retrained. Training the single-phase swarms added 238, 242, and 240 runs at Qwen3 360M/1.6B, Llama 160M/1.2B, and Llama 200M/6B, about $2.8\times10^{21}$ FLOPs over the three configurations (Table~\ref{tab:a-hyperparameters}).

Two-phase surrogates fitted the two-phase swarms better than the same surrogates without their phase terms. On the Llama 200M/6B swarm, the cross-validated rank correlation of an effective-exposure model, which weights second-phase exposure by a fitted factor, was 0.91 on Uncheatable Eval and 0.90 on OlmoBaseEval Easy, against 0.40 and 0.43 without that factor. The fitted phase effect did not carry over to the Qwen3 360M/1.6B configuration. On twelve proposals validated there, a phase-free model ranked the measured OlmoBaseEval Easy losses better than the effective-exposure model, with a rank correlation of 0.91 against 0.80.

At the same swarm budget, the sampled schedules had higher loss on average than single-phase runs of their average mixtures, in all three configurations and on both objectives (Table~\ref{tab:a-matched-swarms}). Each sampled schedule pairs with the single-phase run of its average mixture. The best sampled schedule improved on the best sampled single-phase mixture only on Uncheatable Eval in two of the three configurations, by at most 0.003 BPB in a single run. The schedules proposed by our two-phase surrogates did not improve reproducibly on the best single-phase mixtures either (Appendix~\ref{app:analysis-timing}).

\begingroup
\setlength{\intextsep}{18pt}
\begin{table}[htbp]
\caption{Sampled two-phase schedules had higher loss on average than single-phase runs of their average mixtures. Two-phase schedules against single-phase runs of the same average mixture, over the 238 sampled schedules of each swarm. A gain is the single-phase run's BPB minus the schedule's, so a positive gain favors the schedule. The Schedules better column gives the share of pairs with a positive gain. The Best minus best column gives the lowest single-phase loss minus the lowest two-phase loss among the pairs, one selected run on each side.}
\label{tab:a-matched-swarms}
\centering
\footnotesize
\begin{tabular}{llrrr}
\toprule
Configuration & Objective & Mean gain & Schedules better & Best minus best \\
\midrule
Qwen3 360M/1.6B & Uncheatable & $-0.0018$ & 45\% & $+0.0030$ \\
 & OBE Easy & $-0.0033$ & 46\% & $-0.0023$ \\
Llama 160M/1.2B & Uncheatable & $-0.0025$ & 41\% & $+0.0014$ \\
 & OBE Easy & $-0.0051$ & 45\% & $-0.0152$ \\
Llama 200M/6B & Uncheatable & $-0.0011$ & 49\% & $-0.0043$ \\
 & OBE Easy & $-0.0023$ & 52\% & $-0.0062$ \\
\bottomrule
\end{tabular}
\end{table}
\endgroup

We found gains by training many second-phase mixtures from a phase-boundary checkpoint and choosing among them, which costs more than a swarm. In the Qwen3 360M/1.6B configuration, a second-phase mixture selected this way improved on continuing the first-phase mixture in each of five held-out prefix states, by 0.0083 Uncheatable Eval BPB on average (95\% CI 0.0033 to 0.0132). Our two-phase surrogates could not predict such gains: near the best single-phase mixtures, their predicted gains of two-phase runs over matched single-phase runs were less accurate than predicting no gain.

\subsection{Two-phase schedules in controlled sweeps}
\label{app:curricula-sweeps}

\begin{figure}[htbp]
\centering
\includegraphics[width=\linewidth]{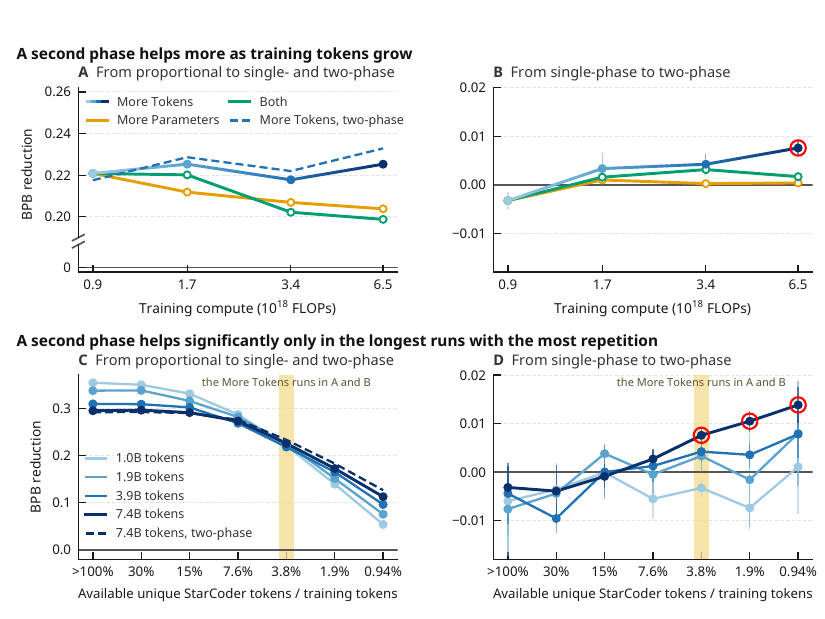}
\caption{Measured two-phase gains in the Nemotron-CC/StarCoder sweeps are small, and some are negative. The panels and marks follow Figure~\ref{fig:curricula}, but the filled points in B and all points in D show the two-phase gains as measured, including those below zero, with 95\% paired-$t$ intervals over five fresh seeds, and the hollow points in B show fitted gains, and the dashed lines in A and C add the measured gains. A negative value means that the selected schedule, which must change the StarCoder weight, measured worse than the selected single-phase mixture.}
\label{fig:a-curricula-sweeps}
\end{figure}

In sweeps of Nemotron-CC web text and StarCoder, the gain from a two-phase schedule grew with the training budget and with StarCoder's repetition relative to the target run (Figure~\ref{fig:a-curricula-sweeps}D). In one-sided paired $t$-tests on five fresh seeds, Holm-corrected over the 28 blocks, the selected two-phase schedule beat the selected single-phase mixture only at the longest budget and only with StarCoder repeated at least as often as in the target run. At 7.4B tokens the gain increases across all six downsampled subsets, and none of the four full-corpus blocks has a positive mean gain.

Each schedule has one StarCoder weight for the first 80\% of training and another for the learning-rate decay, and the objective is programming-languages BPB. The first sweep trained a 210M-parameter model at four token budgets from 1.0B to 7.4B, with StarCoder drawn from the full corpus or from one of six subsets sized to give $1/8$ to $4$ times the StarCoder epochs of a 5.7T-token target run ($S/D$ from 30\% to 0.94\%). We trained 125 schedules at one seed in each of the 28 blocks. For each block, we selected the best single-phase mixture and the best two-phase schedule whose phase weights differ by at least 0.04. We retrained both with five fresh paired seeds and estimate the gain from these runs only. The selected schedule must change the weight and was chosen from single runs, so its gain can be negative: at 7.4B tokens it is negative at the three largest values of $S/D$, where the best single-phase mixture is nearly all StarCoder, and at shorter budgets it is also negative at some smaller values. Figure~\ref{fig:curricula} shows such gains as zero.

For the three significant comparisons at 7.4B tokens, the selected schedules' gains were 3\% to 12\% of the gain from choosing the single-phase mixture instead of the proportional weight. At 7.4B tokens the selected schedules lowered programming-languages BPB by 0.008, 0.010, and 0.014 at one, two, and four times the target's repetition (Figure~\ref{fig:a-curricula-sweeps}D), which is 0.9\% to 1.5\% of the loss of the selected single-phase mixtures. With the same model, token budget, and StarCoder subsets, a single run at the proportional weight of 3.6\% StarCoder measured 0.22, 0.17, and 0.11 BPB above the selected single-phase mixtures. We fitted scaling laws of the form in Table~\ref{tab:a-compute-equivalence} to the losses of the selected single-phase mixtures at the four token budgets, where each budget has its own StarCoder subset and its own selected mixture. Extrapolated beyond 7.4B tokens, the fitted laws reach the losses of the three selected schedules at 1.15, 1.20, and 1.19 times the tokens. The proportional weight would need more than seven times the tokens to reach the selected single-phase mixtures' losses, even if its loss kept falling at its rate per doubling from 3.9B to 7.4B tokens.

At the target's repetition the selected schedule lowered programming-languages BPB and raised BPB on Paloma's subset of the C4 web corpus \citep{raffelExploringLimitsTransfer2020} (C4 BPB). It trained on 86\% StarCoder during the decay, and its C4 BPB was 0.028 higher than that of the selected single-phase mixture (95\% CI 0.027 to 0.030). At two and four times the repetition, the selected schedules trained on 50\% and 28\% StarCoder during the decay, and C4 BPB changed by at most 0.001.

At matched compute, the fitted gain grew with tokens at a fixed model size but not with model size at a fixed number of tokens. This second sweep holds StarCoder at the target's repetition and follows three paths from a 210M-parameter model trained on 1.0B tokens to compute scales up to $6.5\times10^{18}$ FLOPs: one adds tokens, one adds parameters up to 1.2B, and one adds both. In each of its ten cells we trained 18 fixed schedules, 5 chosen by Bayesian optimization, and 48 more spread across the space and around the cell's optimum, and fitted a quartic ridge surface to each cell's runs. The gain compares the best single-phase mixture and the best two-phase schedule on that fitted surface. A cell went to a fresh-seed test only if its first 23 schedules gave a single-seed gain of at least 0.005 BPB. Only the cell with the most tokens qualified, and its selected two-phase schedule beat its selected single-phase mixture in all eight fresh paired seeds.

\subsection{Changing the schedule at fixed total exposure}
\label{app:analysis-timing}

At a fixed average mixture, changing only the schedule did not improve strong single-phase mixtures reproducibly. To separate a schedule from the mixture it averages to, we held each run's average mixture $\bar w$ fixed and changed only how it is divided between the first 80\% of training and the learning-rate decay:
\begin{equation}
0.8\,w^{(0)} + 0.2\,w^{(1)} = \bar w.
\label{eq:fixed-exposure}
\end{equation}
All runs use $3\times10^{18}$ FLOPs. For each objective, the reference mixture $\bar w$ is the single-phase mixture with the lowest loss among those we had measured with positive weight on every bucket, and the OlmoBaseEval Easy reference is the center of the factorial in Appendix~\ref{app:analysis-factorial}.

\begin{table}[htbp]
\caption{Changes of loss, in BPB, from dividing each reference mixture unevenly between the phases (Equation~\ref{eq:fixed-exposure}), over 96 schedules per reference. A negative change is an improvement. Better is the share of schedules below the same-seed run of the reference, Median $\Delta$ their median change, RMS timing the root mean square over directions of half the difference between a direction's two signs, and Reference std the std of four runs of the reference.}
\label{tab:a-phase-fiber}
\centering
\footnotesize
\setlength{\tabcolsep}{3.5pt}
\begin{tabular}{llrrrr}
\toprule
Reference for & Objective & Better & Median $\Delta$ & RMS timing & Reference std \\
\midrule
Uncheatable & Uncheatable & 47\% & $+0.0001$ & 0.0005 & 0.0008 \\
Uncheatable & OBE Easy & 43\% & $+0.0007$ & 0.0027 & 0.0060 \\
OBE Easy & OBE Easy & 45\% & $+0.0006$ & 0.0020 & 0.0059 \\
OBE Easy & Uncheatable & 40\% & $+0.0004$ & 0.0005 & 0.0015 \\
\bottomrule
\end{tabular}
\end{table}
Our two-phase surrogates predicted lower loss as the phase mixtures diverged, but the measured loss generally increased. The surrogates were two-phase regressions fitted to a 280-run two-phase swarm in the Llama 200M/6B configuration (Table~\ref{tab:a-hyperparameters}). The canonical and effective-exposure forms credit second-phase exposure through a benefit premium and a fitted weight, respectively, and the separate-heads form has bucket terms for each phase. Each proposed schedules that satisfy Equation~\ref{eq:fixed-exposure} under increasing bounds on how much the two phase mixtures may differ, up to a total variation of about 0.6. In single runs, the best schedules came from the smallest differences and measured at most 0.003 BPB below their reference.

Designed changes of schedule gave no consistent improvement either. Around each reference, 48 directions in the mixture simplex were each trained with both signs, moving exposure between the two phases by up to a total variation of 0.16, and each schedule was compared with a run of the reference at the same data seed. Fewer than half of the schedules improved on the reference, and the median change was a slight increase in loss (Table~\ref{tab:a-phase-fiber}). The timing effect of a direction, half the difference between its two signs, had a root mean square below the reference's repeat standard deviation.

Should a significantly better two-phase schedule exist, we posit that finding it may be a much harder task. To do so, a learning algorithm must predict how the second-phase mixture changes the model that the first phase produced. All single-phase runs start from the same initialization distribution, whereas the second phase of an untested schedule may start from a model unlike any in the swarm, becoming more akin to an offline reinforcement learning problem \citep{levineOfflineReinforcementLearning2020}.

\subsection{Two-phase schedules after supervised fine-tuning}
\label{app:curricula-sft}

In the Qwen3 360M/1.6B configuration, two-phase schedules showed no general advantage after supervised fine-tuning, the criterion by which \citet{liuMidtrainingBridgesPretraining2025} evaluated midtraining. Following their protocol, we fine-tuned models from this configuration on math, code, science-question, and instruction-following tasks. Across the paired two-phase and single-phase runs of Appendix~\ref{app:two-phase-swarms}, the loss differences after fine-tuning correlated with the differences in loss before fine-tuning.

We also fine-tuned three two-phase schedules, together with single-phase runs of the OlmoBaseEval Easy reference of Appendix~\ref{app:analysis-timing}. The three have the lowest measured OlmoBaseEval Easy loss among the schedules whose average mixture is that reference and whose phases differ by a total variation of at least 0.05. Their mean OlmoBaseEval Easy losses before fine-tuning were slightly below the reference's, but after fine-tuning they did not lower the loss consistently, and all three had a higher mean loss on the instruction-following task. Among designed schedules with the same average mixture, moving code into the second phase lowered the loss on the code task but raised it on the other tasks, and moving math into the second phase did not lower the loss on the math task.

\citet{liuMidtrainingBridgesPretraining2025} also found that the benefits of midtraining were specific to the domain of the fine-tuning task and largest for code. In their main comparisons, however, they introduced StarCoder or math instruction data after about a tenth or a third of training, and these data were absent from their C4-only control. Our schedules instead control for each source's total exposure fixed, and only test the timing of when sources are trained on.

\subsection{Smoothing the mixture transition}
\label{app:curricula-smoothing}

\begin{figure}[htbp]
\centering
\includegraphics[width=\linewidth]{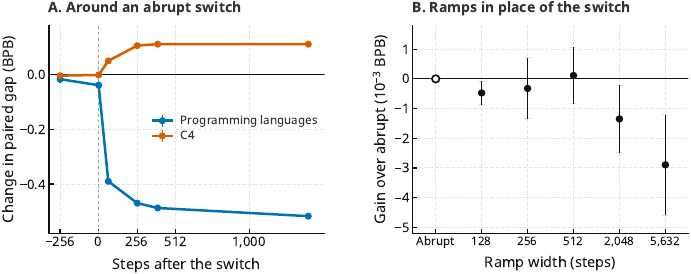}
\caption{Evaluation losses adjust rapidly after an abrupt switch, and smoothing gives no detectable improvement in final programming-languages (PL) BPB. (A) Changes in the PL and C4 BPB gaps between a two-phase run and its paired single-phase run around the switch, relative to their values 64 steps before it. The switch raises StarCoder from 0.02 to 0.82 when the learning-rate decay begins, at the target run's repetition. The 95\% paired-$t$ intervals over eight seeds are smaller than the markers. (B) Gains in final PL BPB over the abrupt switch at the same seed, for linear ramps centered on the start of the decay on the schedule at four times the target's repetition. Each bucket's token total is fixed. A positive gain is an improvement, as in Figure~\ref{fig:a-curricula-sweeps}. Means and 95\% paired-$t$ intervals use five paired seeds.}
\label{fig:a-switch-smoothing}
\end{figure}

We observed no transient spike in evaluation loss at our 64-step checkpoint spacing, whether the switch was made when the learning-rate decay begins at 80\% of training or at 60\%, while the learning rate is still constant. The programming-languages and C4 gaps between a switched run and its paired single-phase run move monotonically to their new levels (Figure~\ref{fig:a-switch-smoothing}A). We traced the switches of the best two-phase schedules of our sweeps and of schedules that move the switch earlier. Their second phases all keep 14\% to 72\% Nemotron-CC and so replay the first phase's data. \citet{kothaReplayingPretrainingData2026} find that replaying pretraining data during fine-tuning helps the target task most when pretraining contains little target data, possibly by reducing a loss spike at the start of fine-tuning, and the absence of a spike here is consistent with their account. The training loss, which averages over the current mixture, exceeds its pre-switch value only after a switch from no StarCoder, and for under 20 steps.

\begin{figure}[htbp]
\centering
\includegraphics[width=\linewidth]{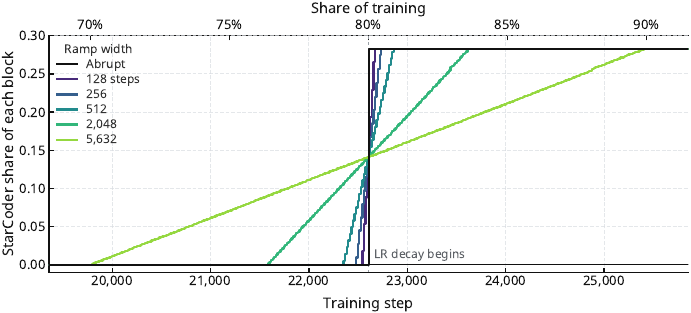}
\caption{Smoothing keeps StarCoder's total exposure and moves some of it from just after the start of the learning-rate decay to just before it. Each line gives the StarCoder share of each mixture block of 2,048 sequences (16 training steps), as the data loader allocated it for one seed, under the abrupt switch or one of the five linear ramps of Figure~\ref{fig:a-switch-smoothing}B. All ramps are centered on the start of the decay, 80\% of the way through training.}
\label{fig:a-ramp-schedules}
\end{figure}

Smoothing gave no detectable improvement in final programming-languages BPB, and three of the five tested ramps increased it. For the selected schedule at four times the target's StarCoder repetition, which raises StarCoder from 0 to 0.28 when the decay begins, we replaced the abrupt switch with linear ramps centered on that step (Figure~\ref{fig:a-ramp-schedules}). The ramps keep each bucket's token total, the within-bucket data order, and the learning-rate schedule, and each was trained on the same five paired seeds (Figure~\ref{fig:a-switch-smoothing}B). Ramps of up to 512 steps changed the mean final programming-languages BPB by at most 0.0005. The 128-, 2,048-, and 5,632-step ramps raised it in every seed. The widest ramp lowered C4 BPB slightly while raising programming-languages BPB, which is not desirable.

\FloatBarrier
\section{Structural properties of the surrogate}
\label{app:surrogate-properties}

All results below treat the fitted parameters as fixed. The exponential mixing law comes from experiments in \citet{yeDataMixingLaws2025}, which the mixture-reuse theory of \citet{chenOlmixFrameworkData2026} assumes.

\subsection{\texorpdfstring{Monotone regressions and linear coordinates}{Monotone regressions and linear coordinates}}
\label{app:baseline-heads}

Linear regressions and Olmix's log-linear regression $\phi+\exp(\theta^\top w)$ have the form $g(w)=G(\theta^\top w)$ with $G$ monotone, so they cannot follow a loss that falls and then rises along a segment of the simplex. Consider a segment $w(p)=(1-p)u+pv$ and the population loss $f(p)$ along it. Suppose the loss dips: for some $p_L<p_M<p_R$ and $d>0$, both $f(p_L)$ and $f(p_R)$ are at least $f(p_M)+d$.

\begin{proposition}[Monotone regressions and interior minima]
\label{prop:monotone-gap}
Such a regression is monotone in $p$ along the segment, and every monotone $\tilde g$ satisfies
\begin{equation}
\max_{j\in\{L,M,R\}}|\tilde g(p_j)-f(p_j)|\ge d/2.
\label{eq:monotone-gap}
\end{equation}
\end{proposition}
\begin{proof}
The regression is monotone because $\theta^\top w(p)=\theta^\top u+p\,\theta^\top(v-u)$ is linear in $p$. For the bound, take $\tilde g$ nondecreasing, so that $\tilde g(p_L)\le\tilde g(p_M)$. Then $d\le f(p_L)-f(p_M)\le|f(p_L)-\tilde g(p_L)|+|f(p_M)-\tilde g(p_M)|$, so one term is at least $d/2$. The nonincreasing case uses $p_R$ in place of $p_L$.
\end{proof}
In Figure~\ref{fig:b6}, the lowest-compute curve dips by more than 0.22 BPB, so a monotone regression is off by more than 0.11 BPB at one of its three points. Heads with opposite slopes can still sum to an objective with an interior minimum, which is why aggregating tasks can give Olmix an interior proposal (Section~\ref{sec:monotone}).

\begin{proposition}[Linear coordinate invariance]
\label{prop:coordinate-invariance}
Let $S=\operatorname{diag}(s_1,\ldots,s_M)$ with $s_i=\Dtgt/U_i>0$, so that the epochs are $E=Sw$. A family $g_\theta(w)=G(\theta^\top w)$ with unrestricted coefficients fits the same functions in $E$ as in $w$, with $\tilde\theta=S^{-1}\theta$, and so does the family with a free intercept or several linear projections.
\end{proposition}
\begin{proof}
Since $S$ is diagonal and invertible, $\tilde\theta^\top E=\theta^\top S^{-1}Sw=\theta^\top w$ for every $\theta$, and $\theta=S\tilde\theta$ inverts the map.
\end{proof}
For unpenalized linear least squares with an intercept, a centered design of rank $M-1$ fixes the predictions everywhere on the simplex in either coordinate system. Every fold in Table~\ref{tab:a-ablations-full} has this rank, and our linear fits in weights and epochs agree to numerical precision.

Equivalent function classes need not give equivalent fits. Transforming the penalty with the coefficients preserves a penalized fitting problem, but numerical fitting can change the predictions, as in Olmix's row on materialized epochs in Table~\ref{tab:a-ablations-full}. MARINER's shared shapes lack this invariance, because the amplitudes cannot absorb the bucket-specific factor $s_i$ in $b(s_iw_i)$ and $h(s_iw_i)$.

\subsection{The KL penalty in target epochs}
\label{app:kl-identity}

With proportional weights $w^{\mathrm{prop}}_i=U_i/U$, where $U=\sum_{j=1}^{M}U_j$, the KL term of Olmix's optimizer (Equation~\ref{eq:olmix-selection}) is a mixture-weighted mean of log target epochs (Equation~\ref{eq:target-epochs}) plus a constant:
\begin{align}
D_{\mathrm{KL}}\!\left(w\,\|\,w^{\mathrm{prop}}\right)
&=\sum_{i=1}^{M} w_i\log\frac{w_iU}{U_i}
=\sum_{i=1}^{M} w_i\log\!\left(\frac{\Dtgt w_i}{U_i}\cdot\frac{U}{\Dtgt}\right)\nonumber\\
&=\sum_{i=1}^{M} w_i\log\Etgt{i}(w)+\log\frac{U}{\Dtgt}\qquad\text{since }\textstyle\sum_iw_i=1.
\label{eq:kl-epochs}
\end{align}

With $\lambda>0$, every bucket has positive weight at the continuous optimum of Equation~\ref{eq:olmix-selection}. The penalty stays finite as $w_i\downarrow0$, but its derivative diverges:
\begin{equation}
\frac{\partial}{\partial w_i}D_{\mathrm{KL}}\!\left(w\,\|\,w^{\mathrm{prop}}\right)=\log\frac{w_i}{w^{\mathrm{prop}}_i}+1\to-\infty\quad\text{as }w_i\downarrow0.
\label{eq:kl-derivative}
\end{equation}
Moving weight $\epsilon$ from a bucket with positive weight to one with zero weight changes Olmix's predicted loss by $O(\epsilon)$ and the KL term by $\epsilon\log\epsilon+O(\epsilon)$, so for small $\epsilon$ the move lowers the objective, and a positive epoch cap leaves it feasible. The zero weights of Olmix's proposals at positive $\lambda$ (Appendix~\ref{app:baseline-tuning}) are continuous weights below $1/2048$, which round to zero on the grid that training runs use.

\subsection{Bounds and turnover of MARINER's bucket terms}
\label{app:response-bounds}

\begin{lemma}[Bounds on the reducible loss]
\label{lem:deficit-bounds}
Write $\eta_{ti}(E)=-\alpha_{t,i}b(E)+\beta_{t,i}h(E)$ and $\delta_t(w)=\hat f_t(w)-\phi_t$ for the reducible loss. For finite fitted coefficients, nonnegative amplitudes, and $E\ge0$,
\begin{equation}
\delta_t(w)=e^{c_t}\prod_i e^{\eta_{ti}(E_i(w))}
\ge \exp\!\left(c_t-\sum_i\alpha_{t,i}\right)>0.
\label{eq:deficit-bound}
\end{equation}
\end{lemma}
\begin{proof}
Since $0\le b(E)<1$ and $h(E)\ge0$, each $\eta_{ti}(E)\ge-\alpha_{t,i}$.
\end{proof}
Predictions remain strictly above the fitted floor $\phi_t$, which need not bound the true task loss. Each bucket contributes a benefit multiplier in $[e^{-\alpha_{t,i}},1]$ and a harm multiplier of at least one, so their product can increase or decrease the fitted reducible loss.

Since $h(0)>0$, effects relative to zero exposure are computed from differences in $\eta_{ti}$. A decrease $B>0$ in the total log reducible loss gives the exact loss reduction $\delta_t^{\rm old}(1-e^{-B})$, so equal decreases in the log reducible loss remove equal fractions of the remaining reducible loss.

\begin{proposition}[Turnover of a bucket term]
\label{prop:turnover}
For $\alpha,\beta,\rho>0$, finite $\tau$, and $0<\kappa<1$, the bucket term $\eta_i(E)=-\alpha b(E)+\beta h(E)$ has a global minimum at a finite $E>0$. This also holds for $\kappa=1$ if $\alpha\rho>2\beta\operatorname{softplus}(-\tau)\sigma(-\tau)$, where $\sigma$ is the logistic sigmoid.
\end{proposition}
\begin{proof}
For $E>0$ and $z=\log(1+E)-\tau$,
\begin{equation}
b'(E)=\kappa\rho^\kappa E^{\kappa-1}e^{-(\rho E)^\kappa},\qquad
h'(E)=\frac{2\operatorname{softplus}(z)\sigma(z)}{1+E}.
\label{eq:response-derivatives}
\end{equation}
For $\kappa<1$, $\eta_i'(E)\to-\infty$ as $E\downarrow0$; for $\kappa=1$, the stated inequality gives $\eta_i'(0)<0$. Since $b$ is bounded and $h(E)\to\infty$, the continuous term tends to infinity and attains a minimum away from zero.
\end{proof}
A bucket's minimum may lie beyond its feasible exposure $E_i\le s_i$, and mixture optimization couples the buckets through the token budget (Appendix~\ref{app:marginal-conditions}).

\subsection{Marginal conditions for mixture optimization}
\label{app:marginal-conditions}
At a continuous local minimum $w^*$ of $F(w)=\sum_t a_t\hat f_t(w)$, $a_t\ge0$, the finite marginal derivatives satisfy
\begin{equation}
\begin{aligned}
g_i(w)&:=\partial_iF(w)=s_i\sum_t a_t\delta_t(w)\eta_{ti}'(E_i(w)),\\
g_i(w^*)&=\xi\ (w_i^*>0),\qquad g_i(w^*)\ge\xi\ (w_i^*=0).
\end{aligned}
\label{eq:mixture-kkt}
\end{equation}
The simplex Lagrangian $F-\xi(\sum_iw_i-1)-\sum_i\mu_iw_i$, with $\mu_i\ge0$ and $\mu_iw_i=0$, gives these conditions. Active buckets have equal marginal losses, and excluded buckets offer no first-order improvement.

Floor selection changes the fitted bucket terms even though fixed offsets cancel from optimization. The factors $a_t\delta_t$ convert derivatives of the log reducible loss into loss derivatives, and $s_i$ converts weights into epochs. For fixed task weights and derivatives of the log reducible loss, the loss derivatives scale with the reducible losses.

The benefit's shape determines whether a bucket can be excluded. For $\kappa<1$, the benefit has an infinite slope at zero exposure, an assumption of the Weibull form. Adding weight $\epsilon$ to an excluded bucket with $\alpha_{t,i}>0$ lowers the log reducible loss by order $\epsilon^\kappa$, which dominates the order-$\epsilon$ harm and the cost of taking that weight from another bucket, so no continuous local minimum excludes the bucket. For an aggregate, one positively weighted task with $\alpha_{t,i}>0$ and $\kappa_t<1$ suffices. A finite slope at $\kappa=1$ permits exclusion.

In the frozen full-swarm fits, every bucket has a positive benefit amplitude on some positively weighted OlmoBaseEval Easy task with $\kappa<1$, so every continuous local minimum of that objective includes all 39 buckets, as its materialized proposal does. Cross-validation selects $\kappa=1$ for all seven Uncheatable Eval components, which permits the 15 exclusions in its materialized proposal.

\subsection{Convexity of the fitted objective}
\label{app:convexity}

\begin{lemma}[Curvature of the bucket terms]
\label{lem:curvature}
For $\rho>0$ and $0<\kappa\le1$, $b$ is concave on $E>0$. With $z=\log(1+E)-\tau$,
\begin{equation}
h''(E)=\frac{2\sigma(z)^2\left(1-\operatorname{softplus}(z)\right)}{(1+E)^2},
\label{eq:harm-curvature}
\end{equation}
so $h$ is convex in $\log(1+E)$ everywhere, convex in $E$ for $E<E_\tau:=(e-1)e^{\tau}-1$, and concave in $E$ beyond $E_\tau$.
\end{lemma}
\begin{proof}
In Equation~\ref{eq:response-derivatives}, $b'$ is a product of positive factors that are nonincreasing in $E$ when $\kappa\le1$, so $b'$ decreases. Differentiating $h'$ with $\operatorname{softplus}'=\sigma$ and $\sigma'=\sigma(1-\sigma)$ gives Equation~\ref{eq:harm-curvature}, whose sign is that of $1-\operatorname{softplus}(z)$. This factor vanishes at $z=\log(e-1)$, which is $E=E_\tau$. In $\ell=\log(1+E)$, $h=\operatorname{softplus}(\ell-\tau)^2$ is convex as the square of a positive convex function.
\end{proof}
MARINER's objective is convex below every active task's harm inflection. The inflection $E_\tau$ is 3.7, 11.7, and 33.5 epochs for $\tau=1,2,3$. For each task $t$, $\eta_t$ and $\hat f_t$ are convex on $\mathcal R_t=\{w\in\simplex:E_i(w)\le E_{\tau_t}\text{ for every }i\}$, because epochs are linear in $w$, $-b$ and $h$ are convex there, and the exponential is convex and increasing. A nonnegative aggregate is convex on the common region $\bigcap_{t:a_t>0}\mathcal R_t$. The condition is sufficient but not necessary, because the convex term $-\alpha b$ and the exponential link can preserve convexity beyond the harm's inflection.

Changing to log epochs $\ell_i=\log(1+E_i)$ does not guarantee convex mixture optimization, although the harm is convex in $\ell$ (Lemma~\ref{lem:curvature}) and the budget can be relaxed to the convex constraint $\sum_iU_i(e^{\ell_i}-1)\le\Dtgt$. With $\kappa=1$, for example, $-b$ is concave in $\ell$ wherever $\rho(1+E)<1$, and in most frozen fits $-b$ is concave in $\ell$ somewhere in the feasible range.

Restricting the frozen fits to their common convex region gives global optima at higher predicted losses. Because the smallest fitted threshold is $\tau=1$, the region limits every bucket to 3.7 epochs. Its optima predict 0.002 BPB more loss on Uncheatable Eval and 0.014 BPB more on OlmoBaseEval Easy than the best uncapped solutions found, whose most repeated buckets reach 5.3 and 7.5 epochs. We minimize the uncapped objectives with SLSQP from five starts, the proportional mixture and four swarm mixtures, and all five reach the same objective value within $10^{-10}$ BPB on both objectives.

\label{app:convex-harm}
A nondecreasing, nonconstant harm that is convex in $E$ lies above a supporting line of positive slope, so it grows at least linearly and cannot follow MARINER's $(\log E)^2$ tail (Equation~\ref{eq:harm}). The fully convex variants of Table~\ref{tab:a-ablations-full} replace the harm by $\operatorname{softplus}((E-(e^\tau-1))/e^\tau)^2$, which is convex and agrees with Equation~\ref{eq:harm} to first order at the threshold, or by its unsquared version, which grows asymptotically linearly. Appendix~\ref{app:response-ablations} compares their fits and proposals with MARINER's.

\end{document}